%% file: main.tex
\documentclass[11pt]{article}

\usepackage{techreport}
\input{math_commands.tex}

\usepackage{url}
\usepackage{booktabs}
\usepackage{amsfonts}
\usepackage{amsmath}
\usepackage{amssymb}
\usepackage{graphicx}
\usepackage{algorithm}
\usepackage{algorithmic}
\usepackage{wrapfig}
\usepackage{float}
\usepackage{multirow}

\newcommand{\pdod}{P-DoD-SAE\xspace}
\newcommand{\gdod}{G-DoD-SAE\xspace}
\newcommand{\ssae}{S-SAE\xspace}
\newcommand{\saeuron}{SAeUron\xspace}
\newcommand{\difflens}{DiffLens\xspace}
\newcommand{\lld}{LLD-MMRI\xspace}
\newcommand{\zsh}{HCC-ZSH\xspace}
\newcommand{\wch}{HCC-WCH\xspace}
\newcommand{\mvtec}{MVTec AD\xspace}
\newcommand{\std}[1]{{\scriptsize$\pm$#1}}

\title{Sparse Autoencoders Reveal Temporally Stable Medical Semantics During Diffusion Recovery}
\runningtitle{Piecewise DoD-SAE for Temporally Stable Diffusion Interpretability}

\trauthors{Ji Rao\textsuperscript{1}\quad Ye Luo\textsuperscript{1}\quad Tai Ning\textsuperscript{1}\quad Lu Wang\textsuperscript{2}}
\traffiliations{%
  \textsuperscript{1}School of Computer Science and Technology, Tongji University\\
  \textsuperscript{2}Institute for Infocomm Research (I2R), A*STAR
}
\trdate{December 2026}

\trabstract{%
Sparse Autoencoders (SAEs) decompose neural activations into reusable sparse directions, but diffusion activations shift sharply across denoising timesteps.
An SAE trained on raw multi-timestep activations mixes medical structure with noise-stage variation, so the same sparse direction becomes unstable over time.
We introduce \textbf{Piecewise DoD-SAE (\pdod)}, a simple training recipe for interpreting diffusion image recovery from observed clean scans.
Instead of reconstructing raw hidden states, \pdod reconstructs scale-normalized local Direction-of-Deviation (DoD) residuals between neighboring trajectory states.
This reformulation keeps the SAE architecture unchanged and adds no trainable parameters.
We evaluate temporal stability using top-$K$ latent intersection over union (IoU), image-space Semantic Steering Consistency (SSC), and downstream classifier scoring.
Across three liver magnetic resonance imaging (MRI) benchmarks, \pdod improves cross-timestep IoU, steering consistency, and average downstream class-signal retention over diffusion SAE baselines.
Experiments on MVTec Anomaly Detection (\mvtec) and ImageNet-64 show that these IoU and perceptual gains transfer to latent diffusion and transformer denoisers.
}

\begin{document}
\maketrtitle

\section{Introduction}
\label{sec:intro}

Diffusion models synthesize images via iterative denoising~\citep{sohl2015deep,ho2020denoising,song2021sde} and are increasingly used for medical and structured synthesis under limited data~\citep{pinaya2022brain,kazerouni2023diffusion,graikos2024learned,alfasly2025semantic,xu2025topocellgen}.
Inspecting how these models build class-relevant or lesion-related structure over many denoising steps remains difficult~\citep{kwon2023diffusion,park2023riemannian,dalva2024noiseclr,alblwi2025reliable,park2026concepttrak}.
Sparse Autoencoders (SAEs) offer a practical tool for mechanistic inspection by decomposing internal activations into sparse, reusable directions~\citep{bricken2023monosemanticity,cunningham2024sparse,rajamanoharan2024improving,gao2025scaling}.

Standard SAE pipelines assume a stationary activation space, so one sparse dictionary explains a fixed feature geometry~\citep{cunningham2024sparse,rajamanoharan2024improving,gao2025scaling}.
Diffusion models break this assumption because their internal activations shift sharply with the denoising timestep $t$~\citep{kim2025revelio,tinaz2025emergence}.
When an SAE trains directly on raw multi-timestep activations, each sparse direction absorbs both semantic structure and noise-stage drift.
Prior methods mitigate this drift by pooling activations across steps~\citep{ijishakin2024hspace,cywinski2025saeuron,surkov2025one}, adding supervised concept alignment~\citep{cassano2026saemnesia,he2026casl}, inserting trainable temporal modules~\citep{huang2026tide}, or pairing sparse codes with gradient attributions~\citep{shi2025dissecting}.
Learning a single sparse dictionary whose directions stay consistent across timesteps, without adding trainable parameters, remains open.

\begin{figure}[t]
  \centering
  \includegraphics[width=\linewidth]{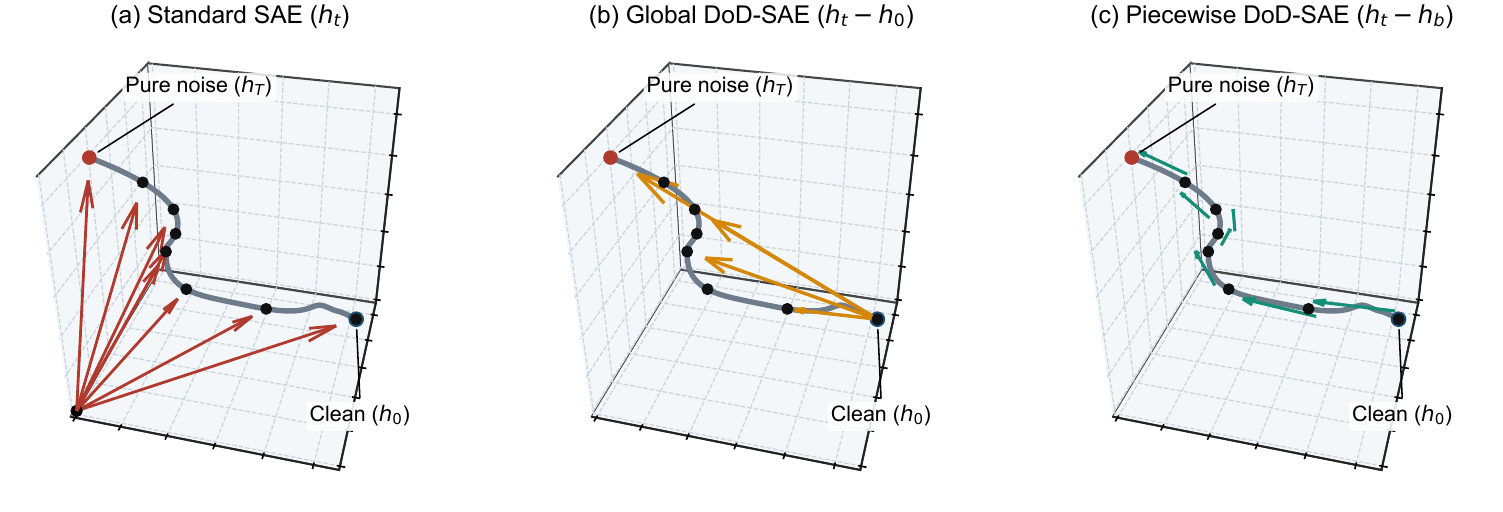}
  \caption{Training geometries for Standard SAE, Global DoD-SAE, and Piecewise DoD-SAE. Latent activations ($h_0, h_{t_1}, h_{t_2}, \ldots, h_T$) evolve from clean states toward noise. \textbf{(a)} Standard SAE reconstructs each intermediate activation $h_t$ directly. \textbf{(b)} Global DoD-SAE models deviations from the clean anchor $h_0$ to each $h_t$. \textbf{(c)} Piecewise DoD-SAE reconstructs scale-normalized local deviations between neighboring states.}
  \label{fig:motivation}
\end{figure}

Our core idea is to inspect diffusion models through image recovery: how a frozen denoiser maps noised states of an observed scan back toward its clean input $x_0$.
Building on the Direction of Deviation (DoD) formulation~\citep{beizaee2025correcting}, we replace raw hidden activations with recovery-aligned latent deviations.
We first anchor every hidden deviation to the clean state $h_0$ as a global baseline, called Global DoD-SAE (Figure~\ref{fig:motivation}(b)).
Because hidden-state geometry drifts nonlinearly at large $t$, we partition the trajectory into short intervals and normalize each local hidden residual by its analytic diffusion-schedule factor.
This yields Piecewise DoD-SAE (Figure~\ref{fig:motivation}(c)).

Evaluating temporal stability requires more than checking reconstruction error, because low SAE loss does not verify that the same medical concepts persist over time.
We therefore organize our evaluation around three concrete criteria: whether selected sparse directions remain identifiable as $t$ varies (top-$K$ latent IoU), whether steering produces consistent image-space edits beyond base reconstruction smoothness (Semantic Steering Consistency and matched effect-$\ell_2$ alignment), and whether guided images preserve class-relevant evidence under downstream classifiers.

Our contributions are threefold.
First, we introduce the piecewise DoD target for time-consistent SAE training without modifying the SAE architecture or adding trainable parameters.
Second, we establish a multi-level evaluation protocol spanning latent identity, matched-effect image steering, and downstream probes.
Third, we validate the approach across three liver MRI benchmarks, \mvtec with latent diffusion and transformer denoisers, and ImageNet-64 with Stable Diffusion.

\section{Piecewise Direction-of-Deviation SAEs}
\label{sec:method}

To separate semantic structure from timestep drift, we reformulate the SAE training target around recovery-aligned latent residuals rather than raw denoiser activations.
This reformulation keeps the SAE architecture unchanged while removing schedule-induced scale variation along the trajectory.
Below, we review masked image-space DoD (\S\ref{sec:image_dod}), lift DoD to global and piecewise latent targets (\S\ref{sec:latent_dod}), and specify our evaluation suite (\S\ref{sec:evaluation_metrics}).

\paragraph{Preliminaries.}
Let $x_0 \sim q(x_0)$ be a clean image and $x_t = \sqrt{\bar{\alpha}_t}\,x_0 + \sqrt{1-\bar{\alpha}_t}\,\epsilon$ with $\epsilon \sim \mathcal{N}(0, I)$ be its noised state at timestep $t \in \{1, \dots, T\}$ under variance schedule $\{\beta_t\}$, where $\bar{\alpha}_t = \prod_{i=1}^t (1-\beta_i)$~\citep{ho2020denoising,nichol2021improved}.
At a fixed layer $l$ of a denoiser $\epsilon_\theta(x_t, t)$, let $h_t \in \mathbb{R}^d$ denote the intermediate activation.
An SAE with dictionary width $m$ encodes $h_t$ into sparse non-negative codes $f_t \in \mathbb{R}^m$ and reconstructs $\hat{h}_t = b_{\mathrm{dec}} + \sum_{i=1}^m f_{t,i}\, d_i$, constraining every decoder column $d_i$ to unit $\ell_2$ norm~\citep{bloom2024saelens}.
In diffusion models, raw activations $h_t$ entangle structural semantics with timestep-dependent noise statistics~\citep{kim2025revelio,tinaz2025emergence}, forcing a single dictionary to track noise-stage drift instead of stable concepts; full forward-diffusion and ReLU SAE equations appear in Appendix~\ref{sec:background}.

\subsection{Image-Space Direction of Deviation}
\label{sec:image_dod}

Following~\citet{beizaee2025correcting}, we inject random spatial masking into the forward diffusion process during training.
Given a clean image $x_0 \sim q(x_0)$, a random mask with ratio $r_{\mathrm{mask}}$ partitions $x_0$ into non-overlapping noisy patches $x_0^n$ and visible patches $x_0^v$.
Only the noisy patches undergo forward diffusion, while the visible patches stay clean across all timesteps:
\begin{equation}
q(x_t^k \mid x_0^k) =
\begin{cases}
\mathcal{N}\!\left(x_t^n;\, \sqrt{\bar{\alpha}_t}\, x_0^n,\, (1 - \bar{\alpha}_t) I\right), & \text{if } k = n, \\
x_0^v, & \text{otherwise.}
\end{cases}
\label{eq:masked_forward}
\end{equation}
Visible patches stay fixed as spatial context across $t$, while noisy patches carry the temporal drift.

For the noisy patches, we rewrite the forward marginal (Appendix~\ref{sec:background}, Eq.~(\ref{eq:x_t_marginal})) to isolate the deviation $x_t^n - x_0^n$:
\begin{equation}
x_t^n = x_0^n + \sqrt{1-\bar{\alpha}_t}\left(\epsilon - \frac{1-\sqrt{\bar{\alpha}_t}}{\sqrt{1-\bar{\alpha}_t}}\, x_0^n\right).
\label{eq:x_t_n_explicit}
\end{equation}
Factoring out the schedule scale $\sqrt{1-\bar{\alpha}_t}$ defines the normalized image-space Direction of Deviation $\eta$:
\begin{equation}
\eta = \epsilon - \frac{1-\sqrt{\bar{\alpha}_t}}{\sqrt{1-\bar{\alpha}_t}}\, x_0^n = \frac{x_t^n - x_0^n}{\sqrt{1 - \bar{\alpha}_t}}.
\label{eq:eta}
\end{equation}
Dividing by $\sqrt{1-\bar{\alpha}_t}$ standardizes the schedule-induced magnitude across timesteps and shifts the diffusion target from instantaneous noise prediction to target-oriented recovery.

\paragraph{Scope and role of $x_0$.}
Throughout this paper, $x_0$ denotes the observed clean image being interpreted, not an extra label or privileged supervision.
We form $x_t$ by noising $x_0$, and DoD describes how a frozen denoiser recovers $x_0$ from its coupled noised states.
During steering, we amplify selected SAE components of this recovery direction and add the decoded change back to the current hidden state.
Our intended setting is patient-specific interpretation of observed scans during image recovery, rather than unconditional synthesis from pure noise without patient-specific context.

\subsection{Piecewise DoD Targets in Latent Space}
\label{sec:latent_dod}

SAE interpretability operates on internal denoiser activations rather than raw pixels.
Let $h_t^n$ denote the hidden activation extracted at a fixed denoiser layer from the masked input $x_t$ at timestep $t$.
A direct latent analogue anchors every deviation to the clean-state activation $h_0^n$:
\begin{equation}
\eta_{\mathrm{hidden}} = \frac{h_t^n - h_0^n}{\sqrt{1 - \bar{\alpha}_t}}, \quad t > 0.
\label{eq:eta_hidden_initial}
\end{equation}
This global latent DoD is an empirical transfer of Eq.~(\ref{eq:eta}), not a closed-form identity.
At large $t$, $h_t^n$ and $h_0^n$ arise under distant timestep embeddings and can lie in misaligned local feature geometries.

To reduce this mismatch, we replace the global anchor $h_0^n$ with a local trajectory segment of length $s$.
For any $t > 0$, define the preceding boundary timestep $b = \max(t - s, 0)$, where $x_b$ and $x_t$ are sampled along the same noise-coupled forward trajectory (Algorithm~\ref{alg:dod_sae_training}).
The Piecewise DoD-SAE reconstruction target is
\begin{equation}
\eta_{\mathrm{hidden}}^{(s)} = \frac{h_t^n - h_b^n}{\sqrt{1 - \bar{\alpha}_t / \bar{\alpha}_b}}, \quad b = \max(t - s, 0).
\label{eq:eta_hidden_piecewise}
\end{equation}
The denominator is the diffusion-schedule scale for the segment from $b$ to $t$.
Appendix~\ref{subsec:app_latent_dod} verifies empirically that this local schedule factor tracks hidden-residual norms across layers and cohorts.

We sample $t \in \{1, \dots, T\}$ uniformly and train the SAE to reconstruct $\eta_{\mathrm{hidden}}^{(s)}$ instead of $h_t^n$.
All compared SAE variants share the same frozen denoiser, training images, spatial masks, and SAE architecture; only the reconstruction target changes.
Evaluating $(h_b^n, h_t^n)$ requires one extra frozen-denoiser forward pass without gradients and adds zero trainable parameters.
Let $c_{\mathrm{sae}}$ and $c_{\mathrm{den}}$ denote one SAE pass and one frozen-denoiser pass; training or steering then costs $O(c_{\mathrm{sae}} + 2c_{\mathrm{den}})$ versus $O(c_{\mathrm{sae}} + c_{\mathrm{den}})$ for a standard SAE, independent of $s$ and $T$.
We denote the three variants as \textbf{Standard SAE (\ssae)}, \textbf{Global DoD-SAE (\gdod)}, and \textbf{Piecewise DoD-SAE (\pdod)}.

\subsection{Evaluation Protocol}
\label{sec:evaluation_metrics}

Let $\mathcal{D}$ denote the evaluation dataset.
A useful diffusion SAE dictionary should identify stable latent directions across timesteps, induce consistent image-space edits under steering, and preserve class-relevant evidence after guided generation.
We translate these three requirements into concrete quantitative criteria below, pairing dataset-level latent overlap with image-space steering consistency and downstream classifier probes.

\paragraph{Temporal stability of latent identities (Q1).}
At each sampled timestep $t$, we form noisy inputs $x_t$, rank low-entropy SAE latents by timestep-specific significance (Appendix~\ref{sec:app_latent_selection}), and record the top-$K$ latent index set $S_t^K$.
Agreement between timesteps $t_i$ and $t_j$ is measured by set IoU:
\begin{equation}
\mathrm{IoU}\!\left(S_{t_i}^K, S_{t_j}^K\right) = \frac{\left|S_{t_i}^K \cap S_{t_j}^K\right|}{\left|S_{t_i}^K \cup S_{t_j}^K\right|}.
\label{eq:iou_stability}
\end{equation}
We use dataset-level ranking as the primary IoU metric so comparisons stay fair across ReLU and TopK SAEs.
Per-sample top-$K$ overlap can inflate scores at large $K$ for highly sparse TopK models because many unselected coordinates are exact zeros.
We report per-sample IoU separately as a supplementary diagnostic in Appendix~\ref{sec:app_temporal_metric_diagnostics}.

\paragraph{Image-space steering consistency (Q2).}
For steering tests, we select a single dataset-global latent set $S_{\mathrm{global}}^K$ on the validation split and hold it fixed across all timesteps.
Algorithm~\ref{alg:steering_operator} (Appendix~\ref{subsec:app_piecewise_dod}) specifies the hook intervention: each method maps $h_t$ to its SAE input space, scales coordinates in $S_{\mathrm{global}}^K$ by a fixed gain $r$, maps the decoded delta back to $h_t'$, and resumes the frozen denoiser.
Because Eq.~(\ref{eq:eta_hidden_piecewise}) applies independently to each pair $(h_b, h_t)$ without recursive propagation, normalization error does not accumulate across steps during IoU or SSC evaluation.
Given the steered denoiser output $\eta(t)$, we compute the single-step clean estimate $\hat{x}_0(t) = x_t - \sqrt{1-\bar{\alpha}_t}\,\eta(t)$ and define Semantic Steering Consistency (SSC) via Structural Similarity Index Measure (SSIM)~\citep{wang2004ssim} and Learned Perceptual Image Patch Similarity (LPIPS)~\citep{zhang2018lpips}:
\begin{equation}
\mathrm{SSC}^{\phi}_{i,j} = \mathbb{E}_{x \sim \mathcal{D}}\!\left[\phi\!\left(\hat{x}_0(t_i), \hat{x}_0(t_j)\right)\right], \qquad
\phi \in \{\mathrm{SSIM}, \mathrm{LPIPS}\}.
\label{eq:ssc_unified}
\end{equation}
Higher $\mathrm{SSC}^{\mathrm{SSIM}}$ and lower $\mathrm{SSC}^{\mathrm{LPIPS}}$ indicate stronger image-space consistency across timesteps.

Because raw gain scales $r$ vary widely across SAE architectures and reconstruction targets, comparing methods at identical numerical $r$ is invalid.
Throughout this paper, we adopt \emph{random-baseline calibration} as our primary steering protocol unless explicitly specified otherwise: we align each method's operating gain $r$ using random top-$K$ latent selection so that random latents induce a comparable SSC degradation relative to the no-steer baseline (full gain-sweep alignment curves for baselines and normalization ablations appear in Appendix~\ref{sec:app_temporal_metric_diagnostics}, Figures~\ref{fig:ssc_gain_curves} and~\ref{fig:app_norm_ablation_gain}).

As a complementary check that eliminates confounding from base reconstruction smoothness or gain scaling, \emph{matched effect-$\ell_2$ calibration} computes the steering difference $\Delta x_t = \hat{x}_0^{\mathrm{steer}}(t) - \hat{x}_0^{\mathrm{no\text{-}steer}}(t)$ and tunes each method's gain to match target image-space perturbation magnitudes $\|\Delta x_t\|_2$.
Whenever matched effect-$\ell_2$ calibration is used, we label it explicitly and report both SSC and effect-only directional cosine similarity across timesteps.

\paragraph{Retention of class-relevant evidence (Q3).}
Finally, we test whether steered images remain diagnostically informative under downstream classifiers.
Starting from real training scans, we run the reverse process while injecting the reconstructed signal from $S_{\mathrm{global}}^K$ along the trajectory.
We train classifiers only on these guided images under matched sample counts and evaluate top-1 accuracy and macro-F1 using ConvNeXt~\citep{liu2022convnext}, VMamba~\citep{liu2024vmamba}, Vision Mamba (ViM)~\citep{zhu2024vim}, and OverLoCK~\citep{lou2025overlock}.

\section{Experiments}
\label{sec:experiments}

\subsection{Experimental Setup}
\label{sec:experimental_setup}

\paragraph{Datasets.}
Our primary experiments use three clinical liver MRI benchmarks: \lld~\citep{lou2025sdr}, \zsh~\citep{sun2022deep}, and \wch~\citep{pang2025interpretable}.
All three datasets provide diagnostic class labels, and \lld also provides coarse rectangular lesion region-of-interest (ROI) annotations for spatial checks.
To test domain and architecture transfer beyond liver MRI, we also evaluate \mvtec~\citep{bergmann2019mvtec} with Latent Diffusion Model (LDM)~\citep{rombach2022high} and Diffusion Transformer (DiT)~\citep{peebles2023dit} backbones, as well as Downsampled ImageNet-64~\citep{chrabaszcz2017downsampled} using Stable Diffusion (Appendix~\ref{sec:app_mvtec_generalization_section}).

\paragraph{Model and SAE configuration.}
For liver MRI, we train a class-conditioned U-Net denoiser~\citep{ronneberger2015unet,dhariwal2021diffusion} over $T{=}4000$ timesteps with random masking ratio $r_{\mathrm{mask}}{=}0.5$, and use 250-step Denoising Diffusion Implicit Models (DDIM) sampling~\citep{song2021ddim} for guided generation in Q3.
All main SAEs hook \texttt{middle\_block.1} ($d_{\mathrm{in}}{=}512$) with a $64\times$ expansion factor ($32{,}768$ latents) and unit-$\ell_2$ decoder-column normalization~\citep{bloom2024saelens}.
Default \pdod uses a ReLU SAE with $s{=}500$ across all three liver MRI datasets, trained with AdamW~\citep{loshchilov2019adamw} at learning rate $10^{-4}$ and batch size 128.

\paragraph{Baselines and protocol scope.}
We compare against \saeuron~\citep{cywinski2025saeuron} and \difflens~\citep{shi2025dissecting} alongside our internal ablations (\ssae and \gdod).
We omit CASL~\citep{he2026casl}, TIDE~\citep{huang2026tide}, and Residualized Temporal SAE~\citep{yeung2026residualized} from quantitative tables because public training code is unavailable.
Throughout the main experiments, \ssae appears in the pairwise IoU matrix (Figure~\ref{fig:iou_heatmap}) and downstream classification (Table~\ref{tab:augmentation_results}), while \gdod appears in our cross-dataset IoU/SSC tables (Tables~\ref{tab:ssc_iou_summary} and~\ref{tab:cross_dataset_ssc_iou_summary}, and Appendix Table~\ref{tab:app_mvtec_generalization}); gain sweeps focus on \pdod versus external baselines.
Unless explicitly marked as matched effect-$\ell_2$, all reported steering metrics follow our default random-baseline calibration (\S\ref{sec:evaluation_metrics}).
Training hyperparameters, patient-disjoint splits, and classifier setups appear in Appendix~\ref{sec:appendix_training_details}.

\subsection{Temporal Stability and Steering on Liver MRI}
\label{sec:main_results}

\begin{figure}[t]
  \centering
  \includegraphics[width=\linewidth]{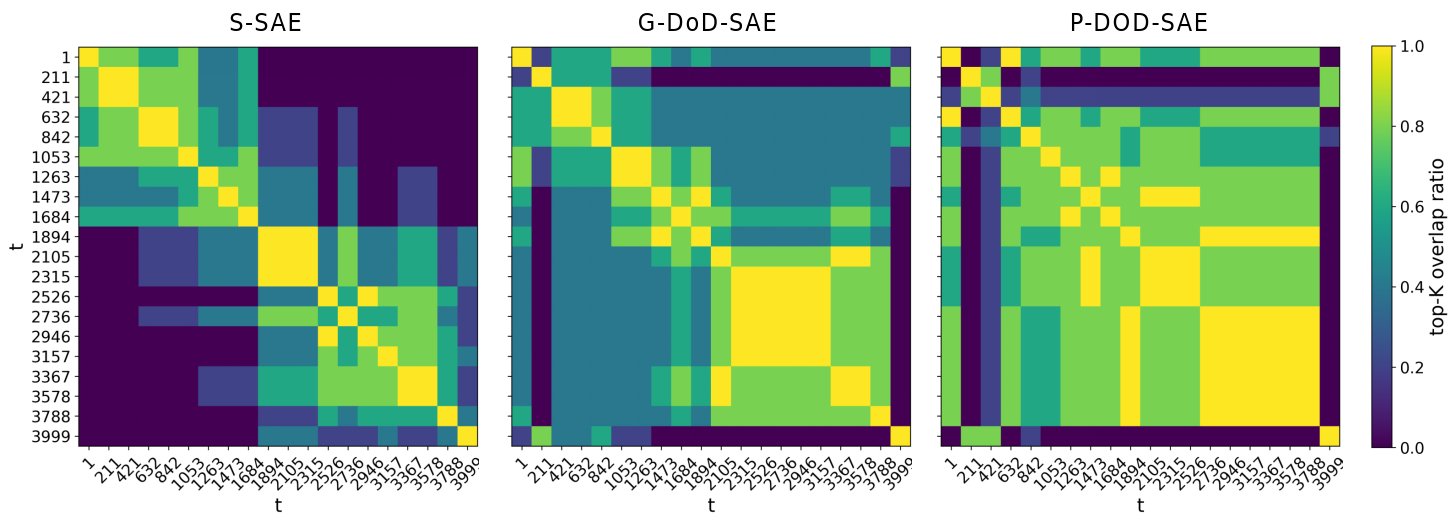}
  \caption{Pairwise top-$K$ latent IoU matrices across timesteps on \lld ($K{=}5$). Higher values indicate stronger cross-timestep overlap of dominant sparse directions. \pdod maintains high overlap over a broader intermediate-timestep region than \ssae and \gdod.}
  \label{fig:iou_heatmap}
\end{figure}

\begin{table}[t]
  \centering
  \renewcommand{\arraystretch}{1.20}
  \footnotesize
  \setlength{\tabcolsep}{4pt}
  \caption{Temporal stability (IoU) and steering consistency (SSC) on \lld across top-$K$ budgets (all metrics in \%). Lower LPIPS and higher SSIM and IoU are better.}
  \label{tab:ssc_iou_summary}
  \resizebox{\linewidth}{!}{%
  \begin{tabular}{lcccccc}
    \toprule
    & \multicolumn{2}{c}{Top-5} & \multicolumn{2}{c}{Top-50} & \multicolumn{2}{c}{Top-100} \\
    \cmidrule(lr){2-3} \cmidrule(lr){4-5} \cmidrule(lr){6-7}
    Method & LPIPS $\downarrow$ / SSIM $\uparrow$ & IoU $\uparrow$ & LPIPS $\downarrow$ / SSIM $\uparrow$ & IoU $\uparrow$ & LPIPS $\downarrow$ / SSIM $\uparrow$ & IoU $\uparrow$ \\
    \midrule
    \saeuron & 49.6\std{0.1} / 58.8\std{2.6} & 30.1\std{0.1} & 38.0\std{0.2} / 67.1\std{0.1} & 71.6\std{0.5} & 37.9\std{0.2} / 67.1\std{0.1} & 71.9\std{0.2} \\
    \difflens & 36.4\std{0.2} / 69.0\std{0.4} & 35.5\std{1.3} & 35.8\std{0.1} / 69.6\std{0.1} & 61.8\std{0.8} & 35.8\std{0.1} / 69.6\std{0.1} & 71.0\std{0.6} \\
    \gdod & 23.1\std{1.2} / 74.9\std{1.4} & 72.1\std{1.1} & 17.8\std{1.0} / 77.4\std{1.3} & 64.7\std{0.4} & 16.3\std{0.7} / 79.5\std{0.8} & 73.1\std{0.6} \\
    \pdod & \textbf{19.8\std{0.9} / 77.2\std{0.9}} & \textbf{88.5}\std{1.3} & \textbf{16.5\std{0.7} / 79.4\std{0.8}} & \textbf{90.5}\std{0.2} & \textbf{15.7\std{0.3} / 79.8\std{0.6}} & \textbf{78.7}\std{0.2} \\
    \bottomrule
  \end{tabular}%
  }
\end{table}

\paragraph{Latent-identity stability (Q1).}
Table~\ref{tab:ssc_iou_summary} summarizes latent IoU and image-space SSC on \lld.
At $K{=}5$, \pdod reaches 88.5\% IoU, outperforming \gdod (72.1\%), \difflens (35.5\%), and \saeuron (30.1\%).
It also leads at $K{=}50$ (90.5\%) and $K{=}100$ (78.7\%), so the stability gain holds across sparsity budgets.
Figure~\ref{fig:iou_heatmap} plots the pairwise IoU matrices: \pdod keeps high overlap across intermediate timesteps where \ssae decorrelates (25.3\% mean IoU).

\begin{figure}[ht]
  \centering
  \includegraphics[width=\linewidth]{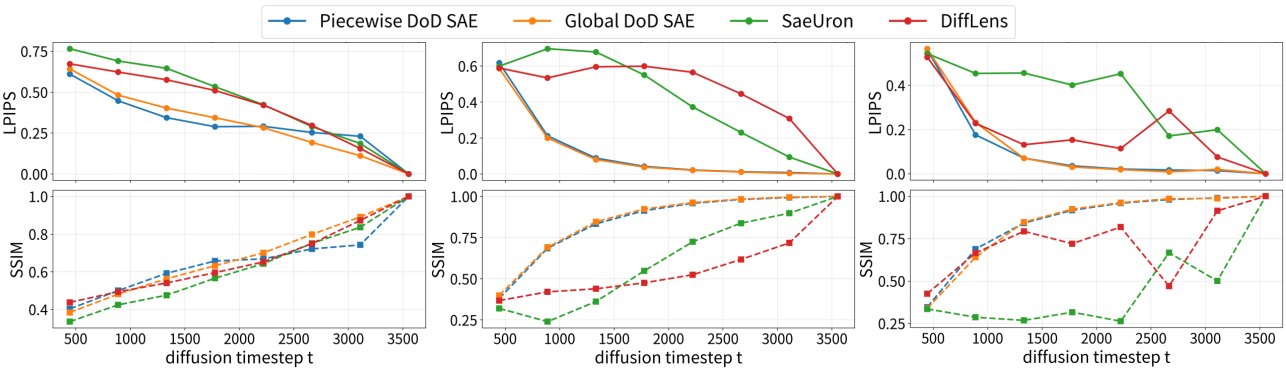}
  \caption{SSC trajectories across timesteps on \lld (left), \zsh (middle), and \wch (right). DoD-SAE variants stabilize earlier along the denoising path than \saeuron and \difflens.}
  \label{fig:steer_consistency}
\end{figure}

\begin{table}[ht]
  \centering
  \renewcommand{\arraystretch}{1.07}
  \small
  \setlength{\tabcolsep}{5pt}
  \caption{Cross-timestep steering consistency (SSC) and top-$K$ latent IoU ($K{=}5$) on \zsh and \wch (all metrics in \%). \pdod achieves the lowest LPIPS and highest SSIM and IoU on both additional liver MRI cohorts.}
  \label{tab:cross_dataset_ssc_iou_summary}
  \begin{tabular}{l*{6}{c}}
    \toprule
    & \multicolumn{3}{c}{\zsh} & \multicolumn{3}{c}{\wch} \\
    \cmidrule(lr){2-4} \cmidrule(lr){5-7}
    Method & LPIPS $\downarrow$ & SSIM $\uparrow$ & IoU $\uparrow$ & LPIPS $\downarrow$ & SSIM $\uparrow$ & IoU $\uparrow$ \\
    \midrule
    \saeuron & 52.5\std{7.7} & 51.8\std{2.3} & 20.8\std{1.6} & 30.4\std{3.6} & 50.9\std{7.3} & 6.3\std{0.2} \\
    \difflens & 51.2\std{9.2} & 54.2\std{5.2} & 17.2\std{0.7} & 16.6\std{0.3} & 78.0\std{0.5} & 14.6\std{1.2} \\
    \gdod & 43.9\std{0.9} & 58.3\std{5.6} & 47.5\std{5.1} & 30.4\std{4.2} & 70.0\std{4.5} & 25.8\std{1.5} \\
    \pdod & \textbf{43.1}\std{0.1} & \textbf{59.4}\std{4.5} & \textbf{49.8}\std{6.5} & \textbf{16.1}\std{0.3} & \textbf{81.4}\std{0.8} & \textbf{47.4}\std{14.9} \\
    \bottomrule
  \end{tabular}
\end{table}

\paragraph{Image-space steering consistency (Q2).}
Under random-baseline calibration, Figure~\ref{fig:steer_consistency} plots SSC trajectories across timesteps on all three liver MRI benchmarks, and Table~\ref{tab:cross_dataset_ssc_iou_summary} summarizes results on \zsh and \wch.
\pdod achieves the strongest LPIPS, SSIM, and IoU across all three cohorts.
Appendix~\ref{sec:app_temporal_metric_diagnostics} (Figures~\ref{fig:ssc_gain_curves} and~\ref{fig:app_norm_ablation_gain}) details the full gain sweeps used to align each method on the random top-$K$ curve, confirming that low-entropy \pdod latents separate cleanly from both random steering and the no-steer baseline, whereas \saeuron and \difflens respond weakly or degrade at higher gains.

\begin{figure}[ht]
  \centering
  \includegraphics[width=\linewidth]{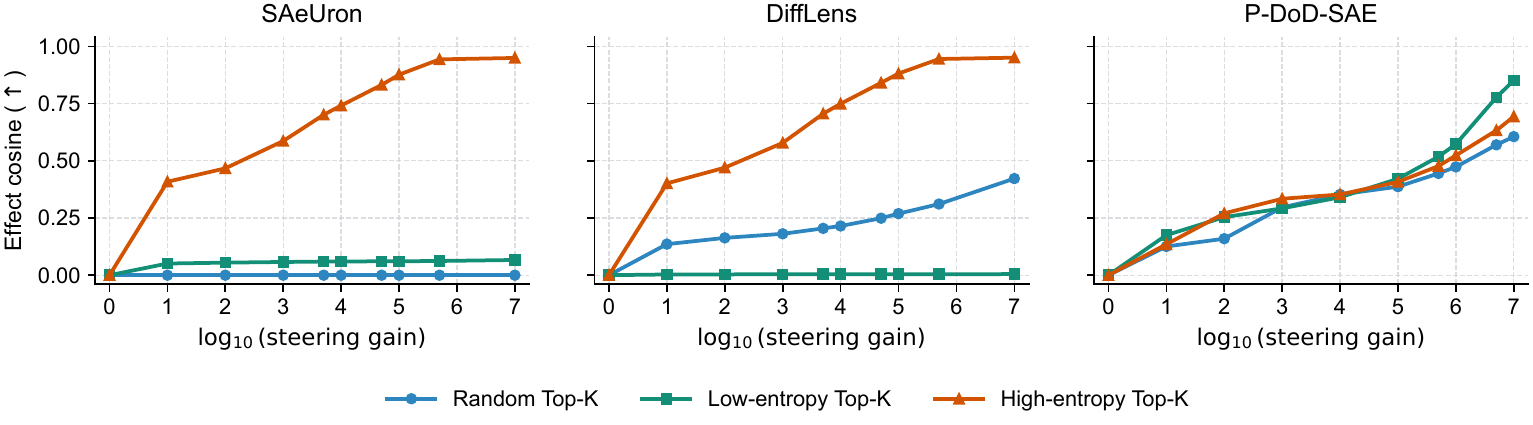}
  \caption{Effect-only steering consistency on \lld. We compute $\Delta x_t = \hat{x}_0^{\mathrm{steer}}(t) - \hat{x}_0^{\mathrm{no\text{-}steer}}(t)$ and report pairwise cosine similarity across timesteps. \pdod maintains higher directional alignment across the full gain sweep.}
  \label{fig:effect_cosine_gain}
\end{figure}

\begin{table}[ht]
  \centering
  \renewcommand{\arraystretch}{1.12}
  \scriptsize
  \setlength{\tabcolsep}{3pt}
  \caption{Matched effect-$\ell_2$ comparison on \lld across five target perturbation norms $\|\Delta x_t\|_2$ (each reachable target matched within 2.2\%). Cells report effect cosine $\uparrow$ / SSC LPIPS $\downarrow$ / SSC SSIM $\uparrow$ (\%); ``--'' marks unreachable targets.}
  \label{tab:app_matched_effect_l2}
  \resizebox{\linewidth}{!}{%
  \begin{tabular}{lccccc}
    \toprule
    Method & $\ell_2{\approx}0.0026$ & $\ell_2{\approx}0.0093$ & $\ell_2{\approx}0.0316$ & $\ell_2{\approx}0.148$ & $\ell_2{\approx}0.347$ \\
    \midrule
    \pdod
      & \textbf{0.292} / 40.4 / \textbf{66.6}
      & \textbf{0.341} / 40.4 / \textbf{66.8}
      & \textbf{0.422} / \textbf{36.4} / 65.5
      & \textbf{0.573} / \textbf{32.2} / \textbf{66.0}
      & \textbf{0.852} / \textbf{20.3} / \textbf{75.7} \\
    \saeuron
      & 0.060 / 40.4 / 66.5
      & 0.061 / \textbf{39.5} / 66.4
      & 0.063 / 39.7 / \textbf{66.5}
      & 0.067 / 45.5 / 62.3
      & 0.073 / 50.7 / 57.2 \\
    \difflens
      & 0.005 / \textbf{40.4} / 66.5
      & 0.005 / 40.5 / 66.3
      & 0.005 / 41.2 / \textbf{66.5}
      & --
      & -- \\
    \bottomrule
  \end{tabular}%
  }
\end{table}

Under matched effect-$\ell_2$ calibration, Figure~\ref{fig:effect_cosine_gain} tracks directional cosine similarity on $\Delta x_t$ across gains, and Table~\ref{tab:app_matched_effect_l2} compares all methods at five target $\|\Delta x_t\|_2$ levels from the \pdod sweep (matching every reachable target within 2.2\%).
At every reachable magnitude, \pdod achieves higher effect cosine (0.292 to 0.852 versus at most 0.073 for \saeuron and 0.005 for \difflens) and stronger SSC at large effects, while \saeuron degrades and \difflens saturates early.

\begin{figure}[ht]
  \centering
  \includegraphics[width=0.97\linewidth]{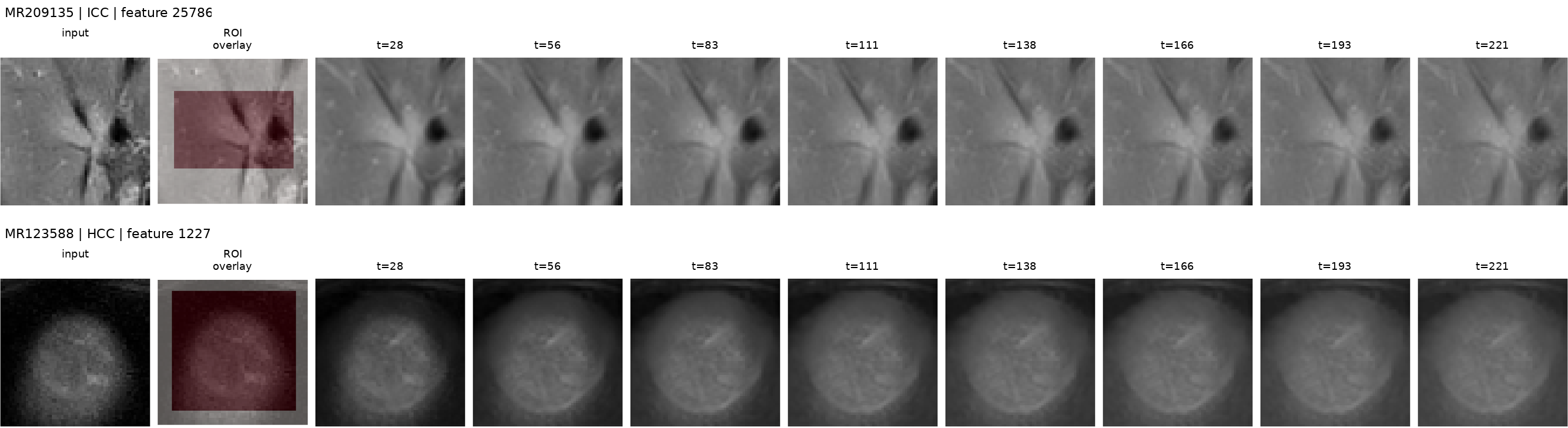}
  \caption{Qualitative \lld case studies reviewed by two physicians for low-entropy \pdod latents across denoising start times. \textbf{Top:} intrahepatic cholangiocarcinoma (feature 25786) modulates lesion contrast inside the ROI. \textbf{Bottom:} hepatocellular carcinoma (feature 1227) aligns with \emph{mosaic appearance}~\citep{chartampilas2022current}, altering intratumoral texture while preserving nearby liver tissue.}
  \label{fig:app_medical_case_studies}
\end{figure}

Figure~\ref{fig:app_medical_case_studies} presents representative \lld case studies reviewed qualitatively by two physicians.
In the hepatocellular carcinoma (HCC) example (feature 1227), steering modulates heterogeneous intratumoral compartments consistent with \emph{mosaic appearance}~\citep{chartampilas2022current} while preserving surrounding anatomy.
A second HCC feature in Appendix~\ref{sec:appendix_full_visuals} (Figure~\ref{fig:label_6}) modulates peripheral boundary contrast consistent with \emph{capsule appearance and integrity}~\citep{chartampilas2022current}.
These examples provide qualitative concept-level illustration alongside the spatial ROI diagnostics in Appendix~\ref{sec:app_temporal_metric_diagnostics}, rather than a blinded quantitative reader study.

\paragraph{Retention of class-relevant evidence (Q3).}
Table~\ref{tab:augmentation_results} compares Real-only training with guided-only training under matched sample budgets across four classifier architectures.
\pdod achieves the highest guided-only scores on most \lld and \zsh settings.
On \wch, per-classifier winners vary, yet \pdod achieves the highest four-classifier average (74.8\% accuracy / 72.4\% F1), ahead of \difflens (72.8\% / 70.1\%) and \saeuron (68.9\% / 67.3\%).
Table~\ref{tab:app_lld_topk100_cls} in Appendix~\ref{sec:app_norm_ablation_gain} confirms that \pdod also leads across all four classifiers at $K{=}100$.

\begin{table}[ht]
  \centering
  \renewcommand{\arraystretch}{1.08}
  \scriptsize
  \setlength{\tabcolsep}{3pt}
  \caption{Downstream liver MRI classification under matched data budgets ($K{=}5$). Guided-only settings train classifiers solely on steered reverse-process outputs. Each cell reports accuracy $\uparrow$ / F1 $\uparrow$ in \%, with row winners bolded.}
  \label{tab:augmentation_results}
  \resizebox{\linewidth}{!}{%
  \begin{tabular}{llccccc}
    \toprule
    Dataset & Classifier & Real & \ssae & \difflens & \saeuron & \pdod \\
    \midrule
    \multirow{4}{*}{\lld}
     & ConvNeXt & 69.7\std{2.3}/69.1\std{2.5} & 71.7\std{1.3}/71.6\std{1.5} & 72.3\std{1.7}/\textbf{72.5}\std{1.7} & \textbf{72.4}\std{2.5}/72.4\std{2.6} & 71.2\std{2.0}/71.8\std{1.9} \\
     & VMamba & 64.6\std{2.6}/64.6\std{2.7} & 70.5\std{1.5}/70.5\std{1.6} & 70.2\std{2.7}/70.1\std{2.8} & 70.0\std{3.5}/69.9\std{3.7} & \textbf{71.1}\std{2.9}/\textbf{71.2}\std{3.1} \\
     & ViM & 67.6\std{2.3}/64.5\std{1.8} & 65.7\std{4.2}/65.5\std{4.4} & 67.0\std{1.9}/67.0\std{1.8} & 64.9\std{1.8}/64.9\std{1.8} & \textbf{71.8}\std{2.3}/\textbf{71.9}\std{2.3} \\
     & OverLoCK & 69.5\std{1.6}/69.6\std{1.5} & 69.5\std{2.1}/69.6\std{2.3} & 70.7\std{2.7}/70.4\std{2.8} & 68.8\std{1.2}/68.5\std{1.8} & \textbf{73.0}\std{1.9}/\textbf{73.1}\std{2.7} \\
    \midrule
    \multirow{4}{*}{\zsh}
     & ConvNeXt & 64.7\std{6.2}/64.0\std{6.7} & 66.9\std{1.4}/68.0\std{1.5} & 67.2\std{4.1}/68.6\std{4.7} & 58.6\std{5.1}/57.9\std{5.5} & \textbf{72.2}\std{4.8}/\textbf{69.6}\std{3.2} \\
     & VMamba & 85.5\std{3.1}/81.2\std{3.8} & 82.5\std{6.9}/79.0\std{9.9} & 83.6\std{6.0}/81.5\std{4.4} & 80.2\std{6.6}/77.5\std{5.8} & \textbf{88.8}\std{3.5}/\textbf{86.2}\std{4.2} \\
     & ViM & 74.1\std{2.5}/67.5\std{1.2} & 82.5\std{2.4}/82.1\std{2.5} & 79.1\std{6.0}/78.1\std{5.5} & \textbf{84.4}\std{7.3}/\textbf{83.6}\std{7.1} & 80.0\std{3.6}/81.9\std{3.8} \\
     & OverLoCK & 80.0\std{3.5}/77.1\std{1.2} & 76.1\std{5.4}/74.8\std{5.4} & 75.6\std{1.6}/75.3\std{4.6} & 82.2\std{6.8}/82.8\std{6.0} & \textbf{85.0}\std{6.7}/\textbf{84.4}\std{6.1} \\
    \midrule
    \multirow{4}{*}{\wch}
     & ConvNeXt & 67.7\std{6.2}/67.3\std{6.0} & 67.9\std{3.3}/64.6\std{4.1} & \textbf{76.8}\std{4.5}/\textbf{76.4}\std{4.1} & 67.7\std{5.6}/63.1\std{5.8} & 72.4\std{6.7}/69.8\std{6.0} \\
     & VMamba & 67.2\std{7.9}/66.7\std{7.8} & 72.4\std{5.3}/67.2\std{8.2} & 66.8\std{3.7}/61.5\std{4.5} & 65.6\std{2.1}/65.8\std{2.3} & \textbf{77.5}\std{8.2}/\textbf{74.0}\std{9.4} \\
     & ViM & 72.5\std{8.1}/72.7\std{8.1} & 69.2\std{8.2}/67.0\std{9.6} & \textbf{74.4}\std{10.1}/72.7\std{8.8} & 67.0\std{4.8}/66.6\std{4.4} & 74.2\std{5.8}/\textbf{72.9}\std{5.3} \\
     & OverLoCK & 72.2\std{2.6}/69.5\std{4.2} & 68.3\std{7.5}/65.8\std{6.7} & 73.3\std{7.2}/69.6\std{10.5} & \textbf{75.3}\std{7.4}/\textbf{73.5}\std{6.7} & 74.9\std{5.7}/72.9\std{5.3} \\
    \bottomrule
  \end{tabular}%
  }
\end{table}

\subsection{Design Ablations and Controls}
\label{sec:sae_baseline_and_arch}

\paragraph{Masking, residualization, and normalization.}
Table~\ref{tab:ablation_norm_mask} isolates each design component on \lld.
Removing random masking drops IoU from 88.5\% to 71.4\%.
Replacing raw $h_t$ (\ssae, 25.3\% mean pairwise IoU) with the unnormalized local residual (\texttt{no norm}) lifts IoU to 84.4\%.
Adding analytic schedule normalization further improves LPIPS/SSIM/IoU from 26.3/69.6/84.4 to 19.8/77.2/88.5, and Appendix~\ref{sec:app_temporal_metric_diagnostics} (Figure~\ref{fig:app_norm_ablation_gain}) confirms this separation across random-calibrated steering gains.

For the z-score and whitening baselines in Table~\ref{tab:ablation_norm_mask}, we run 15 calibration epochs on the training split to estimate per-channel means and standard deviations (z-score) or regularized channel covariance (whitening) over samples and spatial tokens.
We initialize the decoder bias with the geometric median and freeze these statistics during SAE training.
Both data-dependent normalizations drop IoU sharply (18.2\% and 15.2\%), likely because statistics estimated over random timestep pairs absorb stochastic diffusion noise in addition to temporal scale.
Our analytic schedule factor avoids statistical estimation altogether.

\begin{table}[ht]
  \centering
  \renewcommand{\arraystretch}{1.10}
  \footnotesize
  \begin{minipage}[t]{0.48\textwidth}
    \centering
    \setlength{\tabcolsep}{4pt}
    \caption{Component ablation on \lld (\%). Removing random masking lowers IoU, while z-score or whitening calibration collapses latent overlap; analytic schedule normalization gives the best balance.}
    \label{tab:ablation_norm_mask}
    \begin{tabular}{@{}lccc@{}}
      \toprule
      Setting & LPIPS $\downarrow$ & SSIM $\uparrow$ & IoU $\uparrow$ \\
      \midrule
      W/o mask & 20.1 & 76.3 & 71.4 \\
      Z-score & 32.8 & 62.8 & 18.2 \\
      Whitening & 22.3 & 74.7 & 15.2 \\
      No norm & 26.3 & 69.6 & 84.4 \\
      \midrule
      \pdod & \textbf{19.8} & \textbf{77.2} & \textbf{88.5} \\
      \bottomrule
    \end{tabular}
  \end{minipage}\hfill
  \begin{minipage}[t]{0.48\textwidth}
    \centering
    \setlength{\tabcolsep}{4pt}
    \caption{Piecewise interval ablation on \lld (\%). Very short intervals weaken image-space SSC, whereas large intervals reduce latent IoU; $s{=}500$ achieves the strongest results on all three metrics.}
    \label{tab:piecewise_step_metrics}
    \begin{tabular}{@{}lccc@{}}
      \toprule
      Interval & LPIPS $\downarrow$ & SSIM $\uparrow$ & IoU $\uparrow$ \\
      \midrule
      $s=100$ & 36.1 & 60.9 & 85.9 \\
      $s=200$ & 29.1 & 68.4 & 86.2 \\
      \midrule
      $s=500$ & \textbf{19.8} & \textbf{77.2} & \textbf{88.5} \\
      $s=1000$ & 41.9 & 58.8 & 65.7 \\
      $s=2000$ & 22.5 & 75.9 & 65.6 \\
      \bottomrule
    \end{tabular}
  \end{minipage}
\end{table}

\paragraph{Controlling for paired-state access.}
Because \pdod accesses both $h_b$ and $h_t$, we test whether paired-state access alone explains its advantage.
We retrain \saeuron with the exact same $(x_b, x_t)$ pairs, frozen denoiser passes, TopK architecture, and dictionary width, replacing only its target $h_t$ with the unnormalized paired residual $h_t - h_b$.
Table~\ref{tab:paired_control} shows that paired states lift \saeuron from 30.1\% to 43.2\% at $K{=}5$, yet it still trails \pdod (88.5\%) by over 45 points and also stays below \pdod at $K{=}50$ and $K{=}100$.
Thus, the cleaner reference state alone does not explain the temporal-stability gain.

\paragraph{Interval size and hook-layer depth.}
Table~\ref{tab:piecewise_step_metrics} sweeps the interval $s$ on \texttt{middle\_block.1}: very small intervals weaken image-space SSC, whereas large intervals weaken latent IoU.
To test interaction with network depth, Table~\ref{tab:layer_interval_grid} evaluates $s \in \{500, 1000\}$ across three hook layers (\texttt{input\_blocks.15}, \texttt{middle\_block.1}, and \texttt{output\_blocks.1}).
At $s{=}500$, \texttt{middle\_block.1} attains the highest latent IoU (88.5\%) while \texttt{output\_blocks.1} attains the best image-space SSC (16.3\% LPIPS / 80.0\% SSIM).
Across all three tested hook layers on \lld, $s{=}500$ outperforms $s{=}1000$ on every metric, indicating consistent interval preference across network depth.

\begin{table}[ht]
  \centering
  \renewcommand{\arraystretch}{1.10}
  \scriptsize
  \begin{minipage}[t]{0.415\textwidth}
    \centering
    \setlength{\tabcolsep}{2.5pt}
    \caption{Paired-state control on \lld (\%). Unnormalized paired residuals lift \saeuron from 30.1\% to 43.2\%, still far below \pdod.}
    \label{tab:paired_control}
    \begin{tabular}{@{}lccc@{}}
      \toprule
      & \multicolumn{3}{c}{Top-$K$ IoU $\uparrow$ (\%)} \\
      \cmidrule(lr){2-4}
      Method & $K{=}5$ & $K{=}50$ & $K{=}100$ \\
      \midrule
      \saeuron & 30.1\std{0.1} & 71.6\std{0.5} & 71.9\std{0.2} \\
      \saeuron + paired & 43.2\std{8.1} & 64.5\std{1.7} & 70.4\std{1.0} \\
      \pdod & \textbf{88.5}\std{1.3} & \textbf{90.5}\std{0.2} & \textbf{78.7}\std{0.2} \\
      \bottomrule
    \end{tabular}
  \end{minipage}\hfill
  \begin{minipage}[t]{0.555\textwidth}
    \centering
    \setlength{\tabcolsep}{2.5pt}
    \caption{Interval and hook-layer grid on \lld (all metrics in \%). Across all three tested hook layers, $s{=}500$ outperforms $s{=}1000$ on every reported metric.}
    \label{tab:layer_interval_grid}
    \begin{tabular}{@{}lcccccc@{}}
      \toprule
      & \multicolumn{3}{c}{$s = 500$} & \multicolumn{3}{c}{$s = 1000$} \\
      \cmidrule(lr){2-4} \cmidrule(lr){5-7}
      Hook layer & IoU $\uparrow$ & LPIPS $\downarrow$ & SSIM $\uparrow$ & IoU $\uparrow$ & LPIPS $\downarrow$ & SSIM $\uparrow$ \\
      \midrule
      \texttt{input\_blocks.15} & 80.4 & 18.4 & 76.2 & 57.6 & 20.2 & 74.7 \\
      \texttt{middle\_block.1} & \textbf{88.5} & 19.8 & 77.2 & 65.7 & 41.9 & 58.8 \\
      \texttt{output\_blocks.1} & 77.5 & \textbf{16.3} & \textbf{80.0} & 61.1 & 27.8 & 71.6 \\
      \bottomrule
    \end{tabular}
  \end{minipage}
\end{table}

\section{Related Work}
\label{sec:related_work}

\paragraph{SAEs for diffusion interpretability.}
SAEs originate from sparse dictionary learning~\citep{olshausen1997sparse,makhzani2014ksparse} and serve widely in language-model mechanistic interpretability~\citep{bricken2023monosemanticity,cunningham2024sparse,rajamanoharan2024improving,rajamanoharan2024jumping,gao2025scaling}, alongside recent work on BatchTopK, Matryoshka, and systematic evaluation benchmarks~\citep{bussmann2024batchtopk,karvonen2024erasure,bussmann2025matryoshka,kantamneni2025useful,karvonen2025saebench,leask2025canonical}.
Recent studies adapt SAEs to diffusion generators by training dictionaries on internal U-Net or $h$-space activations for editing and concept unlearning~\citep{ijishakin2024hspace,cywinski2025saeuron,surkov2025one}, or by training SAEs on DINOv2~\citep{oquab2024dinov2} image embeddings to audit conceptual blindspots of generative models~\citep{bohacek2026uncovering}.
Other pipelines tighten concept alignment via supervision~\citep{cassano2026saemnesia,he2026casl} or pair $k$-sparse codes with gradient attributions~\citep{shi2025dissecting}.
Outside SAEs, related work edits diffusion trajectories through cross-attention, $h$-space geometry, contrastive noise directions, or concept-level data attribution~\citep{meng2022sdedit,hertz2023prompt,kwon2023diffusion,park2023riemannian,dalva2024noiseclr,haas2024discovering,park2026concepttrak}.

\paragraph{Medical diffusion and SAE interpretability.}
Diffusion models are actively explored for medical image synthesis and weakly supervised anomaly detection~\citep{wolleb2022diffusion,wyatt2022anoddpm,pinaya2022brain,kazerouni2023diffusion,beizaee2025correcting}.
In parallel, medical SAE studies decompose fixed foundation-model embeddings in computed tomography (CT) and MRI, mammography, and pathology~\citep{le2024biologically,nakka2025mammo,wesp2026sparse}.
Our setting differs because the interpreted activations evolve along a multi-step denoising trajectory rather than coming from a static encoder.
As noise level shifts along this trajectory, raw activations $h_t^n$ drift continuously, requiring explicit handling of timestep dependence.

\paragraph{Handling timestep dependence.}
Most diffusion-SAE recipes pool raw activations across steps into one dictionary~\citep{cywinski2025saeuron,surkov2025one} or sweep layers and timesteps to chart coarse-to-fine concept emergence~\citep{kim2025revelio,tinaz2025emergence}.
Two recent approaches model temporal structure explicitly.
Residualized Temporal SAE~\citep{yeung2026residualized} removes linearly predictable transitions and combines residuals across the trajectory into a trajectory-level code; by contrast, \pdod keeps each timestep individually addressable under one shared dictionary and normalizes local deviations analytically by the diffusion schedule.
TIDE~\citep{huang2026tide} adds a trainable temporal module inside the SAE for diffusion transformers, whereas \pdod leaves the SAE unchanged and modifies only the reconstruction target.

\section{Conclusion and Discussion}
\label{sec:conclusion}

\paragraph{Limitations.}
Two methodological bounds apply to our current formulation.
First, \pdod inherits the clean-input recovery setting of DoD: it explains how a denoiser recovers an observed scan $x_0$ and does not apply to unconditional generation from pure noise.
Second, caching the reference state $h_b$ requires one extra frozen-denoiser forward pass at each steering step.
On an RTX 4090, this adds about $1.9\times$ wall-clock time and 0.73--0.83 GiB peak memory (Table~\ref{tab:app_steering_compute}).

Two empirical bounds also constrain interpretation of our results.
First, our medical evaluation covers three liver MRI benchmarks, and the representative clinical cases are reviewed qualitatively by two physicians rather than through a blinded multi-reader study; we make no claim of clinical deployment readiness, and any use with patient data must follow institutional privacy governance.
Second, deeper image-adjacent decoder layers (such as \texttt{output\_blocks.7}) exhibit near-global residual scaling (Appendices~\ref{subsec:app_latent_dod} and~\ref{sec:app_norm_ablation_gain}), narrowing the gain of piecewise over global normalization; Appendix~\ref{sec:failure_modes} summarizes all empirical failure modes and diagnostic boundaries.

\paragraph{Conclusion.}
A central takeaway of this study is that temporal instability in diffusion SAEs stems largely from what the dictionary reconstructs, not from insufficient SAE capacity or missing temporal modules.
Reframing the reconstruction target around schedule-normalized local recovery directions stabilizes sparse latent identities without altering the SAE architecture or adding parameters.

In practice, our layer-wise residual-scale diagnostic offers a cheap pretraining check: intermediate bottleneck layers where hidden residuals depart from the global noise schedule benefit most from piecewise normalization, whereas image-adjacent layers are already well served by global normalization.
Extending this target-based view to blinded multi-reader clinical audits, additional modalities such as CT and brain MRI, and trajectory-level steering without a clean anchor remains promising future work.

{\small
\setlength{\bibsep}{1.6pt plus 0.4pt}

}

\clearpage
\appendix
\section*{\Large Appendix}
\vspace{-0.4em}
\begin{tcolorbox}[colback=trBoxBg, colframe=trBoxRule, boxrule=0.5pt, arc=2pt, left=10pt, right=10pt, top=7pt, bottom=7pt]
{\sffamily\small\bfseries\color{trPrimary}Appendix Contents}\par\vspace{3pt}
\small
\begin{tabular}{@{}l@{\hspace{1em}}l@{\hspace{1.5em}}r@{}}
\textbf{A.} & Preliminaries, Derivation, and Algorithms (\S\ref{sec:appendix_dod_derivation}) & p.~\pageref{sec:appendix_dod_derivation} \\
\textbf{B.} & Low-Entropy Latent Selection and Heatmaps (\S\ref{sec:app_latent_selection}) & p.~\pageref{sec:app_latent_selection} \\
\textbf{C.} & Extensibility Checks Across Layers, Budgets, and Architectures (\S\ref{sec:app_norm_ablation_gain}) & p.~\pageref{sec:app_norm_ablation_gain} \\
\textbf{D.} & Transfer to Natural Images and Transformer Backbones (\S\ref{sec:app_mvtec_generalization_section}) & p.~\pageref{sec:app_mvtec_generalization_section} \\
\textbf{E.} & Training, Compute, and Split Details (\S\ref{sec:appendix_training_details}) & p.~\pageref{sec:appendix_training_details} \\
\textbf{F.} & Gain Calibration, Diagnostics, and Failure Modes (\S\ref{sec:app_temporal_metric_diagnostics}) & p.~\pageref{sec:app_temporal_metric_diagnostics} \\
\textbf{G.} & Per-Category Steering Visualizations on \lld (\S\ref{sec:appendix_full_visuals}) & p.~\pageref{sec:appendix_full_visuals} \\
\end{tabular}
\end{tcolorbox}

\section{Preliminaries, Derivation, and Algorithms}
\label{sec:appendix_dod_derivation}

\subsection{Diffusion and Sparse Autoencoder Preliminaries}
\label{sec:background}

Diffusion models pair a forward noising chain with a learned reverse denoising process~\citep{sohl2015deep,ho2020denoising,nichol2021improved}.
Let $x_0 \sim q(x_0)$ be a clean image.
The forward process injects Gaussian noise over $T$ discrete timesteps to produce noisy states $x_1, \dots, x_T$:
\begin{equation}
q(x_t \mid x_{t-1}) = \mathcal{N}\!\left(x_t;\, \sqrt{1-\beta_t}\, x_{t-1},\, \beta_t I\right),
\label{eq:forward_markov}
\end{equation}
where $\beta_t \in (0, 1)$ is the predefined variance schedule~\citep{ho2020denoising,nichol2021improved}.
With $\bar{\alpha}_t = \prod_{i=1}^t (1-\beta_i)$, any state $x_t$ can be sampled directly from $x_0$ as
\begin{equation}
x_t = \sqrt{\bar{\alpha}_t}\, x_0 + \sqrt{1-\bar{\alpha}_t}\, \epsilon, \quad \epsilon \sim \mathcal{N}(0, I).
\label{eq:x_t_marginal}
\end{equation}
During reverse denoising, a U-Net or transformer network $\epsilon_\theta(x_t, t)$~\citep{ronneberger2015unet,dhariwal2021diffusion,peebles2023dit} approximates the reverse transition by predicting the injected noise or an equivalent recovery target, and deterministic samplers accelerate inference~\citep{song2021ddim}.

Sparse coding and SAEs decompose high-dimensional activations into overcomplete sparse dictionaries to mitigate feature superposition~\citep{olshausen1997sparse,makhzani2014ksparse,elhage2022toy,bricken2023monosemanticity}.
Let $h_t \in \mathbb{R}^d$ denote an intermediate activation at a fixed denoiser layer $l$ and timestep $t$.
An SAE with dictionary width $m$ uses learnable weights $W_{\mathrm{enc}} \in \mathbb{R}^{m \times d}$ and $W_{\mathrm{dec}} \in \mathbb{R}^{d \times m}$, together with biases $b_{\mathrm{pre}}, b_{\mathrm{dec}} \in \mathbb{R}^d$ and $b_{\mathrm{enc}} \in \mathbb{R}^m$.
A standard Rectified Linear Unit (ReLU) SAE maps $h_t$ to sparse non-negative codes $f_t \in \mathbb{R}^m$ and reconstructs $\hat{h}_t \in \mathbb{R}^d$ via
\begin{align}
f_t &= \mathrm{ReLU}\!\left(W_{\mathrm{enc}}(h_t - b_{\mathrm{pre}}) + b_{\mathrm{enc}}\right),
\label{eq:sae_code}\\
\hat{h}_t &= W_{\mathrm{dec}} f_t + b_{\mathrm{dec}}
= b_{\mathrm{dec}} + \sum_{i=1}^{m} f_{t,i}\, d_i \approx h_t,
\label{eq:sae_recon}
\end{align}
where $d_i \in \mathbb{R}^d$ is the $i$-th column of $W_{\mathrm{dec}}$~\citep{cunningham2024sparse,templeton2024scaling}.
Following standard practice in \texttt{SAELens}~\citep{bloom2024saelens}, all SAE variants constrain every decoder column $d_i$ to unit $\ell_2$ norm throughout training to remove encoder-decoder scale ambiguity.

\subsection{Image-Space Deviation}
\label{subsec:app_image_dod}

Starting from the forward marginal in Eq.~(\ref{eq:x_t_marginal}), subtracting the clean reference $x_0$ and factoring out $\sqrt{1-\bar{\alpha}_t}$ gives
\begin{equation}
x_t - x_0 = \left(\sqrt{\bar{\alpha}_t} - 1\right) x_0 + \sqrt{1-\bar{\alpha}_t}\,\epsilon
= \sqrt{1-\bar{\alpha}_t}\left(\epsilon - \frac{1-\sqrt{\bar{\alpha}_t}}{\sqrt{1-\bar{\alpha}_t}}\, x_0\right).
\label{eq:app_deviation_full}
\end{equation}
Adding $x_0$ to both sides expresses the noisy state as a clean base image plus a schedule-scaled direction:
\begin{equation}
x_t = \underbrace{x_0}_{\text{base state}} + \underbrace{\sqrt{1-\bar{\alpha}_t}}_{\text{magnitude}} \cdot \underbrace{\left(\epsilon - \frac{1-\sqrt{\bar{\alpha}_t}}{\sqrt{1-\bar{\alpha}_t}}\, x_0\right)}_{\text{direction}}.
\end{equation}
Dividing $x_t - x_0$ by $\sqrt{1-\bar{\alpha}_t}$ removes the shared schedule amplitude across timesteps and recovers the normalized image-space DoD target in Eq.~(\ref{eq:eta}).
This reformulation makes the residual norm comparable across the forward chain before lifting the objective to hidden representations.

\subsection{Latent-Space Scale Diagnostics}
\label{subsec:app_latent_dod}

\begin{figure}[ht]
  \centering
  \begin{minipage}[t]{0.47\linewidth}
    \centering
    \includegraphics[width=\linewidth]{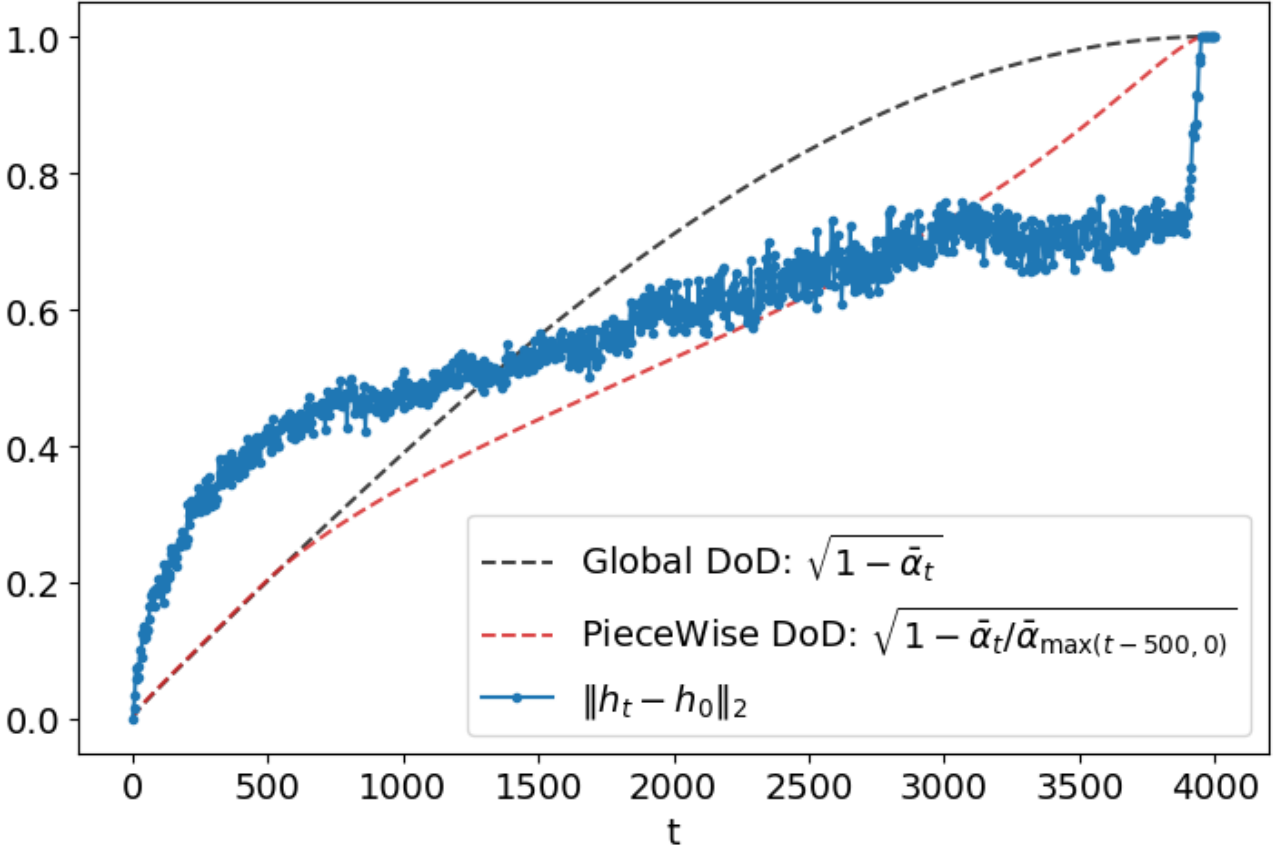}\\[0.3em]
    {\small \textbf{(a)} \lld (\texttt{middle\_block.1})}
  \end{minipage}\hfill
  \begin{minipage}[t]{0.47\linewidth}
    \centering
    \includegraphics[width=\linewidth]{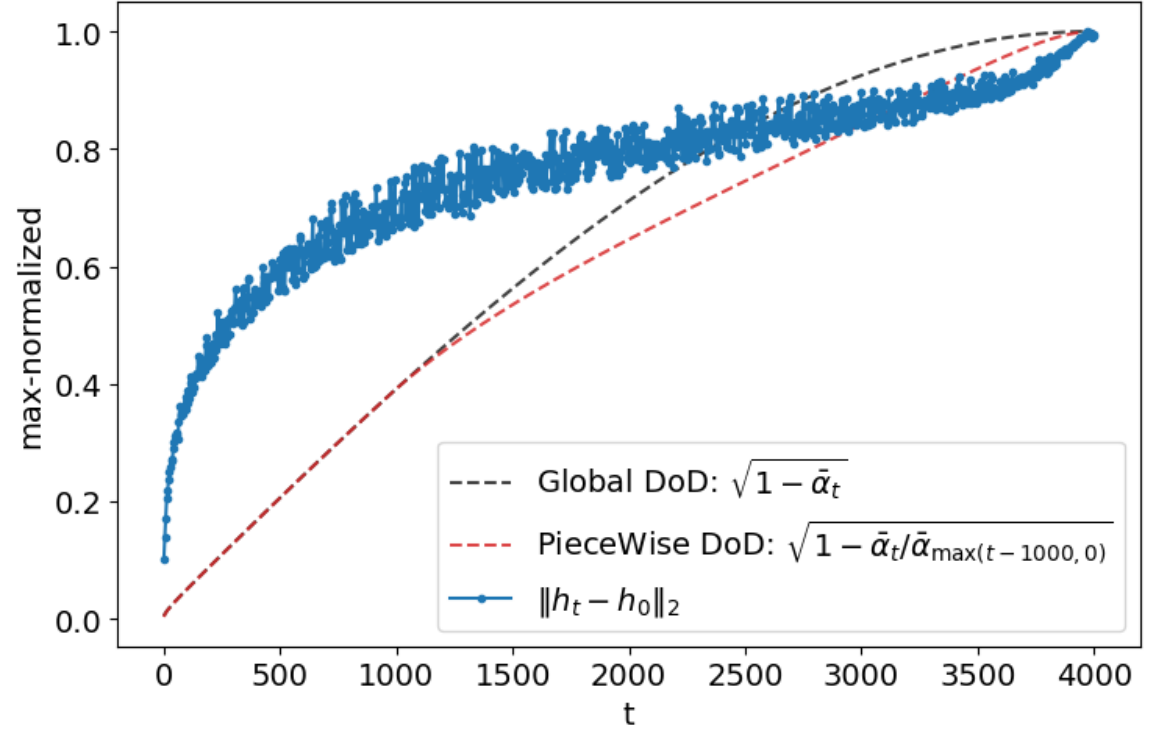}\\[0.3em]
    {\small \textbf{(b)} \zsh (\texttt{middle\_block.1})}
  \end{minipage}
  \caption{Global latent-scale diagnostic at \texttt{middle\_block.1}: normalized $\|h_t^n - h_0^n\|_2$ (blue) versus global scale $\sqrt{1-\bar{\alpha}_t}$ (black dashed) and piecewise scale $\sqrt{1-\bar{\alpha}_t/\bar{\alpha}_{\max(t-s,0)}}$ (red dashed).}
  \label{fig:app_latent_scale_alignment}
\end{figure}

\citet{beizaee2025correcting} formulate the image-space DoD objective for anomaly detection without examining the latent role of $\sqrt{1-\bar{\alpha}_t}$.
When transferring this normalization to U-Net hidden activations $h_t^n$, Gaussian additivity no longer holds strictly, so we validate the schedule factor empirically across datasets and layers.
Figure~\ref{fig:app_latent_scale_alignment} compares normalized global hidden residuals $\|h_t^n - h_0^n\|_2$ at \texttt{middle\_block.1} against the global scale $\sqrt{1-\bar{\alpha}_t}$ and piecewise scale $\sqrt{1-\bar{\alpha}_t/\bar{\alpha}_{\max(t-s,0)}}$ on \lld ($s{=}500$) and \zsh ($s{=}1000$ diagnostic only).
On \lld, the piecewise curve tracks the empirical hidden residual more closely than the global curve, whereas on \zsh the two theoretical curves approach the empirical residual mainly at later timesteps.

To directly evaluate the local denominator in Eq.~(\ref{eq:eta_hidden_piecewise}), we define $a_s(t) = \max(t-s, 0)$ and feature-dimension normalizer $m_\ell = (C_\ell H_\ell W_\ell)^{-1/2}$ for layer $\ell$, then compare the empirical local residual scale against the analytic local schedule factor:
\begin{equation}
\rho_s^\ell(t) = \mathbb{E}_{x \sim \mathcal{D}}\!\left[m_\ell \left\|h_t^\ell(x) - h_{a_s(t)}^\ell(x)\right\|_2\right], \qquad
\gamma_s(t) = \left(1 - \frac{\bar{\alpha}_t}{\bar{\alpha}_{a_s(t)}}\right)^{1/2}.
\label{eq:app_lld_local_residual_scale}
\end{equation}
Table~\ref{tab:app_lld_local_scale_diagnostic} reports their Pearson correlation and normalized-curve mean squared error (MSE) across intervals on \lld at \texttt{middle\_block.1}.
Across $s \in [100, 1000]$, $\gamma_s(t)$ tracks empirical residual variation closely (correlation 0.766 and normalized MSE 0.0375 at $s{=}500$), whereas agreement degrades sharply at $s{=}2000$ (correlation 0.619, MSE 0.0795).

\begin{figure}[htb]
  \centering
  \begin{minipage}[t]{0.38\linewidth}
    \centering
    \includegraphics[width=\linewidth]{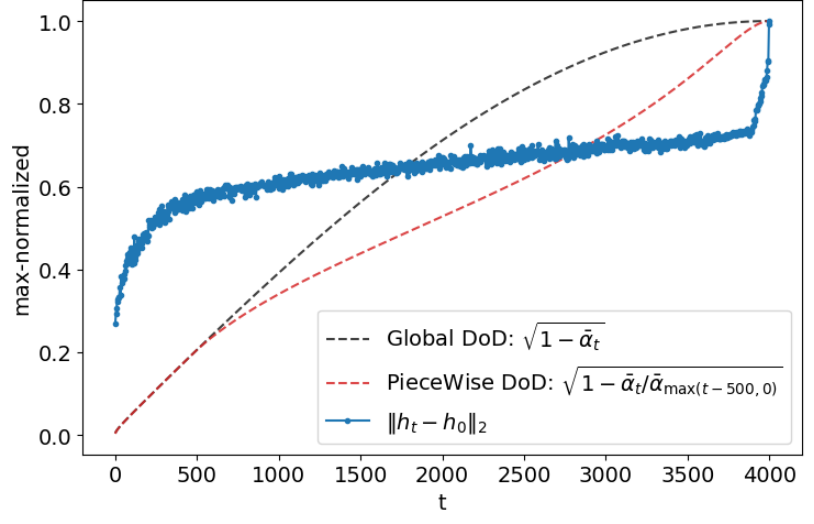}\\[0.15em]
    {\small (a) \texttt{output\_blocks.1}}
  \end{minipage}\hspace{0.05\linewidth}
  \begin{minipage}[t]{0.38\linewidth}
    \centering
    \includegraphics[width=\linewidth]{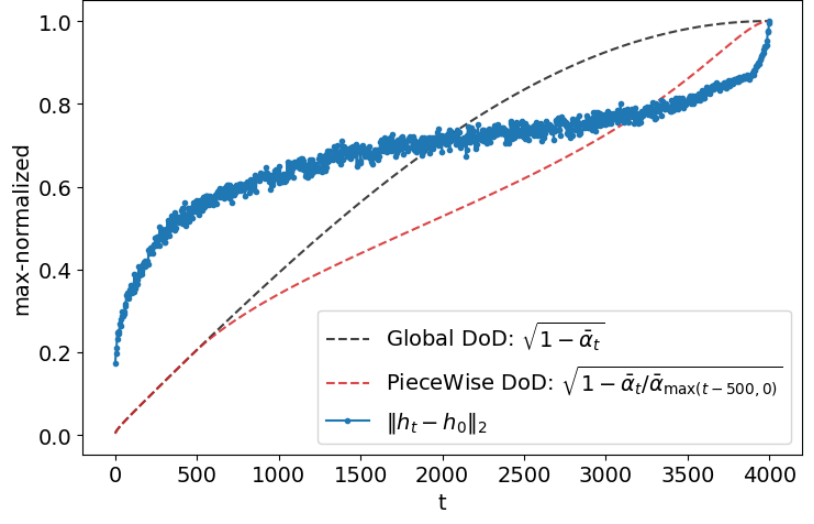}\\[0.15em]
    {\small (b) \texttt{output\_blocks.3}}
  \end{minipage}

  \vspace{0.4ex}
  \begin{minipage}[t]{0.38\linewidth}
    \centering
    \includegraphics[width=\linewidth]{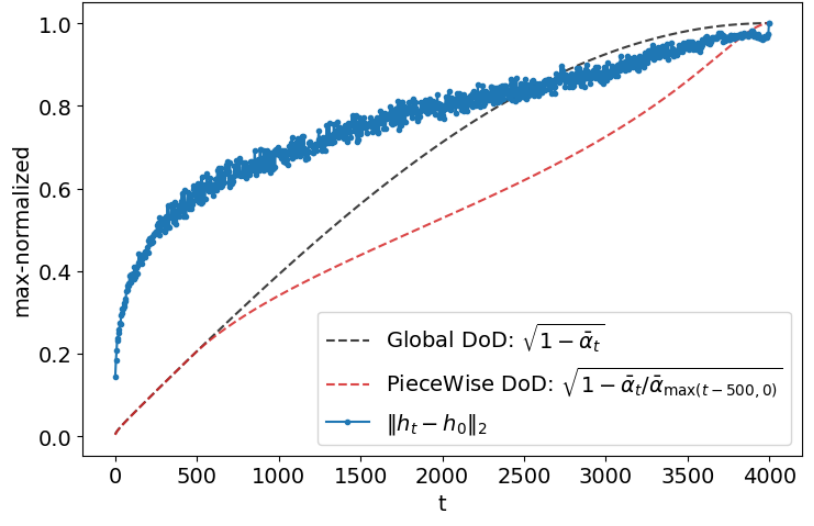}\\[0.15em]
    {\small (c) \texttt{output\_blocks.5}}
  \end{minipage}\hspace{0.05\linewidth}
  \begin{minipage}[t]{0.38\linewidth}
    \centering
    \includegraphics[width=\linewidth]{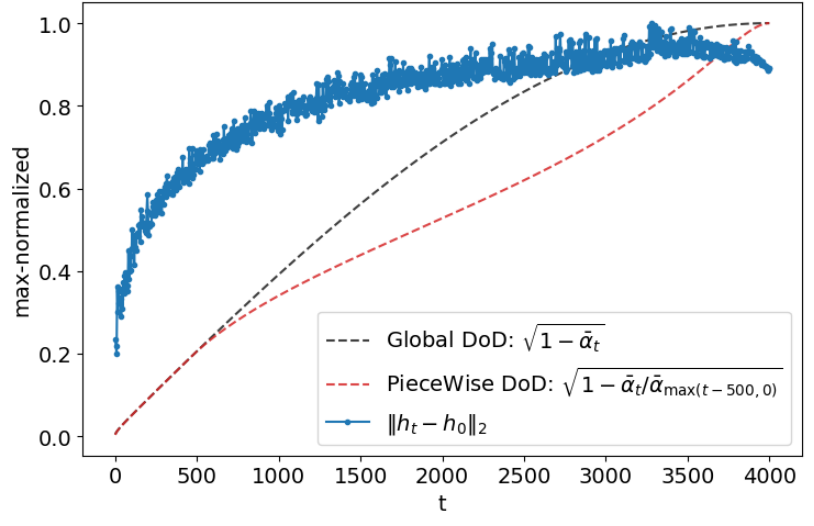}\\[0.15em]
    {\small (d) \texttt{output\_blocks.7}}
  \end{minipage}
  \caption{Layer-wise latent-scale alignment on \lld across decoder depths ($s{=}500$). Deeper blocks approach the global schedule (black dashed), while shallower blocks track the piecewise curve (red).}
  \label{fig:app_layer_scale_grid}
\end{figure}

Figure~\ref{fig:app_layer_scale_grid} repeats the residual-scale diagnostic across four U-Net decoder depths (\texttt{output\_blocks.1}, \texttt{3}, \texttt{5}, and \texttt{7}) on \lld.
Shallower blocks near the bottleneck follow the piecewise curve closely, whereas deeper image-adjacent blocks (\texttt{output\_blocks.7}) approach the global schedule.
This depth hierarchy explains why piecewise normalization brings the largest benefit at intermediate structural layers such as \texttt{middle\_block.1}.

\begin{table}[ht]
  \centering
  \renewcommand{\arraystretch}{1.07}
  \footnotesize
  \caption{Local-residual scale diagnostic at \texttt{middle\_block.1} on \lld, comparing $\rho_s^\ell(t)$ and $\gamma_s(t)$ in Eq.~(\ref{eq:app_lld_local_residual_scale}).}
  \label{tab:app_lld_local_scale_diagnostic}
  \begin{tabular}{x{65}x{75}x{85}}
    \toprule
    Interval $s$ & Correlation $\uparrow$ & Normalized MSE $\downarrow$ \\
    \midrule
    50 & 0.702 & 0.0366 \\
    100 & 0.802 & \textbf{0.0260} \\
    200 & 0.675 & 0.0415 \\
    500 & 0.766 & 0.0375 \\
    1000 & \textbf{0.878} & 0.0270 \\
    2000 & 0.619 & 0.0795 \\
    \bottomrule
  \end{tabular}
\end{table}

\subsection{Piecewise Target, Training, and Steering Algorithms}
\label{subsec:app_piecewise_dod}

By the Markov property of the variance schedule, transitioning from $b = \max(t-s, 0)$ to $t$ has cumulative signal factor $\alpha_{b \to t} = \bar{\alpha}_t / \bar{\alpha}_b$.
Under a local linear approximation $h_t^n \approx h_b^n + \sqrt{1 - \bar{\alpha}_t/\bar{\alpha}_b}\,\epsilon'$, dividing the residual by the segment scale yields $\eta_{\mathrm{hidden}}^{(s)}$ in Eq.~(\ref{eq:eta_hidden_piecewise}).
We train the SAE with the standard reconstruction plus $\ell_1$ sparsity objective:
\begin{align}
f_t &= \mathrm{ReLU}\!\left(W_{\mathrm{enc}}\bigl(\eta_{\mathrm{hidden}}^{(s)} - b_{\mathrm{pre}}\bigr) + b_{\mathrm{enc}}\right), \qquad
\hat{\eta}_{\mathrm{hidden}}^{(s)} = W_{\mathrm{dec}} f_t + b_{\mathrm{dec}}, \nonumber\\
\mathcal{L}_{\mathrm{SAE}} &= \bigl\|\eta_{\mathrm{hidden}}^{(s)} - \hat{\eta}_{\mathrm{hidden}}^{(s)}\bigr\|_2^2 + \lambda \|f_t\|_1.
\label{eq:app_sae_loss}
\end{align}
Algorithms~\ref{alg:diffusion_dod} and~\ref{alg:dod_sae_training} detail the two-stage training pipeline: first pretraining the masked denoiser in image space, and then freezing $\epsilon_\theta$ to train \gdod or \pdod on latent DoD residuals.
Algorithm~\ref{alg:steering_operator} specifies the unified hook-layer steering operator shared across all SAE variants.

\begin{algorithm}[htb]
  \footnotesize\linespread{0.92}\selectfont
  \caption{Masked DoD Diffusion Training in Image Space}
  \label{alg:diffusion_dod}
  \begin{algorithmic}[1]
  \REQUIRE $q(x_0)$, $\{\beta_t\}_{t=1}^T$, denoiser $\epsilon_\theta$, mask ratio $r_{\mathrm{mask}}$
  \REPEAT
      \STATE Sample $x_0 \sim q(x_0)$, $t \sim \mathcal{U}(1, T)$, $\epsilon \sim \mathcal{N}(0, I)$
      \STATE Sample mask $M$ with ratio $r_{\mathrm{mask}}$ and split $x_0 \rightarrow (x_0^n, x_0^v)$
      \STATE $x_t^n \leftarrow \sqrt{\bar{\alpha}_t} x_0^n + \sqrt{1-\bar{\alpha}_t}\epsilon$; \quad $x_t \leftarrow x_t^n \cup x_0^v$
      \STATE $\eta \leftarrow \epsilon - \frac{1-\sqrt{\bar{\alpha}_t}}{\sqrt{1-\bar{\alpha}_t}} x_0^n$; \quad $\hat{\eta} \leftarrow \epsilon_\theta(x_t, t)$
      \STATE Update $\theta$ by gradient descent on $\|\eta - \hat{\eta}\|_2^2$
  \UNTIL{converged}
  \end{algorithmic}
\end{algorithm}

\begin{algorithm}[htb]
  \footnotesize\linespread{0.92}\selectfont
  \caption{Time-Consistent SAE Training (\gdod and \pdod)}
  \label{alg:dod_sae_training}
  \begin{algorithmic}[1]
  \REQUIRE Frozen U-Net $\epsilon_\theta$, dataset $\mathcal{D}$, interval $s$, SAE params $(W_{\mathrm{enc}}, b_{\mathrm{enc}}, W_{\mathrm{dec}}, b_{\mathrm{dec}}, b_{\mathrm{pre}})$
  \REPEAT
      \STATE Sample $x_0 \sim \mathcal{D}$, $t \sim \mathcal{U}(1, T)$, $\epsilon, \epsilon' \sim \mathcal{N}(0, I)$
      \STATE Sample mask $M$ with ratio $r_{\mathrm{mask}}$ and split $x_0 \rightarrow (x_0^n, x_0^v)$
      \IF{\gdod}
          \STATE $x_t^n \leftarrow \sqrt{\bar{\alpha}_t} x_0^n + \sqrt{1-\bar{\alpha}_t}\epsilon$; \quad $x_t \leftarrow x_t^n \cup x_0^v$
          \STATE $h_0^n \leftarrow \mathrm{Feat}(x_0)$, \quad $h_t^n \leftarrow \mathrm{Feat}(x_t)$; \quad $\eta \leftarrow (h_t^n - h_0^n)/\sqrt{1-\bar{\alpha}_t}$
      \ELSE
          \STATE $b \leftarrow \max(t - s, 0)$; \quad $x_b^n \leftarrow \sqrt{\bar{\alpha}_b} x_0^n + \sqrt{1-\bar{\alpha}_b}\epsilon$; \quad $x_b \leftarrow x_b^n \cup x_0^v$
          \STATE $\gamma \leftarrow \sqrt{1 - \bar{\alpha}_t / \bar{\alpha}_b}$; \quad $x_t^n \leftarrow \sqrt{\bar{\alpha}_t/\bar{\alpha}_b}\, x_b^n + \gamma\epsilon'$; \quad $x_t \leftarrow x_t^n \cup x_0^v$
          \STATE $h_b^n \leftarrow \mathrm{Feat}(x_b)$, \quad $h_t^n \leftarrow \mathrm{Feat}(x_t)$; \quad $\eta \leftarrow (h_t^n - h_b^n)/\gamma$
      \ENDIF
      \STATE $f \leftarrow \mathrm{ReLU}(W_{\mathrm{enc}}(\eta - b_{\mathrm{pre}}) + b_{\mathrm{enc}})$; \quad $\hat{\eta} \leftarrow W_{\mathrm{dec}} f + b_{\mathrm{dec}}$
      \STATE Update SAE parameters by gradient descent on $\|\eta - \hat{\eta}\|_2^2 + \lambda\|f\|_1$
  \UNTIL{converged}
  \end{algorithmic}
\end{algorithm}

\begin{algorithm}[htb]
  \footnotesize\linespread{0.92}\selectfont
  \caption{Method-Specific SAE Hook Steering}
  \label{alg:steering_operator}
  \begin{algorithmic}[1]
  \REQUIRE $x_t, t, s, S_{\mathrm{global}}^K, r$, variant $v \in \{\mathrm{P}, \mathrm{G}, \mathrm{S}\}$, frozen denoiser
  \STATE Cache hook activation $h_t$
  \IF{$v \in \{\mathrm{P}, \mathrm{G}\}$}
    \STATE $b \leftarrow \max(t-s, 0)$ if $v{=}\mathrm{P}$ else $0$; cache $h_b$
    \STATE $\gamma_t \leftarrow \sqrt{1 - \bar{\alpha}_t / \bar{\alpha}_b}$; \quad $z_t \leftarrow (h_t - h_b)/\gamma_t$
  \ELSE
    \STATE $\gamma_t \leftarrow 1$; \quad $z_t \leftarrow h_t$
  \ENDIF
  \STATE $f_t \leftarrow \mathrm{Enc}(z_t)$
  \STATE $f'_{t,i} \leftarrow r f_{t,i}$ if $i \in S_{\mathrm{global}}^K$; else $f'_{t,i} \leftarrow f_{t,i}$
  \STATE $z_t' \leftarrow \mathrm{Dec}(f'_t)$; \quad $z_t^0 \leftarrow \mathrm{Dec}(f_t)$
  \STATE $h_t' \leftarrow h_t + \gamma_t(z_t' - z_t^0)$
  \STATE $\eta(t) \leftarrow \mathrm{Denoise}_{h_t' \rightarrow \mathrm{out}}(x_t, t)$
  \end{algorithmic}
\end{algorithm}

\FloatBarrier
\section{Low-Entropy Latent Selection and Heatmaps}
\label{sec:app_latent_selection}

\subsection{Activation Statistics and Distributional Selection}
\label{subsec:app_sig_freq_entropy}

A useful medical steering latent should fire strongly enough to induce a measurable change, fire sparsely enough to avoid global anatomy or scanner style, and concentrate on a small subset of diagnostic labels.
For image-label pairs $(x, y(x))$ with $y(x) \in \mathcal{C}$ and latent activation $f_{t,i}(x)$, we compute dictionary-level significance and firing frequency by jointly sampling $x \sim \mathcal{D}$ and $t \sim \mathcal{U}(1, T)$ with threshold $\tau = 10^{-6}$:
\begin{align}
\mathrm{Sig}_i &= \mathbb{E}_{x \sim \mathcal{D},\, t \sim \mathcal{U}(1,T)}\bigl[f_{t,i}(x)\bigr], \qquad
\mathrm{Freq}_i(\tau) = \mathbb{E}_{x \sim \mathcal{D},\, t \sim \mathcal{U}(1,T)}\bigl[\mathbb{I}(f_{t,i}(x) > \tau)\bigr].
\label{eq:app_significance}
\end{align}

\begin{figure}[htb]
  \centering
  \includegraphics[width=0.95\linewidth]{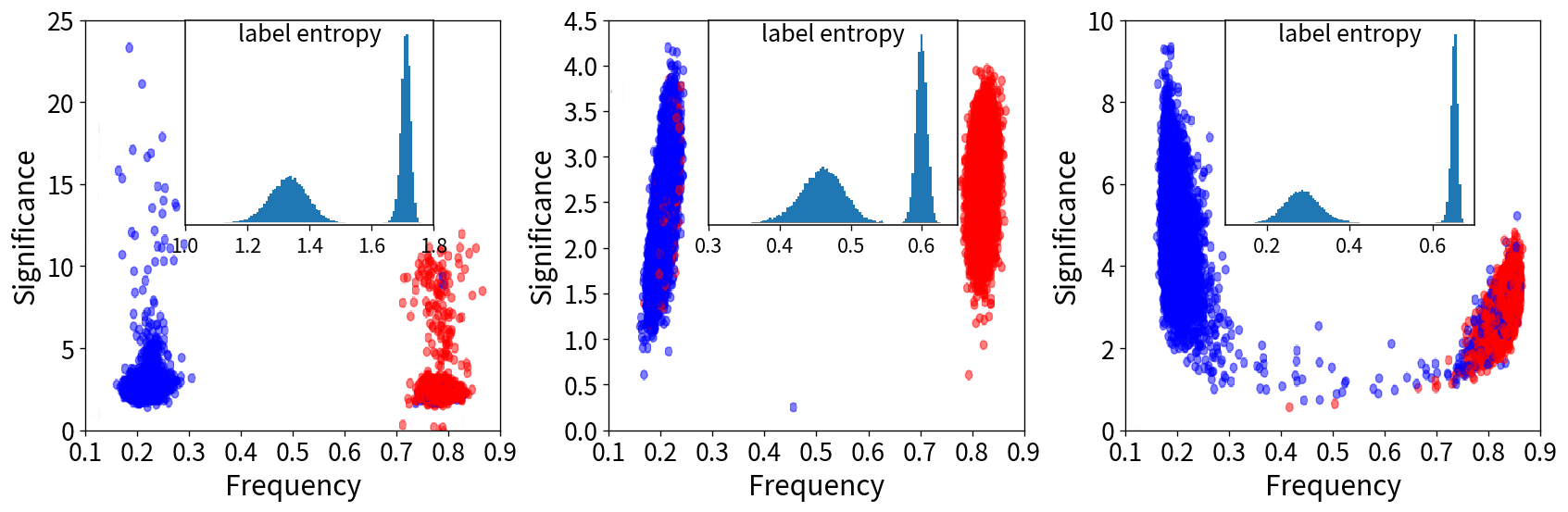}
  \caption{Distributional selection of \pdod latents on \lld, \zsh, and \wch. Low-entropy latents with sufficient significance (blue) are selected as candidate steering directions.}
  \label{fig:category_distribution}
\end{figure}

For label entropy, let $\mathcal{D}_c = \{x \in \mathcal{D} : y(x) = c\}$ and define the class-aggregated activation mass and entropy as
\begin{equation}
\mu_{i,c} = \sum_{x \in \mathcal{D}_c} \mathbb{E}_{t \sim \mathcal{U}(1,T)}\!\bigl[f_{t,i}(x)\bigr], \qquad
H_i = -\sum_{c \in \mathcal{C}} p_{i,c} \log p_{i,c},
\label{eq:app_label_entropy}
\end{equation}
where $Z_i = \sum_{c' \in \mathcal{C}} \mu_{i,c'}$ and $p_{i,c} = \mu_{i,c} / Z_i$ (setting $H_i = 0$ if $Z_i = 0$).
For pairwise IoU ranking at a fixed timestep $t$, we instead use timestep-conditioned significance $\mathrm{Sig}_i(t) = \mathbb{E}_{x \sim \mathcal{D}}[f_{t,i}(x)]$.
Label entropy acts strictly as a validation-split candidate heuristic rather than standalone proof of clinical semantics.
Figure~\ref{fig:category_distribution} plots significance against frequency with label entropy overlaid across all three liver MRI benchmarks, where candidate steering latents occupy the low-entropy, moderate-to-high-significance region instead of high-frequency background anatomy.

\subsection{Activation Heatmaps Across Schedules}
\label{sec:app_ddim_time_consistent}

\begin{figure}[htb]
  \centering
  \begin{minipage}[t]{0.242\linewidth}
    \centering
    \includegraphics[width=\linewidth]{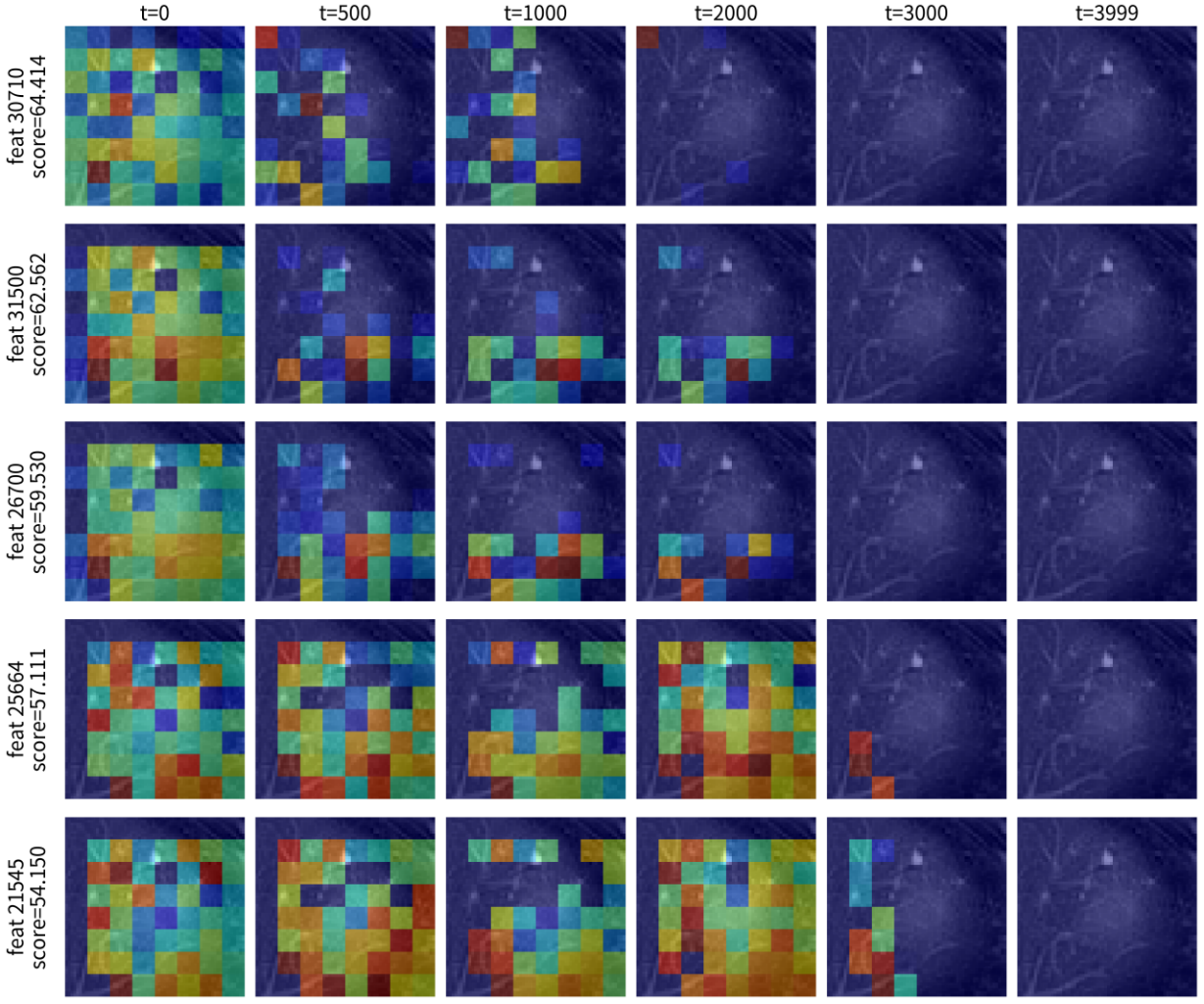}
    \centerline{\scriptsize \ssae ($T{=}4000$)}
  \end{minipage}\hfill
  \begin{minipage}[t]{0.242\linewidth}
    \centering
    \includegraphics[width=\linewidth]{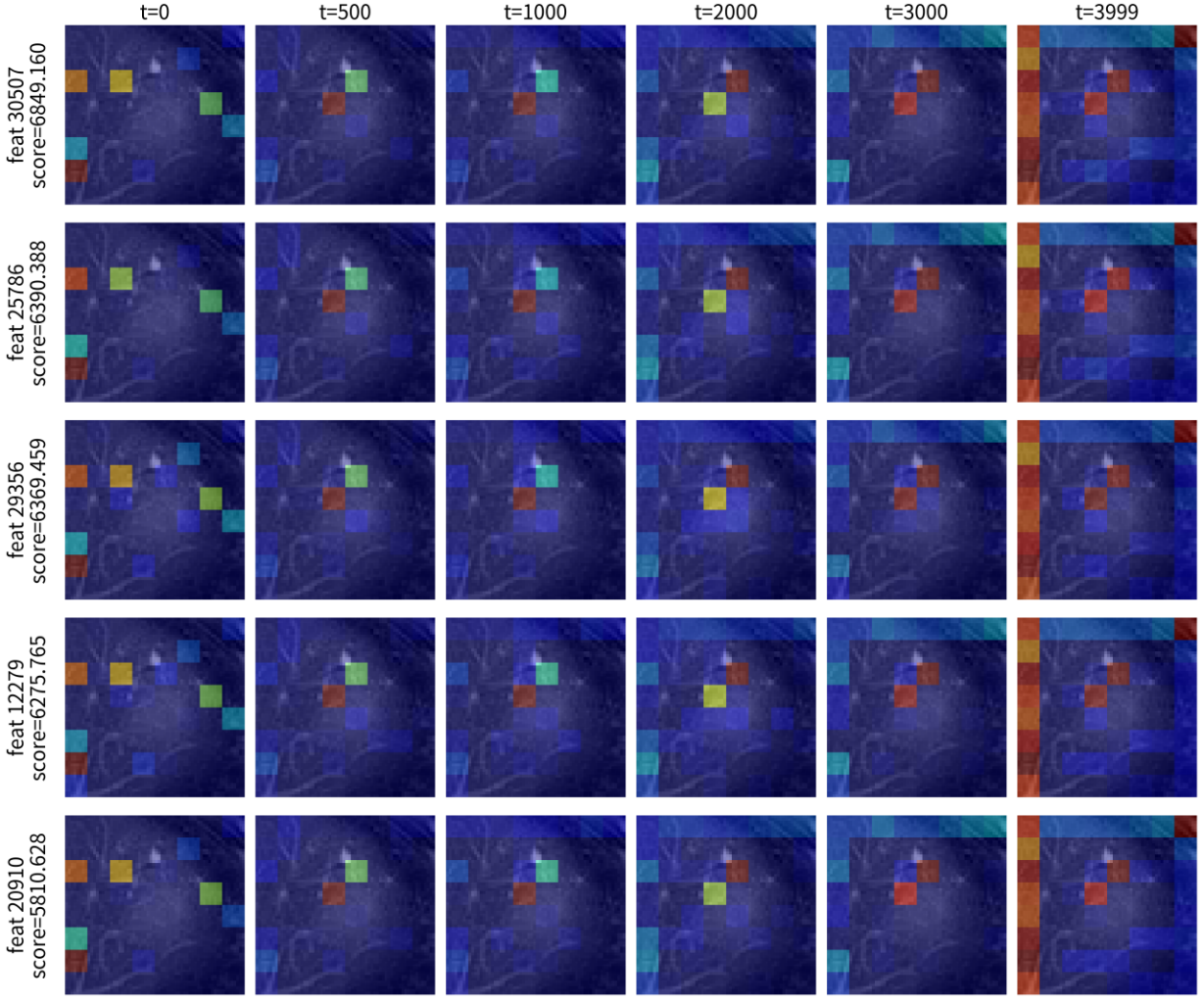}
    \centerline{\scriptsize \pdod ($T{=}4000$)}
  \end{minipage}\hfill
  \begin{minipage}[t]{0.242\linewidth}
    \centering
    \includegraphics[width=\linewidth]{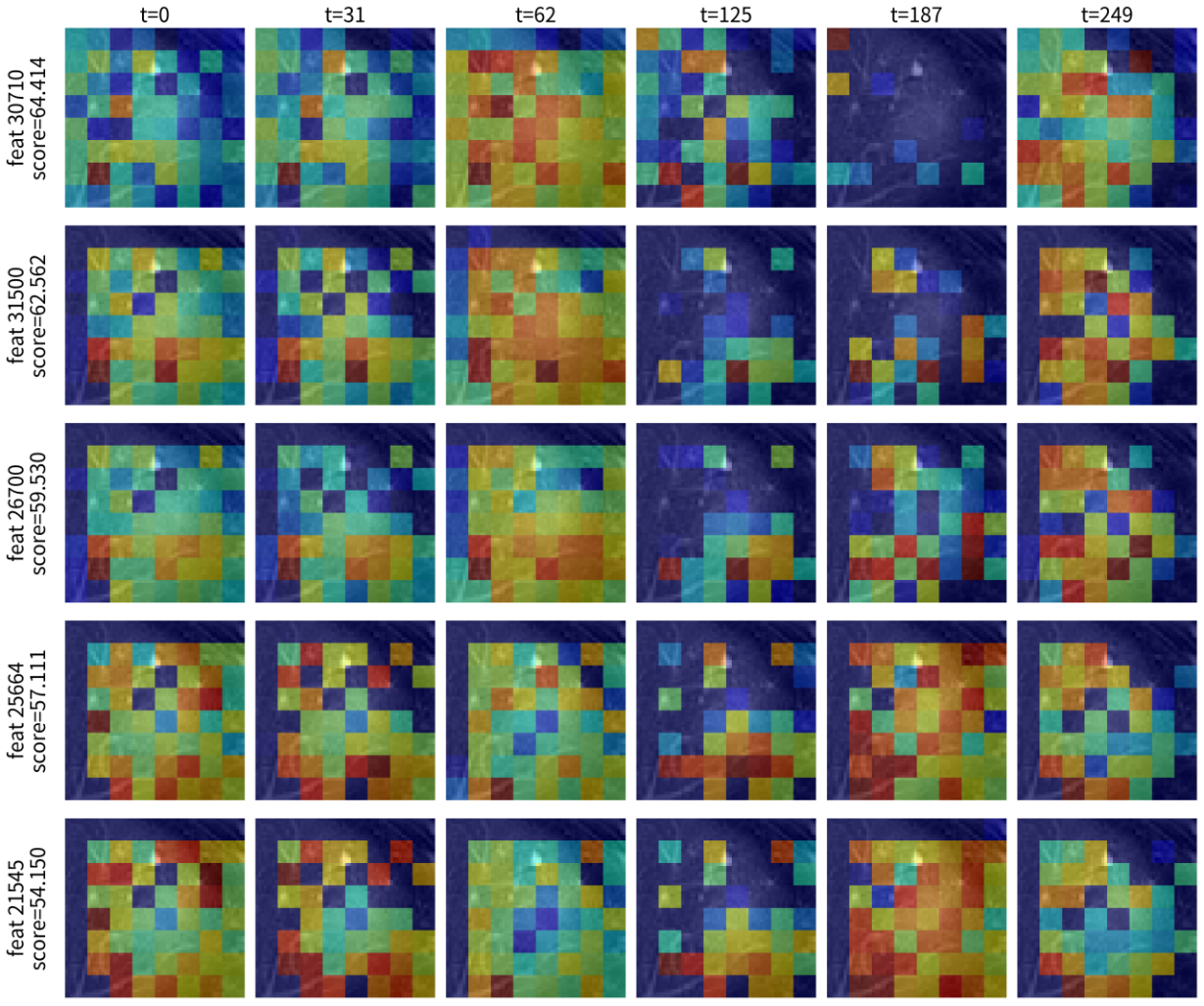}
    \centerline{\scriptsize \ssae ($T{=}250$)}
  \end{minipage}\hfill
  \begin{minipage}[t]{0.242\linewidth}
    \centering
    \includegraphics[width=\linewidth]{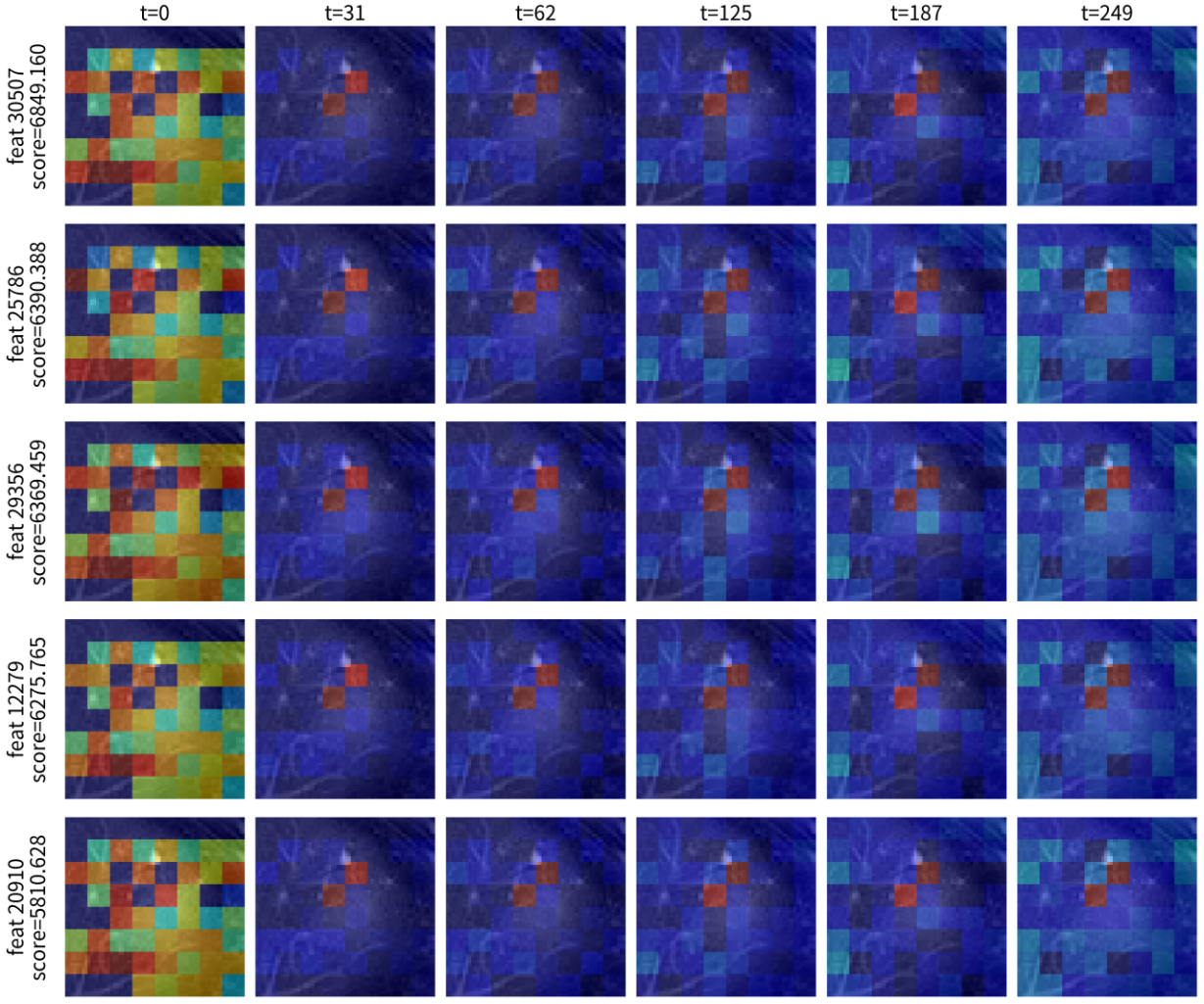}
    \centerline{\scriptsize \pdod ($T{=}250$)}
  \end{minipage}
  \caption{Spatial activation heatmaps of the most time-consistent low-entropy latent on \lld under the 4000-step training schedule (left pair) and 250-step DDIM sampling (right pair). \pdod keeps firing localized across steps, whereas \ssae drifts.}
  \label{fig:act_heatmap_t4000}
\end{figure}

\begin{figure}[htb]
  \centering
  \begin{minipage}[t]{0.242\linewidth}
    \centering
    \includegraphics[width=\linewidth]{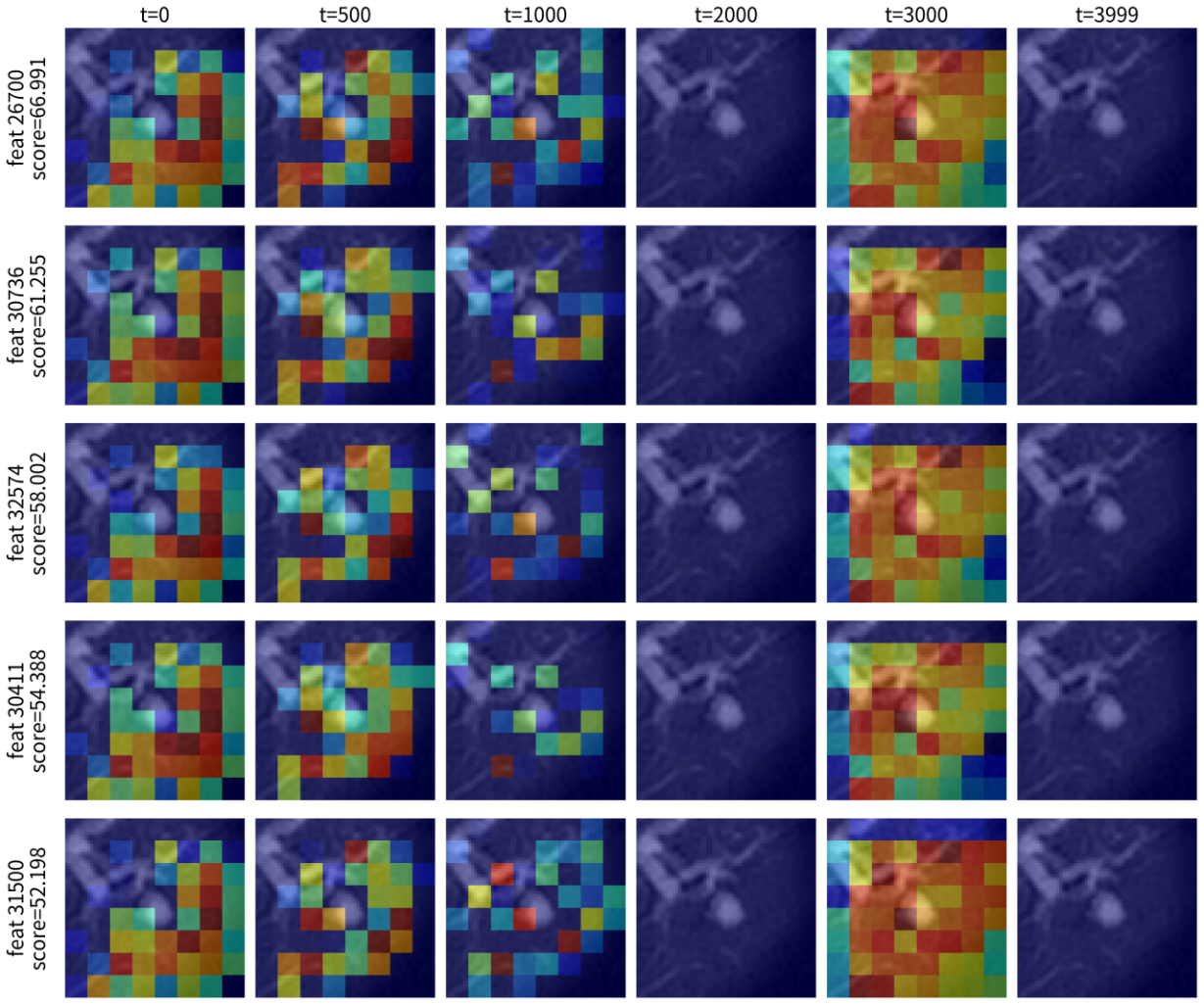}
    \centerline{\scriptsize \ssae ($T{=}4000$)}
  \end{minipage}\hfill
  \begin{minipage}[t]{0.242\linewidth}
    \centering
    \includegraphics[width=\linewidth]{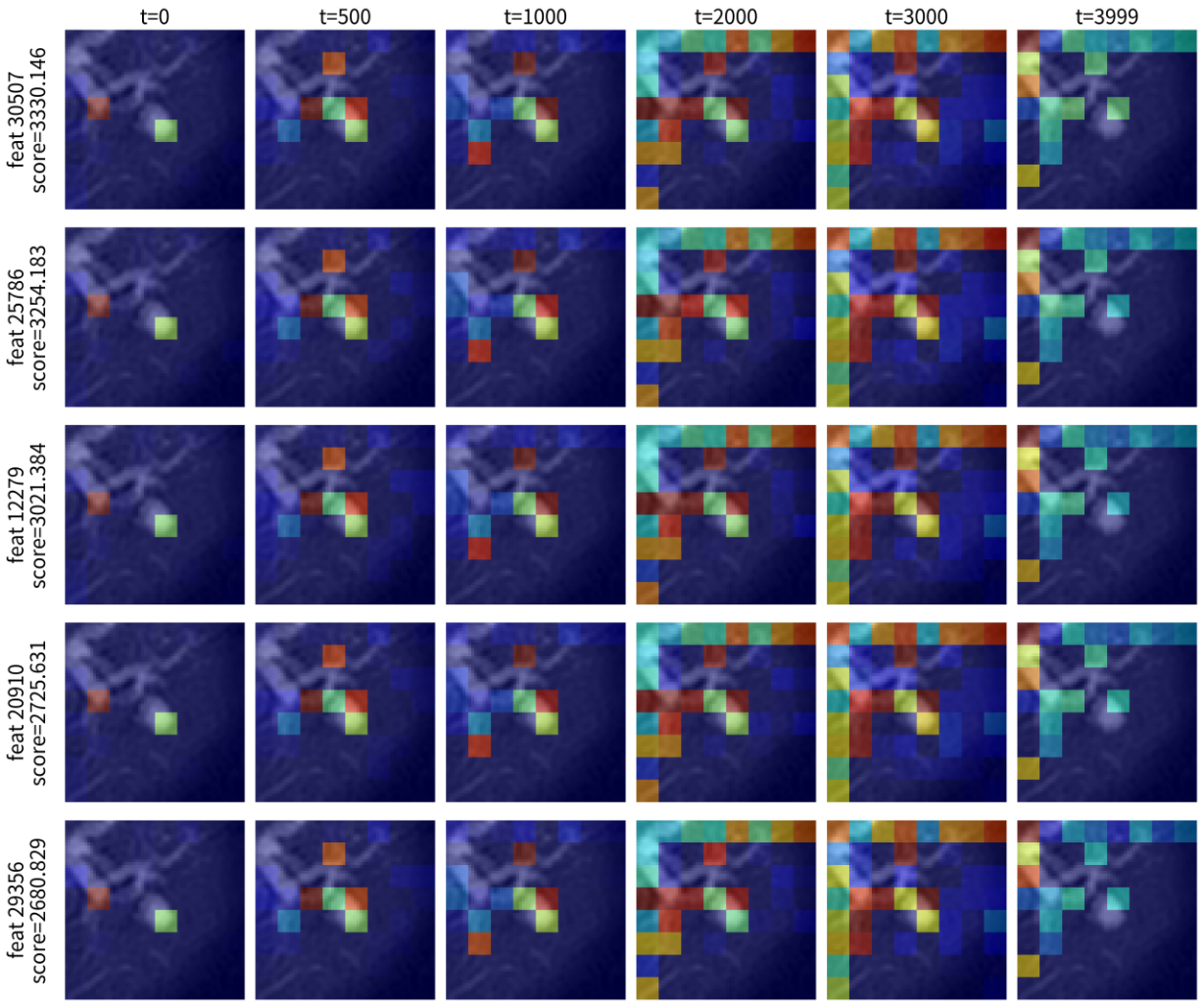}
    \centerline{\scriptsize \pdod ($T{=}4000$)}
  \end{minipage}\hfill
  \begin{minipage}[t]{0.242\linewidth}
    \centering
    \includegraphics[width=\linewidth]{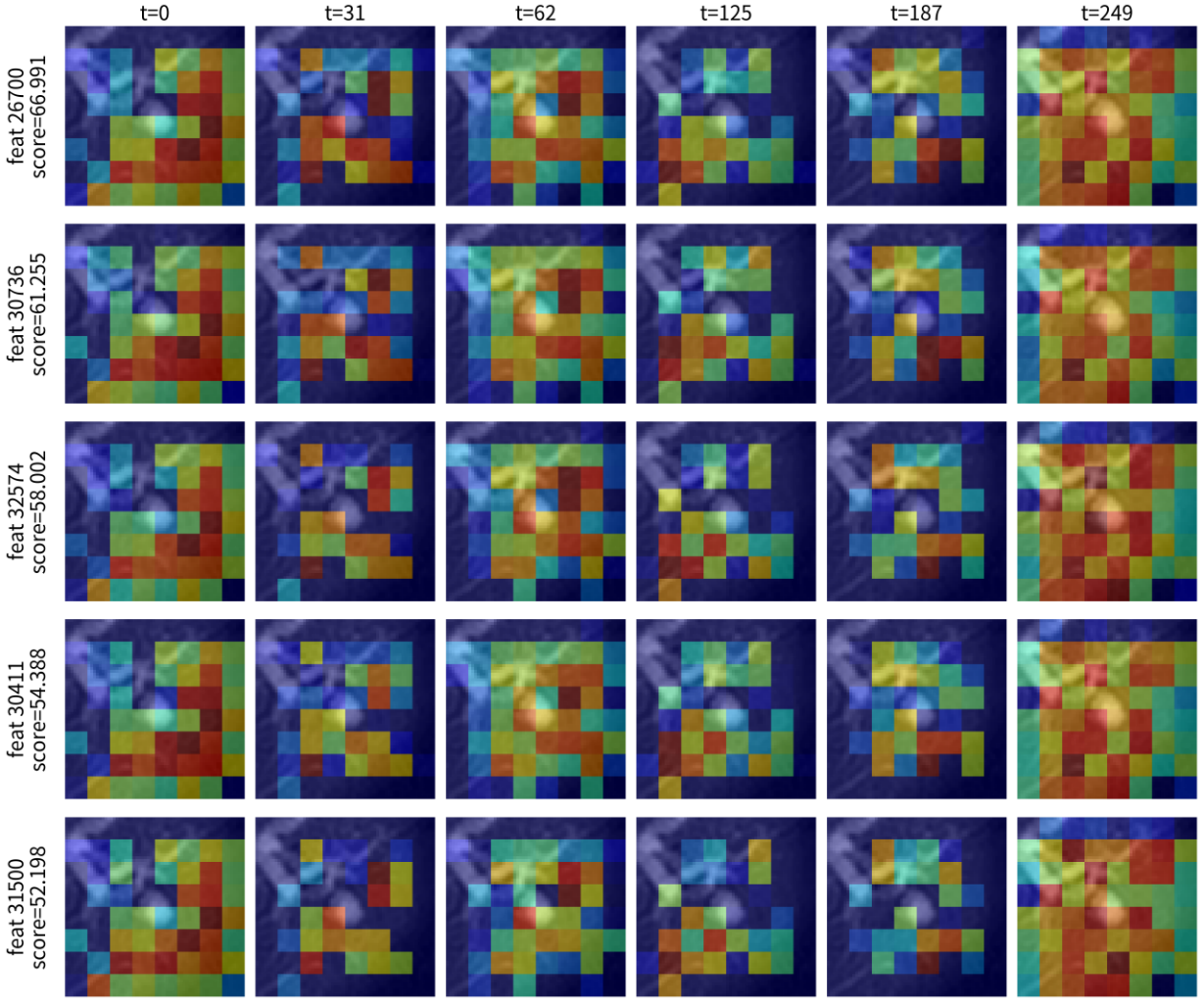}
    \centerline{\scriptsize \ssae ($T{=}250$)}
  \end{minipage}\hfill
  \begin{minipage}[t]{0.242\linewidth}
    \centering
    \includegraphics[width=\linewidth]{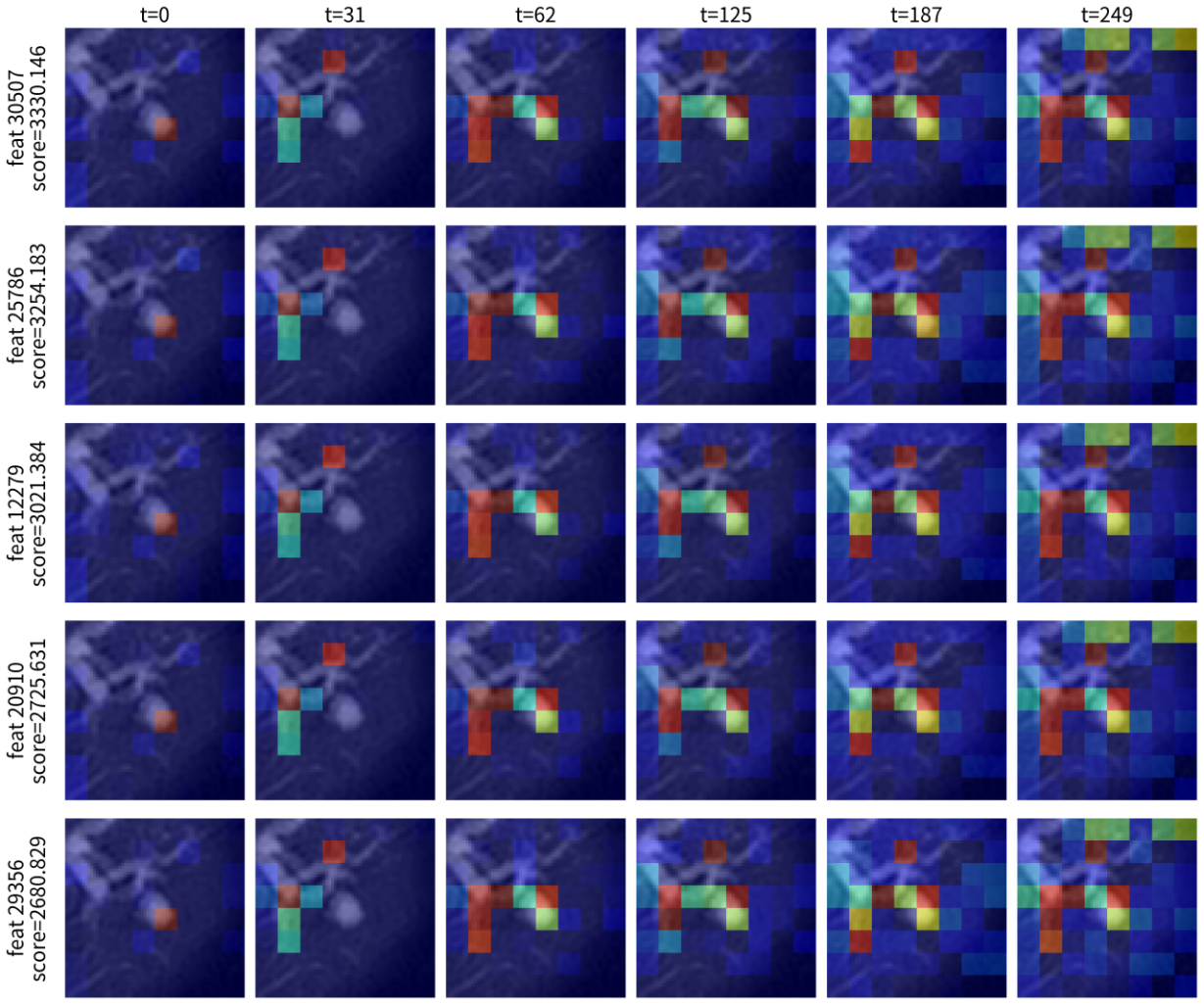}
    \centerline{\scriptsize \pdod ($T{=}250$)}
  \end{minipage}
  \caption{First class-wise activation heatmaps comparing \ssae and \pdod under $T{=}4000$ (left pair) and DDIM $T{=}250$ (right pair). \pdod maintains stable lesion-aligned localization across sampling schedules.}
  \label{fig:act_heatmap_label4_t4000}
\end{figure}

\begin{figure}[htb]
  \centering
  \begin{minipage}[t]{0.242\linewidth}
    \centering
    \includegraphics[width=\linewidth]{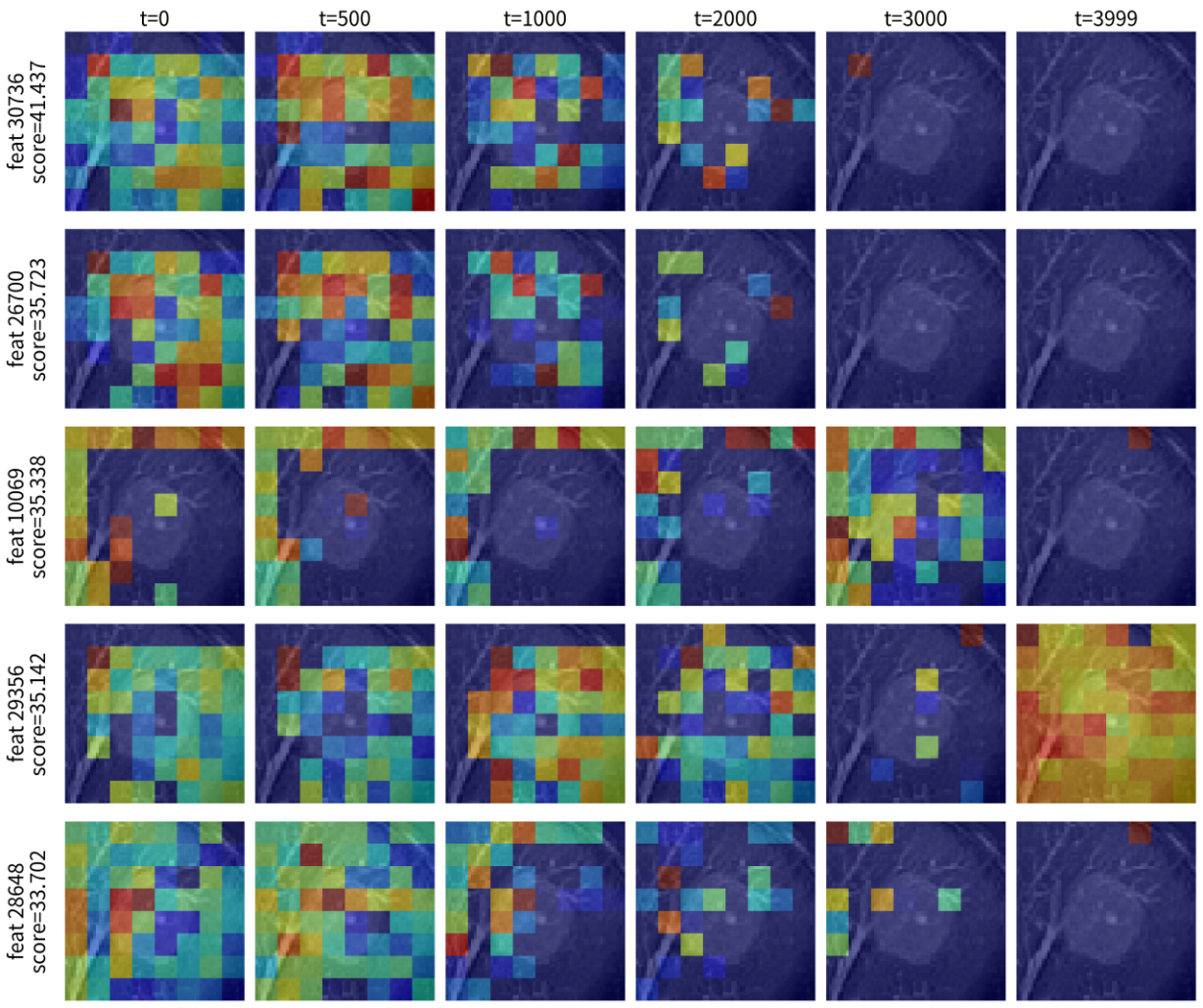}
    \centerline{\scriptsize \ssae ($T{=}4000$)}
  \end{minipage}\hfill
  \begin{minipage}[t]{0.242\linewidth}
    \centering
    \includegraphics[width=\linewidth]{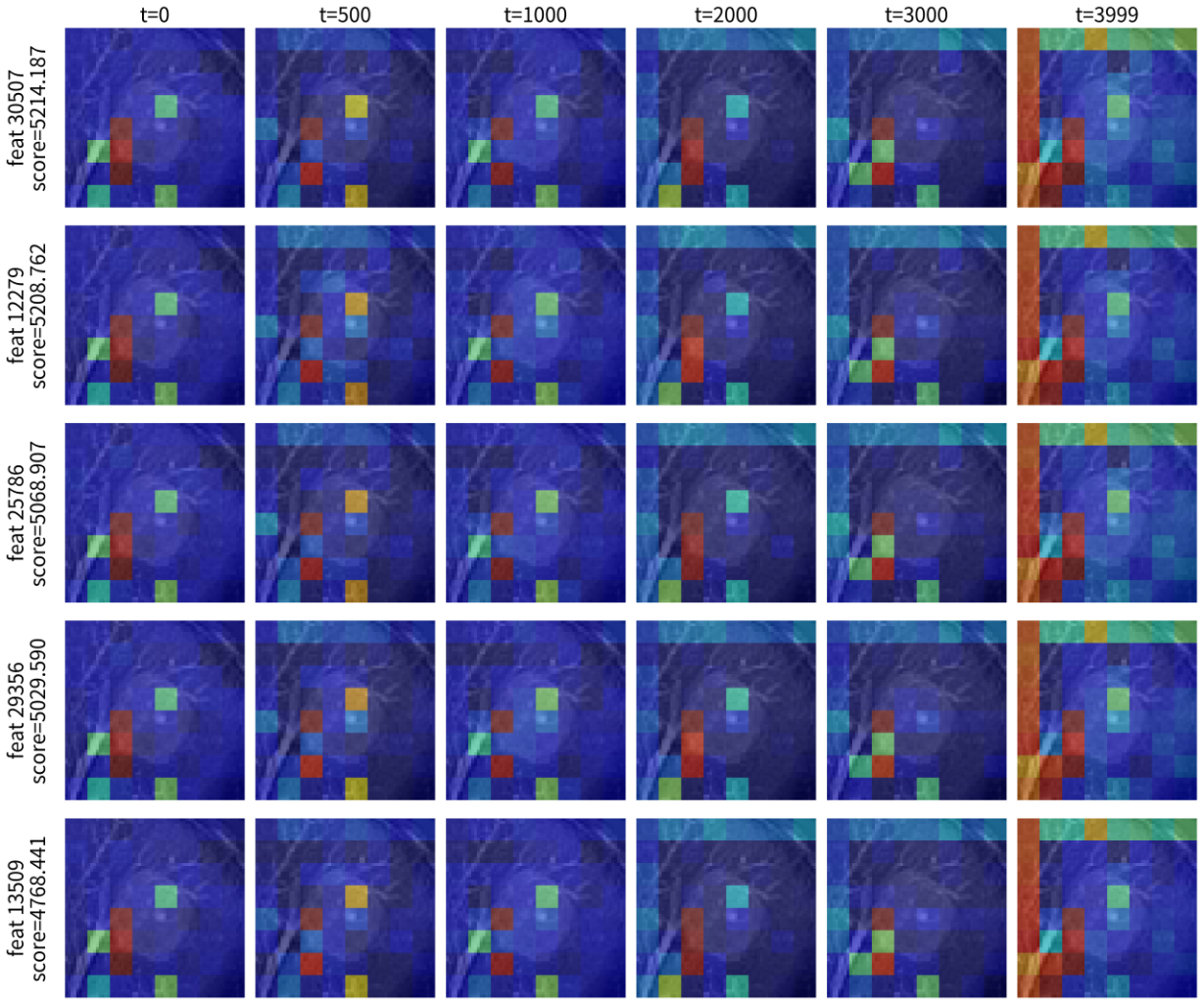}
    \centerline{\scriptsize \pdod ($T{=}4000$)}
  \end{minipage}\hfill
  \begin{minipage}[t]{0.242\linewidth}
    \centering
    \includegraphics[width=\linewidth]{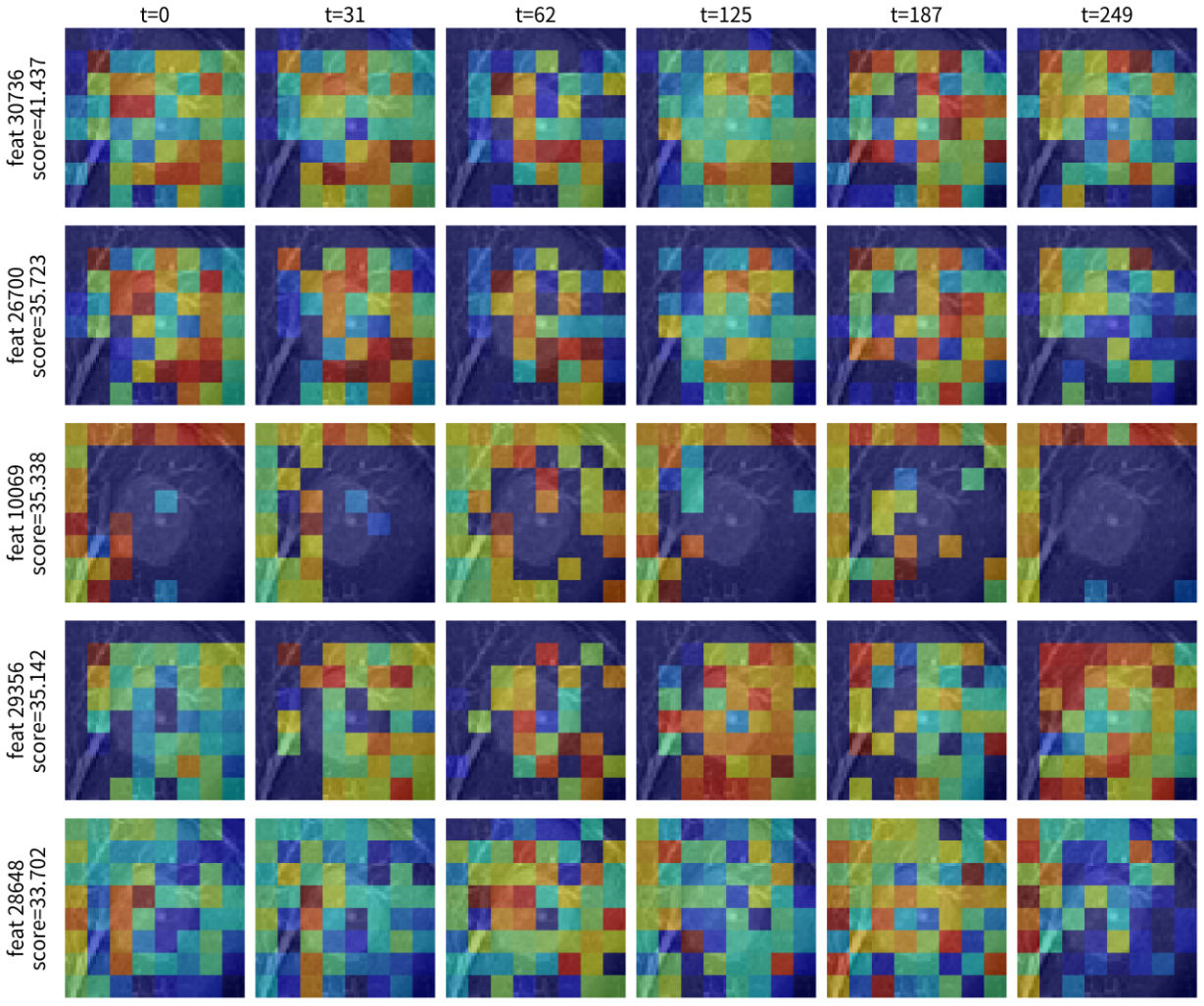}
    \centerline{\scriptsize \ssae ($T{=}250$)}
  \end{minipage}\hfill
  \begin{minipage}[t]{0.242\linewidth}
    \centering
    \includegraphics[width=\linewidth]{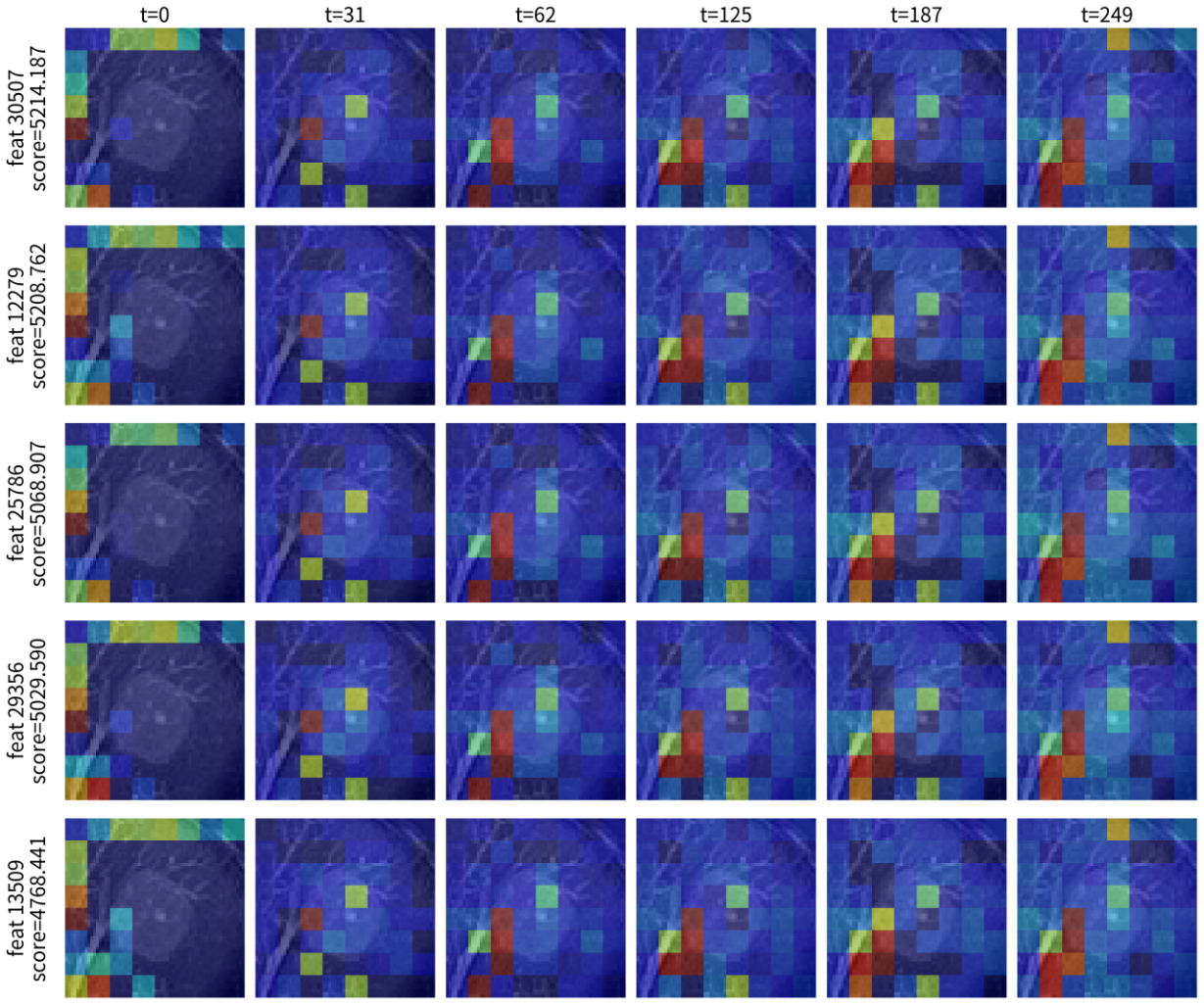}
    \centerline{\scriptsize \pdod ($T{=}250$)}
  \end{minipage}
  \caption{Second class-wise activation heatmaps comparing \ssae and \pdod under $T{=}4000$ (left pair) and DDIM $T{=}250$ (right pair). Consistent with Figure~\ref{fig:act_heatmap_label4_t4000}, \pdod suppresses cross-timestep spatial drift.}
  \label{fig:act_heatmap_label6_t250}
\end{figure}

To test whether selected low-entropy latents stay spatially stable over time, Figures~\ref{fig:act_heatmap_t4000}--\ref{fig:act_heatmap_label6_t250} project \ssae and \pdod activations back to the image plane under both the 4000-step training schedule and 250-step DDIM compression.
Across both examples and sampling schedules, \pdod keeps activation intensity localized in a consistent image region, whereas \ssae responses drift across denoising steps.

\FloatBarrier
\section{Extensibility Checks Across Layers, Budgets, and Architectures}
\label{sec:app_norm_ablation_gain}

\begin{figure}[htb]
  \centering
  \begin{minipage}[t]{0.34\linewidth}
    \centering
    \includegraphics[width=\linewidth]{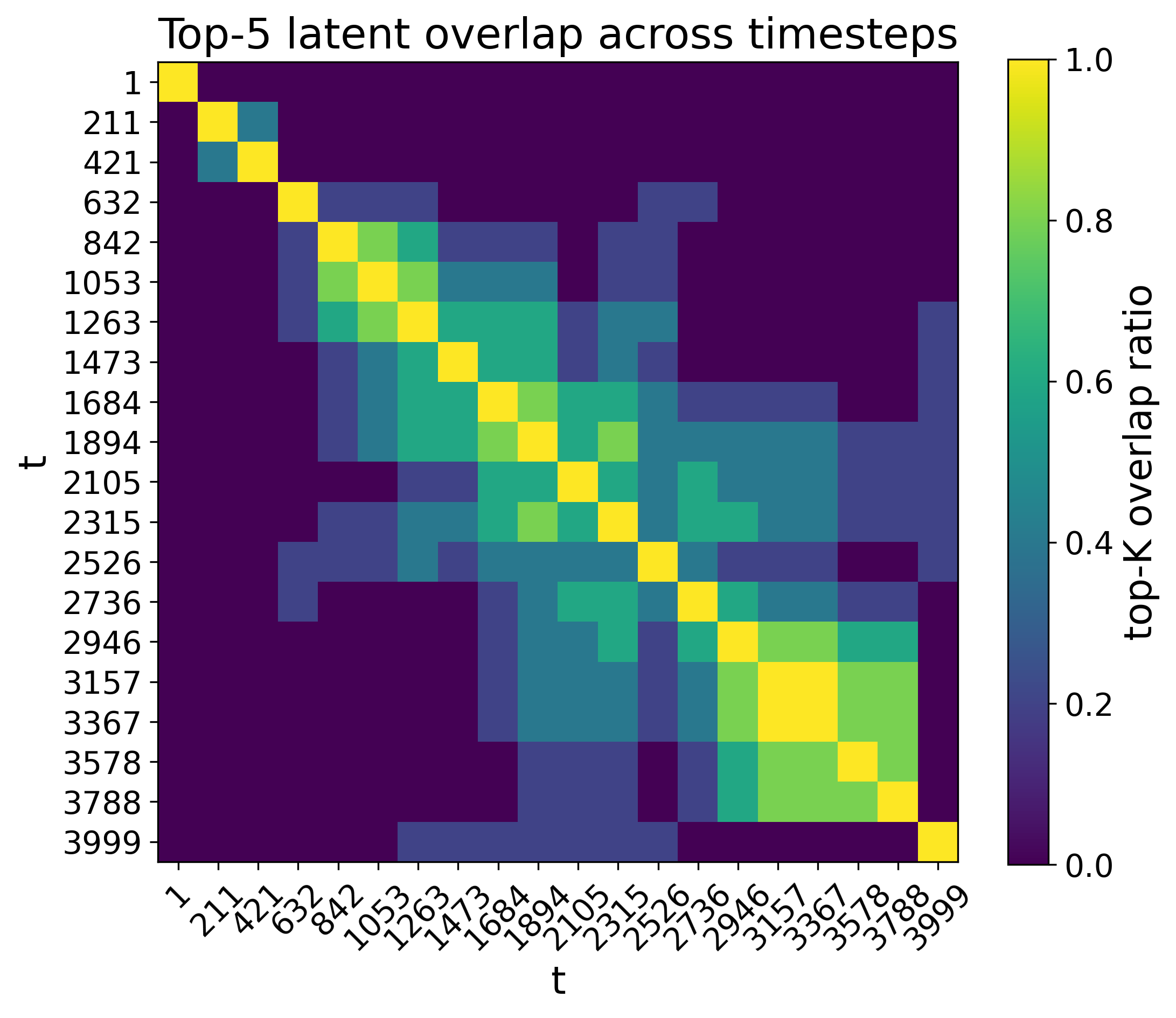}
    \centerline{\small \ssae}
  \end{minipage}\hspace{0.06\linewidth}
  \begin{minipage}[t]{0.34\linewidth}
    \centering
    \includegraphics[width=\linewidth]{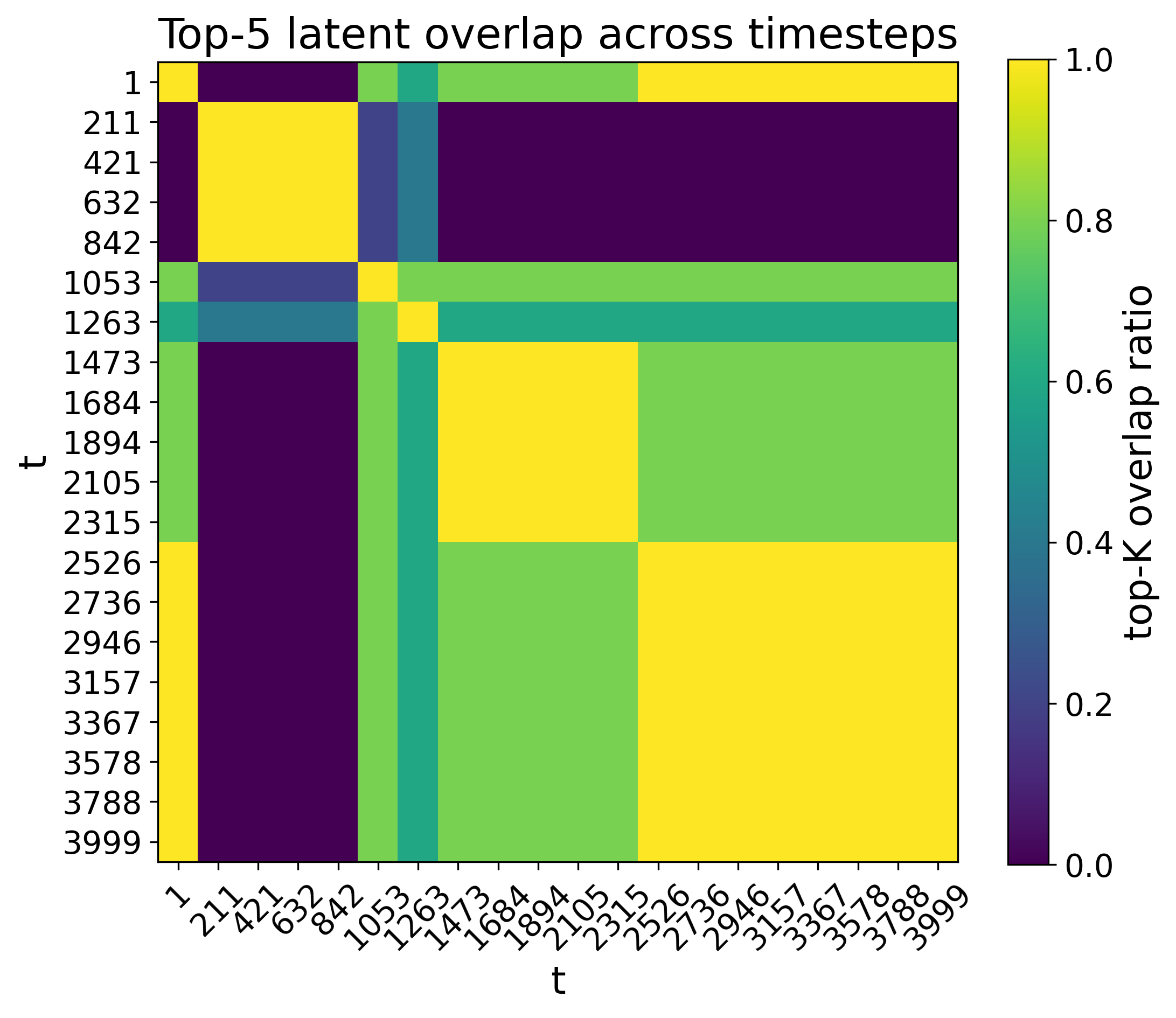}
    \centerline{\small \gdod}
  \end{minipage}
  \caption{Pairwise Top-5 latent IoU matrices across timesteps at deep decoder layer \texttt{output\_blocks.7} on \lld. Because image-adjacent layers follow near-global scaling, \gdod already achieves strong overlap over \ssae.}
  \label{fig:app_iou_matrix_layers}
\end{figure}

This appendix checks whether the DoD objective generalizes across decoder layers, larger steering budgets ($K{=}100$), and TopK SAE parameterizations.
Figure~\ref{fig:app_iou_matrix_layers} compares \ssae and \gdod at \texttt{output\_blocks.7}.
Consistent with the scale diagnostic in Figure~\ref{fig:app_layer_scale_grid}, deep image-adjacent features behave more linearly, so \gdod already yields strong temporal overlap at this layer.
In practice, inspecting the local residual-scale diagnostic at the target hook layer indicates whether piecewise or global normalization is preferable.

\begin{figure}[htb]
  \centering
  \includegraphics[width=0.74\linewidth]{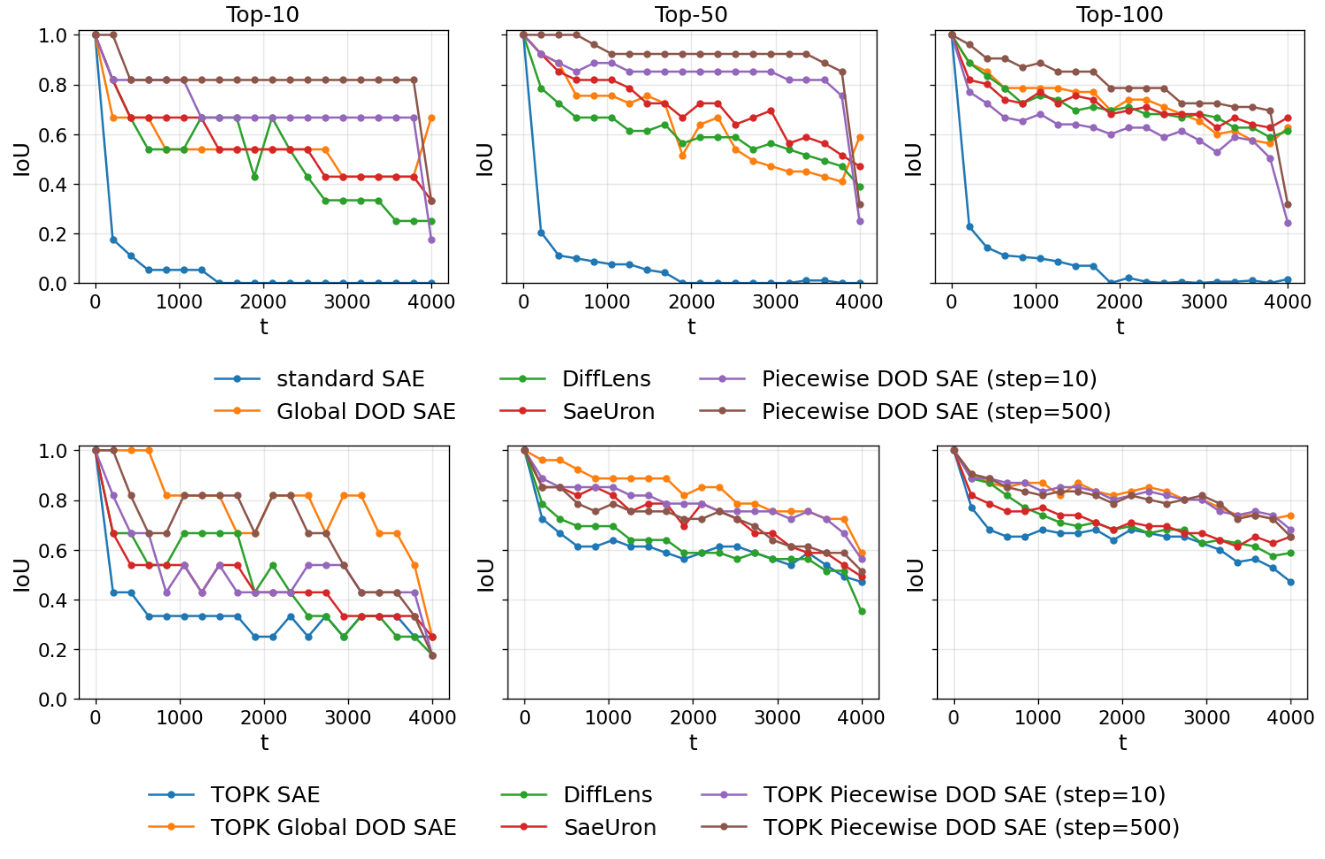}
  \caption{Temporal IoU across ReLU (top) and TopK (bottom) SAE backbones on \lld, comparing top-$K$ sets at timestep $t$ against $t{=}1$ for $K \in \{10, 50, 100\}$.}
  \label{fig:app_relu_topk_full}
\end{figure}

Table~\ref{tab:app_lld_topk100_cls} extends the downstream \lld classifier probe to $K{=}100$, where \pdod achieves the highest accuracy, area under the receiver operating characteristic curve (AUC), and F1 across all four architectures.
Figure~\ref{fig:app_relu_topk_full} compares ReLU and TopK SAEs across $K \in \{10, 50, 100\}$ on \lld: DoD-SAEs preserve higher mid-trajectory IoU under both architectures.

\begin{table}[htb]
  \centering
  \renewcommand{\arraystretch}{1.00}
  \footnotesize
  \setlength{\tabcolsep}{6pt}
  \caption{\lld guided-only classification with top-$K{=}100$ steering (mean $\pm$ std, \%; row winners bolded).}
  \label{tab:app_lld_topk100_cls}
  \begin{tabular}{llcccc}
    \toprule
    Metric & Classifier & \saeuron & \difflens & \gdod & \pdod \\
    \midrule
    \multirow{4}{*}{Accuracy $\uparrow$}
     & ConvNeXt & 66.0\std{1.8} & 62.6\std{3.5} & 68.5\std{1.5} & \textbf{69.5}\std{1.1} \\
     & VMamba & 64.0\std{4.1} & 67.5\std{2.6} & 66.7\std{1.9} & \textbf{69.9}\std{1.6} \\
     & ViM & 64.6\std{3.7} & 66.9\std{1.9} & 64.8\std{2.5} & \textbf{68.0}\std{2.0} \\
     & OverLoCK & 65.5\std{5.4} & 63.4\std{3.0} & 65.1\std{2.2} & \textbf{67.7}\std{1.7} \\
    \midrule
    \multirow{4}{*}{AUC $\uparrow$}
     & ConvNeXt & 71.8\std{2.8} & 69.7\std{3.4} & 75.4\std{2.9} & \textbf{76.2}\std{1.4} \\
     & VMamba & 71.1\std{3.9} & 73.2\std{3.0} & 71.0\std{1.9} & \textbf{76.5}\std{2.1} \\
     & ViM & 71.3\std{3.9} & 72.5\std{1.9} & 70.7\std{3.2} & \textbf{74.4}\std{2.1} \\
     & OverLoCK & 69.9\std{4.3} & 69.3\std{3.5} & 70.4\std{1.0} & \textbf{72.9}\std{2.2} \\
    \midrule
    \multirow{4}{*}{F1 $\uparrow$}
     & ConvNeXt & 65.7\std{2.1} & 62.0\std{3.7} & 68.4\std{1.4} & \textbf{69.3}\std{1.1} \\
     & VMamba & 63.2\std{4.4} & 66.6\std{3.5} & 66.3\std{1.9} & \textbf{69.5}\std{1.6} \\
     & ViM & 63.9\std{4.0} & 66.3\std{2.2} & 64.3\std{2.8} & \textbf{67.8}\std{2.1} \\
     & OverLoCK & 65.1\std{5.9} & 62.0\std{3.4} & 64.5\std{3.2} & \textbf{67.5}\std{1.9} \\
    \bottomrule
  \end{tabular}
\end{table}

\FloatBarrier
\section{Transfer to Natural Images and Transformer Backbones}
\label{sec:app_mvtec_generalization_section}

\subsection{Stable Diffusion on ImageNet-64}
\label{subsec:app_imagenet_sd}

To test heterogeneous natural images with a pretrained latent diffusion backbone, we evaluate five SAE variants on Downsampled ImageNet-64~\citep{chrabaszcz2017downsampled} (\texttt{sradc/\allowbreak imagenet\_\allowbreak resized\_\allowbreak 64x64}) using a frozen Stable Diffusion model~\citep{rombach2022high}.
All five variants train for 20k steps with batch size 128 on one NVIDIA A100 80 GB Graphics Processing Unit (GPU), and we select the lowest validation-loss checkpoint.

To separate the DoD target from SAE parameterization, we test ReLU \pdod (learning rate $10^{-4}$) alongside two architecture-controlled \pdod variants using \saeuron's BatchTopK~\citep{bussmann2024batchtopk} with auxiliary top-$K$ (AuxK) activation ($k \in \{128, 32\}$, learning rate $4\times10^{-4}$).
We compare them against \saeuron (BatchTopK+AuxK, $k{=}32$, learning rate $4\times10^{-4}$) and \difflens (per-token TopK, $k{=}32$, learning rate $10^{-4}$).

\begin{table}[ht]
  \centering
  \renewcommand{\arraystretch}{1.07}
  \footnotesize
  \setlength{\tabcolsep}{2.5pt}
  \caption{Stable Diffusion evaluation on ImageNet-64 at two target matched-effect levels ($\ell_2{=}0.03$ and $\ell_2{=}0.1$). Metrics report IoU, SSC LPIPS, SSC SSIM, and effect cosine (Cos) as mean $\pm$ std in \%.}
  \label{tab:imagenet_sd_generalization}
  \begin{tabular}{@{}lccccccc@{}}
    \toprule
    & & \multicolumn{3}{c}{$\ell_2 = 0.03$} & \multicolumn{3}{c}{$\ell_2 = 0.1$} \\
    \cmidrule(lr){3-5} \cmidrule(lr){6-8}
    Method & IoU $\uparrow$ & LPIPS $\downarrow$ & SSIM $\uparrow$ & Cos $\uparrow$ & LPIPS $\downarrow$ & SSIM $\uparrow$ & Cos $\uparrow$ \\
    \midrule
    \pdod (ReLU) & 46.6\std{0.3} & \textbf{7.5}\std{0.3} & \textbf{86.4}\std{1.0} & 25.4\std{0.7} & \textbf{19.0}\std{0.9} & \textbf{77.1}\std{0.3} & 31.4\std{0.4} \\
    \pdod (BatchTopK, $k{=}128$) & 60.8\std{0.0} & 8.4\std{0.7} & 84.9\std{1.0} & 26.7\std{1.2} & 20.5\std{2.4} & 74.5\std{1.4} & 32.6\std{0.9} \\
    \pdod (BatchTopK, $k{=}32$) & \textbf{64.7}\std{1.1} & 8.2\std{0.2} & 83.7\std{1.4} & 26.5\std{1.5} & 21.1\std{1.1} & 74.4\std{0.8} & 31.6\std{1.3} \\
    \saeuron & 31.9\std{0.5} & 8.9\std{0.3} & 83.2\std{1.1} & \textbf{26.9}\std{0.1} & 24.2\std{0.5} & 73.1\std{0.6} & 38.5\std{0.5} \\
    \difflens & 33.9\std{0.5} & 9.3\std{0.2} & 83.3\std{1.4} & 26.7\std{0.1} & 24.5\std{0.4} & 73.6\std{0.6} & \textbf{38.6}\std{0.6} \\
    \bottomrule
  \end{tabular}
\end{table}

Table~\ref{tab:imagenet_sd_generalization} reports latent IoU together with matched-effect SSC and effect cosine at $\ell_2{=}0.03$ and $\ell_2{=}0.1$.
All three \pdod variants improve temporal IoU over \saeuron (31.9\%) and \difflens (33.9\%), with BatchTopK \pdod ($k{=}32$) reaching 64.7\%.
At both target effect levels, ReLU \pdod achieves the lowest SSC LPIPS and highest SSC SSIM, while both BatchTopK \pdod variants also outperform \saeuron on perceptual consistency.
Although \saeuron and \difflens obtain higher raw effect cosine at $\ell_2{=}0.1$, their perceptual consistency degrades sharply (LPIPS 24.2--24.5\% vs.\ 19.0\% for ReLU \pdod).

\subsection{\mvtec with LDM and DiT Backbones}
\label{subsec:app_mvtec_ldm_dit}

\begin{figure}[htb]
  \centering
  \includegraphics[width=0.92\linewidth]{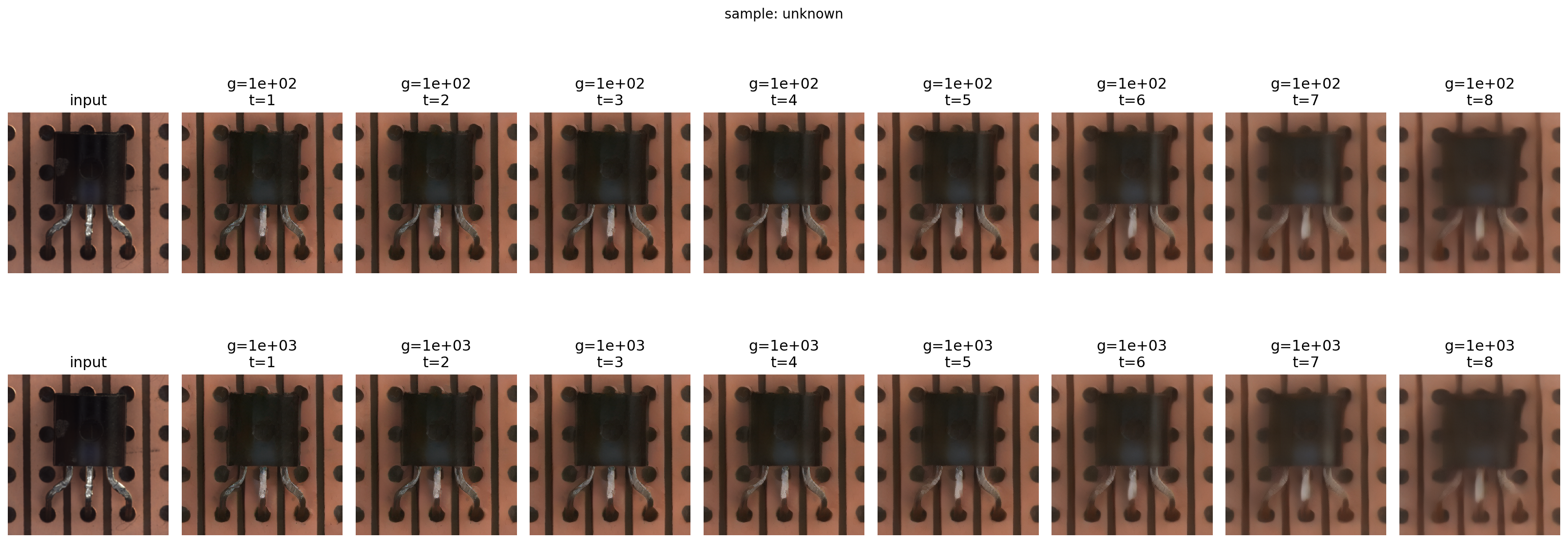}
  \caption{\mvtec chip case study under an LDM backbone and 10-step DDIM sampler. Steering alters the lower-left abnormal pin while preserving the rest of the chip.}
  \label{fig:app_mvtec_case_study}
\end{figure}

\begin{figure}[htb]
  \centering
  \begin{minipage}[t]{0.48\linewidth}
    \centering
    \includegraphics[width=\linewidth]{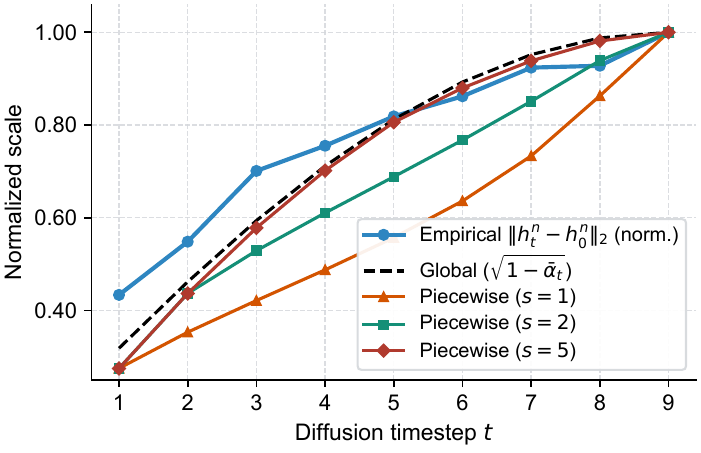}\\[0.2em]
    {\small (a) Normalized residual-scale curves}
  \end{minipage}\hfill
  \begin{minipage}[t]{0.48\linewidth}
    \centering
    \includegraphics[width=\linewidth]{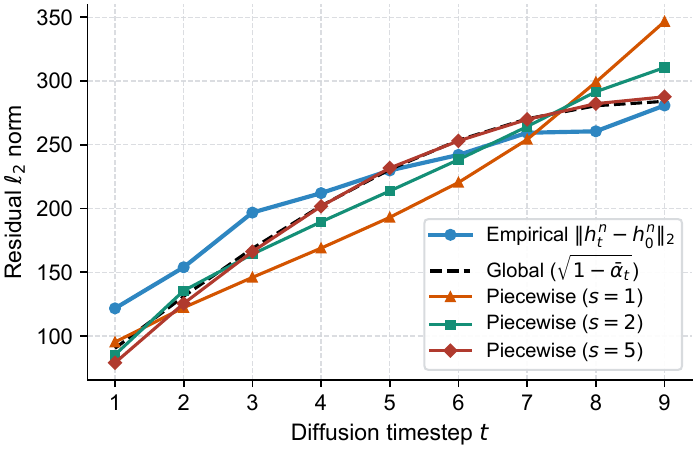}\\[0.2em]
    {\small (b) Fitted residual-scale curves}
  \end{minipage}
  \caption{\mvtec local-residual scale diagnostics at \texttt{middle\_block.1} comparing empirical hidden-residual norms against global and piecewise schedule factors: \textbf{(a)} max-normalized curves and \textbf{(b)} least-squares fitted scales.}
  \label{fig:app_mvtec_norm_pair}
\end{figure}

Tables~\ref{tab:app_mvtec_generalization} and~\ref{tab:app_mvtec_dit_generalization} report industrial anomaly experiments on \mvtec~\citep{bergmann2019mvtec} across three repeats under both a 10-step DDIM LDM backbone~\citep{rombach2022high} and a DiT denoiser~\citep{peebles2023dit}, covering Top-10, Top-50, and Top-100 IoU together with perceptual SSC.
\pdod leads across both LDM and DiT on latent IoU and perceptual SSC, outperforming \saeuron and \difflens by over 18 Top-10 IoU points and 11 LPIPS points on the transformer backbone.
Figure~\ref{fig:app_mvtec_case_study} shows a localized chip-pin edit under the LDM backbone, where steering modifies the lower-left abnormal pin while preserving the chip body and surrounding pins.
For \mvtec interval selection, we apply the local-residual scale diagnostic from Eq.~(\ref{eq:app_lld_local_residual_scale}) before metric evaluation, as plotted in Figure~\ref{fig:app_mvtec_norm_pair}.

\begin{table}[ht]
  \centering
  \renewcommand{\arraystretch}{1.07}
  \footnotesize
  \setlength{\tabcolsep}{6pt}
  \caption{\mvtec validation with an LDM backbone and 10-step DDIM sampler (mean $\pm$ std over three repeats, \%).}
  \label{tab:app_mvtec_generalization}
  \begin{tabular}{y{82}x{56}x{56}x{60}x{48}x{48}}
    \toprule
    Method / variant & Top-10 IoU $\uparrow$ & Top-50 IoU $\uparrow$ & Top-100 IoU $\uparrow$ & LPIPS $\downarrow$ & SSIM $\uparrow$ \\
    \midrule
    \pdod ($s{=}5$) & 82.8\std{0.9} & 96.1\std{0.7} & 98.0\std{0.6} & \textbf{27.9}\std{0.1} & \textbf{69.1}\std{0.4} \\
    \pdod ($s{=}2$) & \textbf{83.4}\std{0.5} & \textbf{96.2}\std{0.1} & 98.0\std{0.7} & \textbf{27.9}\std{0.1} & \textbf{69.1}\std{0.4} \\
    \gdod & 82.2\std{2.5} & 88.2\std{0.7} & \textbf{99.1}\std{0.6} & 28.2\std{0.3} & 69.0\std{0.5} \\
    \saeuron & 80.2\std{3.2} & 91.2\std{2.2} & 87.6\std{1.4} & 29.4\std{0.1} & 68.1\std{0.2} \\
    \difflens & 23.9\std{1.3} & 60.3\std{5.5} & 77.7\std{4.9} & 28.4\std{0.2} & 68.3\std{0.6} \\
    \bottomrule
  \end{tabular}
\end{table}

\begin{table}[ht]
  \centering
  \renewcommand{\arraystretch}{1.07}
  \footnotesize
  \setlength{\tabcolsep}{6pt}
  \caption{\mvtec validation with a DiT denoiser across three repeats (mean $\pm$ std, \%).}
  \label{tab:app_mvtec_dit_generalization}
  \begin{tabular}{y{82}x{56}x{56}x{60}x{48}x{48}}
    \toprule
    Method & Top-10 IoU $\uparrow$ & Top-50 IoU $\uparrow$ & Top-100 IoU $\uparrow$ & LPIPS $\downarrow$ & SSIM $\uparrow$ \\
    \midrule
    \pdod & \textbf{56.2}\std{2.4} & \textbf{62.1}\std{3.9} & \textbf{67.8}\std{3.1} & \textbf{35.5}\std{0.3} & \textbf{54.8}\std{0.1} \\
    \difflens & 38.0\std{1.1} & 50.9\std{3.2} & 46.5\std{1.8} & 47.8\std{0.9} & 51.3\std{0.4} \\
    \saeuron & 24.2\std{2.5} & 17.6\std{5.4} & 17.6\std{3.9} & 46.7\std{0.3} & 52.0\std{0.2} \\
    \bottomrule
  \end{tabular}
\end{table}

\FloatBarrier
\section{Training, Compute, and Split Details}
\label{sec:appendix_training_details}

\begin{figure}[ht]
  \centering
  \includegraphics[width=\linewidth]{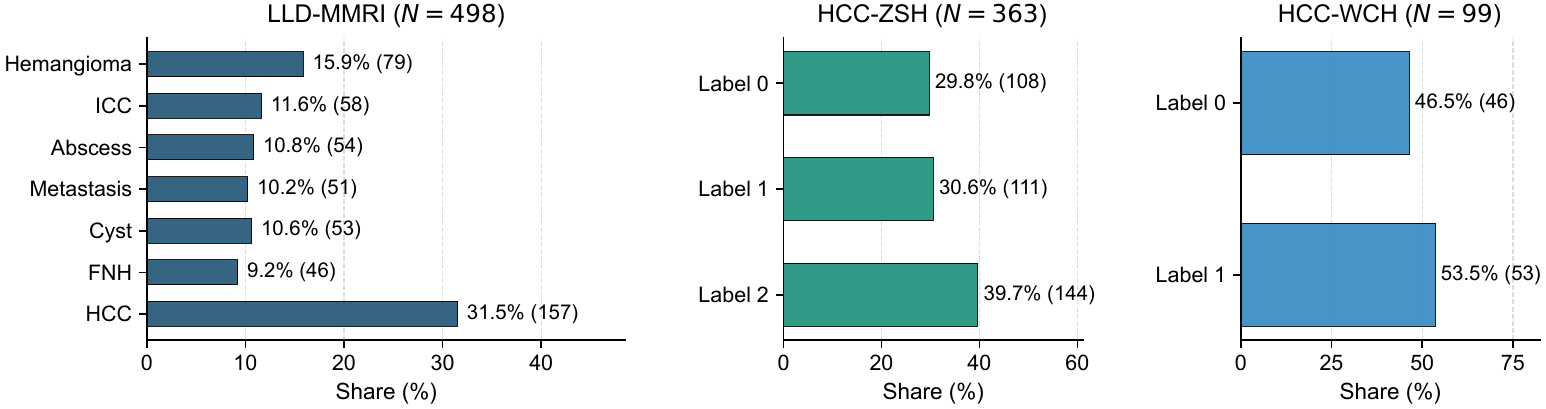}
  \caption{Class label distributions (share in \% and sample counts) across \lld, \zsh, and \wch. None of the three cohorts is dominated by a single class, supporting unweighted label entropy for candidate selection.}
  \label{fig:app_medical_label_pies}
\end{figure}

\paragraph{Dataset splits and leakage control.}
For downstream liver MRI classification, we hold out 15\% of subjects as a test set and run class-stratified, patient-disjoint 5-fold cross-validation on the remaining 85\%.
Diffusion models and SAEs train solely on the training split, while label entropy, candidate latent ranking, $K$, gain, interval $s$, normalization, and hook layer are chosen on validation subjects only.
Guided samples for classifier training are generated only from training subjects, and the held-out test split is used exclusively for final evaluation.
Figure~\ref{fig:app_medical_label_pies} shows the class distributions across the three liver MRI cohorts; none is dominated by a single class, which supports unweighted label entropy as a selection heuristic.

\paragraph{Evaluation protocol and downstream classifier setup.}
Standard deviations in Tables~\ref{tab:ssc_iou_summary} and~\ref{tab:cross_dataset_ssc_iou_summary} are computed over random noise seeds starting from \texttt{noise\_seed}=2026.
For $T{=}4000$ medical experiments, IoU averages across 20 approximately uniform timesteps ($\{1, 211, 421, \dots, 3999\}$) against reference $t_{\mathrm{ref}}{=}1$, and SSC evaluates eight uniformly spaced interior timesteps.
For downstream classification (Table~\ref{tab:augmentation_results}), all four classifiers start from public pretrained checkpoints and train with Adam~\citep{kingma2015adam}, batch size 32, up to 110 epochs, validation-loss early stopping, and cross-entropy with 0.1 label smoothing.
Training uses random resize-crop, validation and test use center crop, and no mixup is applied; learning rate and weight decay initialize at $10^{-4}$, are tuned on validation, and stay identical across Real and all SAE-guided conditions.

\paragraph{Diffusion, SAE, and steering-compute specifications.}
Tables~\ref{tab:app_diffusion_hparams} and~\ref{tab:app_sae_hparams} list U-Net (with exponential moving average, EMA) and SAE hyperparameters.
All compared SAEs share hook layer \texttt{middle\_block.1} ($d_{\mathrm{in}}{=}512$, $d_{\mathrm{sae}}{=}32{,}768$), a 3000-epoch budget, and DDIM-250 evaluation.
Default ReLU \pdod has 33.6M trainable parameters with $\ell_1$ coefficient $10^{-4}$, dead-neuron window 64 steps, and threshold $10^{-6}$.
Table~\ref{tab:app_steering_compute} measures wall-clock steering latency and peak GPU memory on an NVIDIA RTX 4090 (24 GB) with batch size 4, 64 test images, eight timesteps, and three repeats (180 timed images after warm-up).
\pdod incurs roughly $1.9\times$ wall-clock overhead and 0.73--0.83 GiB extra peak memory due to the extra frozen-denoiser forward pass for $h_b$.

\begin{table}[ht]
  \centering
  \renewcommand{\arraystretch}{1.07}
  \footnotesize
  \setlength{\tabcolsep}{4pt}
  \caption{Class-conditioned U-Net diffusion pretraining hyperparameters shared across the three liver MRI benchmarks.}
  \label{tab:app_diffusion_hparams}
  \begin{tabular}{@{}ll@{\hspace{1.2em}}ll@{}}
    \toprule
    Hyperparameter & Value & Hyperparameter & Value \\
    \midrule
    U-Net parameters & $\approx$174M & Timesteps $T$ & 4000 (cosine $\beta$-schedule) \\
    Training epochs & 3000 & Batch size & 64 / 32 / 24 (LLD / WCH / ZSH) \\
    Hardware & Single NVIDIA L40 ($\approx$48 h) & EMA / mask ratio & 0.9999 / 0.5 \\
    Init checkpoint & \texttt{imagenet64\_uncond\_vlb\_100M\_1500k} & Optimizer / LR & AdamW / $5\times10^{-5}$ \\
    \bottomrule
  \end{tabular}
\end{table}

\begin{table}[htb]
  \centering
  \renewcommand{\arraystretch}{1.07}
  \footnotesize
  \setlength{\tabcolsep}{7pt}
  \caption{Matched \lld SAE configurations across \saeuron, \difflens, and \pdod at hook layer \texttt{middle\_block.1} ($d_{\mathrm{in}}{=}512$, $d_{\mathrm{sae}}{=}32{,}768$).}
  \label{tab:app_sae_hparams}
  \begin{tabular}{lccc}
    \toprule
    Config & \saeuron & \difflens & \pdod \\
    \midrule
    SAE type & \saeuron & \difflens & ReLU / TopK \\
    Active features & TopK $k{=}32$ & TopK $k{=}32$ & ReLU / TopK $k{=}32$ \\
    Activation & BatchTopK & TopK & ReLU+$\ell_1$ / TopK \\
    Learning rate & $4\times10^{-4}$ & $10^{-4}$ & $10^{-4}$ \\
    Hook layer & \texttt{middle\_block.1} & \texttt{middle\_block.1} & \texttt{middle\_block.1} \\
    Diffusion eval & DDIM-250 & DDIM-250 & DDIM-250 \\
    \bottomrule
  \end{tabular}
\end{table}

\begin{table}[htb]
  \centering
  \renewcommand{\arraystretch}{1.07}
  \footnotesize
  \caption{Steering-time computation on an NVIDIA RTX 4090 (180 timed images, eight timesteps).}
  \label{tab:app_steering_compute}
  \begin{tabular}{lx{58}x{62}x{66}x{64}}
    \toprule
    Method & Wall-clock $\downarrow$ & Time/image $\downarrow$ & Throughput $\uparrow$ & Peak memory $\downarrow$ \\
    \midrule
    \difflens & 8.5 s & 47.1 ms & 21.2 img/s & 1.95 GiB \\
    \saeuron & 8.6 s & 47.6 ms & 21.0 img/s & 2.05 GiB \\
    \pdod & 16.6 s & 92.0 ms & 10.9 img/s & 2.78 GiB \\
    \bottomrule
  \end{tabular}
\end{table}

\FloatBarrier
\section{Gain Calibration, Diagnostics, and Failure Modes}
\label{sec:app_temporal_metric_diagnostics}

\subsection{Random-Baseline Gain Calibration Curves}
\label{subsec:app_gain_calibration}

\begin{figure}[htb]
  \centering
  \includegraphics[width=0.91\linewidth]{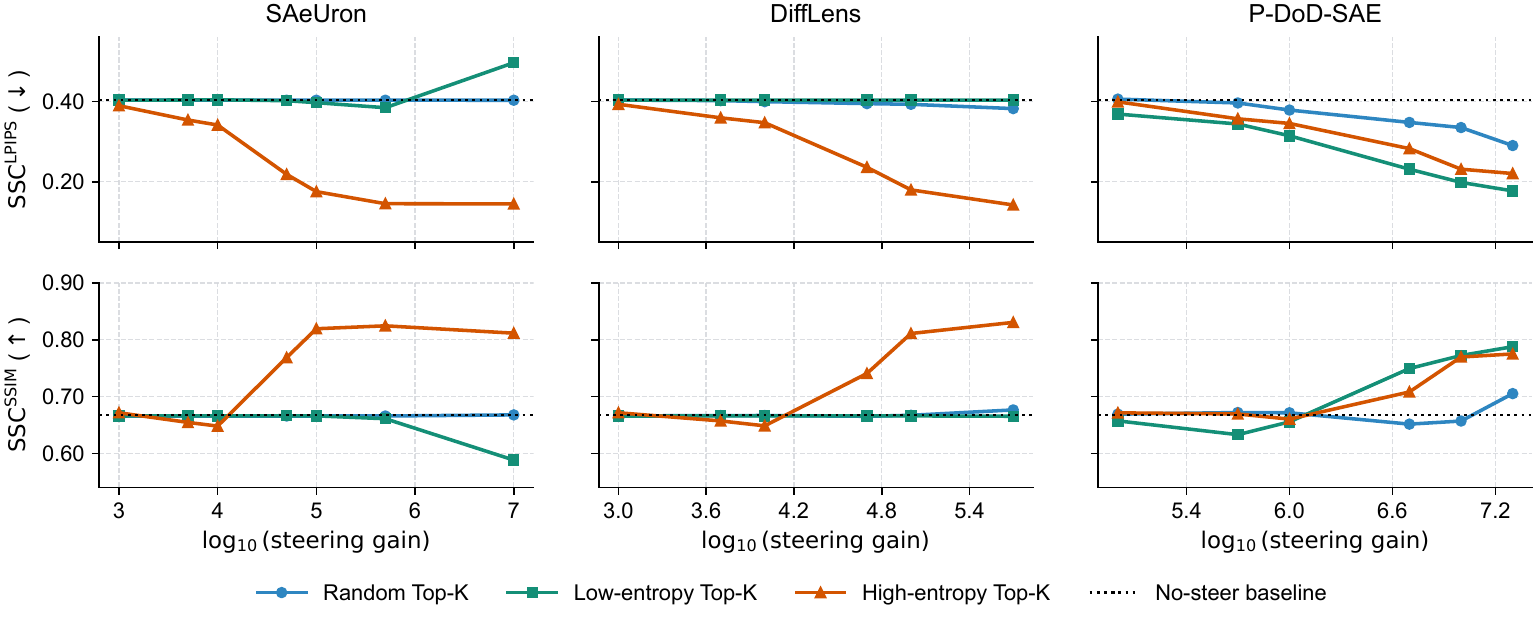}
  \caption{Random-baseline gain calibration on \lld for \saeuron~\citep{cywinski2025saeuron}, \difflens~\citep{shi2025dissecting}, and \pdod under random, high-entropy, and low-entropy top-$K$ selection. The dotted line marks no-steer reconstruction consistency.}
  \label{fig:ssc_gain_curves}
\end{figure}

\begin{figure}[htb]
  \centering
  \includegraphics[width=0.91\linewidth]{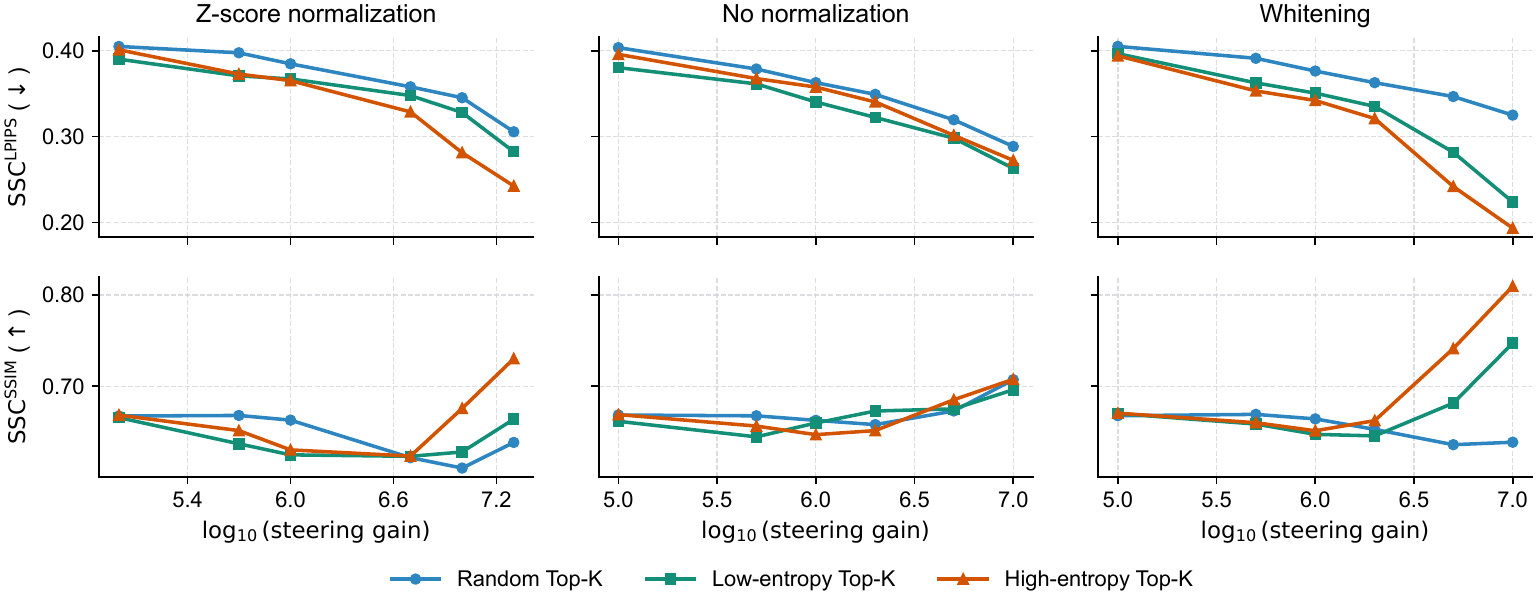}
  \caption{Normalization ablation gain sweeps on \lld under random-baseline alignment. Z-score normalization and whitening weaken low-entropy steering stability relative to \pdod across matched random-curve degradation.}
  \label{fig:app_norm_ablation_gain}
\end{figure}

Because raw steering gains $r$ are not directly comparable across SAE architectures or target normalizations, our random-baseline calibration aligns each method's gain sweep so that random top-$K$ steering induces a matched SSC degradation relative to the no-steer baseline.
Figure~\ref{fig:ssc_gain_curves} compares \saeuron, \difflens, and \pdod under this calibration on \lld: low-entropy \pdod latents maintain strong perceptual stability well beyond the no-steer baseline, whereas \saeuron and \difflens either barely move or collapse at larger gains.
Figure~\ref{fig:app_norm_ablation_gain} applies the same random-curve alignment to our normalization ablations (z-score, no normalization, and whitening), confirming that data-dependent normalizations weaken low-entropy steering stability versus \pdod.

\subsection{Supplementary Diagnostics and Raw Gain Magnitudes}
\label{subsec:app_supp_diagnostics}

\begin{figure}[htb]
  \centering
  \includegraphics[width=0.74\linewidth]{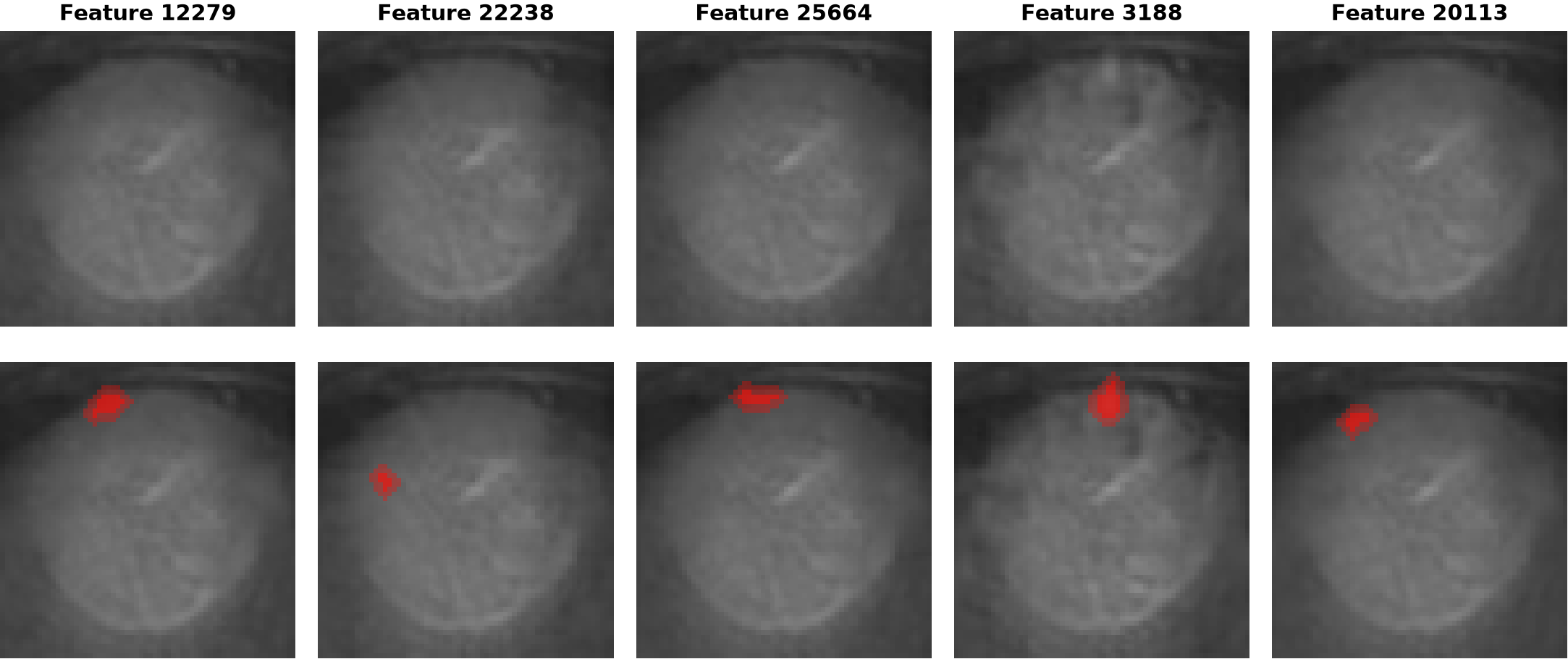}
  \vspace{0.15em}
  \includegraphics[width=0.74\linewidth]{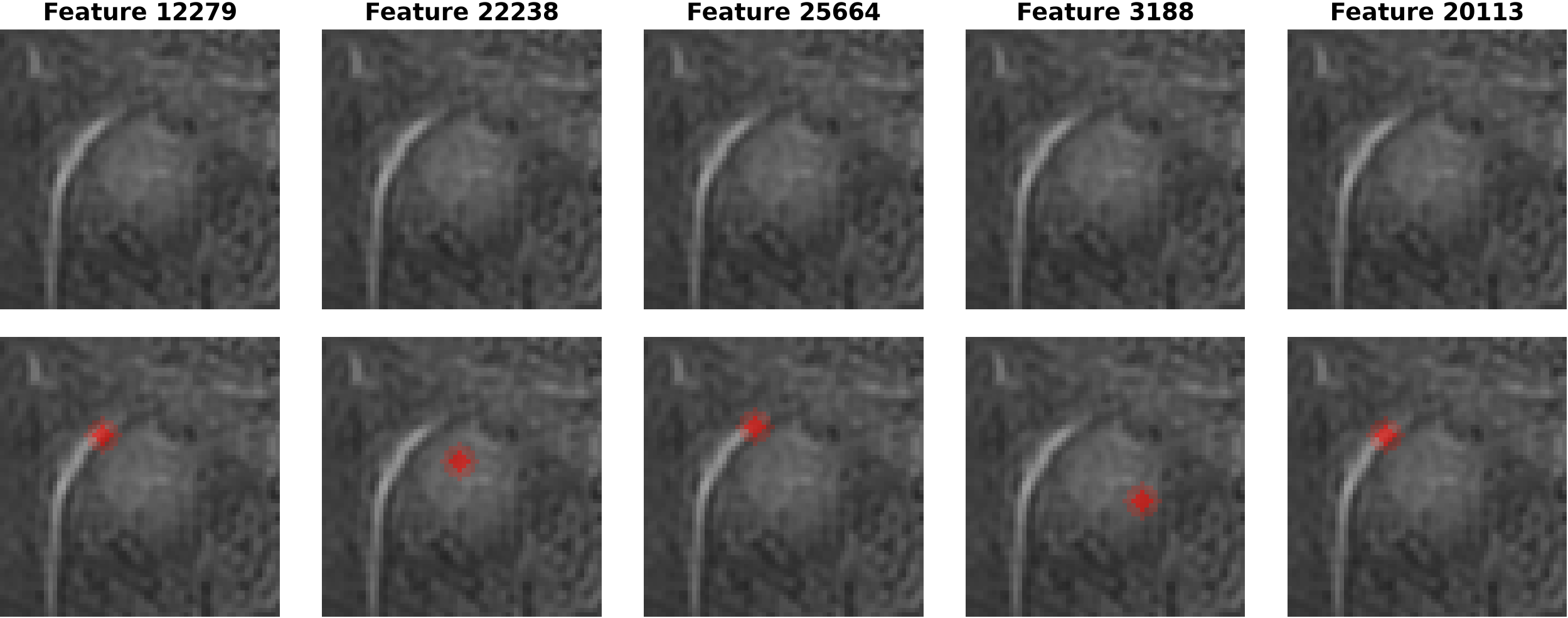}
  \caption{Concept-specific spatial responses in the cases from Figure~\ref{fig:app_medical_case_studies} (top) and Figure~\ref{fig:label_6} (bottom). Red overlays mark the activation support of five selected SAE features, each localizing to a distinct subregion inside the lesion rather than filling the entire rectangular ROI.}
  \label{fig:app_multi_concept_localization}
\end{figure}

We also report three supplementary diagnostics on \lld alongside raw gain-sweep magnitudes.
First, \emph{per-sample IoU} computes top-$K$ sets per image before averaging; we keep it supplementary because large-$K$ TopK codes can share many exact-zero coordinates.
Second, \emph{intervention-effect SSC} applies LPIPS/SSIM directly to steered difference maps $\Delta x_t$; for \saeuron, nearly constant maps yield zero-variance SSIM terms (not-a-number, NaN).
Third, \emph{ROI IoU} measures coarse overlap between steering heatmaps and rectangular lesion bounding boxes.
Because each box encloses the entire lesion while individual SAE concepts target localized subregions such as a capsule boundary or intratumoral compartment, box-level ROI IoU underestimates fine concept localization, as illustrated in Figure~\ref{fig:app_multi_concept_localization}.

Tables~\ref{tab:app_lld_supp_validity} and~\ref{tab:app_effect_cosine_l2} report these supplementary diagnostics and the raw gain-sweep magnitudes corresponding to the matched effect-$\ell_2$ evaluation in Table~\ref{tab:app_matched_effect_l2}.

\begin{table}[htb]
  \centering
  \renewcommand{\arraystretch}{1.03}
  \footnotesize
  \setlength{\tabcolsep}{7pt}
  \caption{Supplementary \lld diagnostics (\%). Per-sample IoU is reported at Top-50 and Top-100; Effect SSC reports LPIPS / SSIM on difference maps $\Delta x_t$.}
  \label{tab:app_lld_supp_validity}
  \begin{tabular}{lcccc}
    \toprule
    Method & Per-sample Top-50 $\uparrow$ & Per-sample Top-100 $\uparrow$ & Effect SSC $\downarrow$/$\uparrow$ & ROI IoU $\uparrow$ \\
    \midrule
    \saeuron & 87.4 & 91.8 & invalid / NaN & 36.1 \\
    \difflens & 93.5 & 96.6 & 17.9 / 75.2 & 34.3 \\
    \pdod & \textbf{97.8} & \textbf{98.9} & \textbf{12.3 / 81.2} & \textbf{37.0} \\
    \bottomrule
  \end{tabular}
\end{table}

\begin{table}[htb]
  \centering
  \renewcommand{\arraystretch}{1.03}
  \footnotesize
  \setlength{\tabcolsep}{7pt}
  \caption{Effect cosine and $\ell_2$ magnitude across raw steering gains on \lld.}
  \label{tab:app_effect_cosine_l2}
  \begin{tabular}{lcccccc}
    \toprule
    & \multicolumn{2}{c}{$\log r{=}3$} & \multicolumn{2}{c}{$\log r{=}5$} & \multicolumn{2}{c}{$\log r{=}7$} \\
    \cmidrule(lr){2-3} \cmidrule(lr){4-5} \cmidrule(lr){6-7}
    Method & Cos $\uparrow$ & $\ell_2$ & Cos $\uparrow$ & $\ell_2$ & Cos $\uparrow$ & $\ell_2$ \\
    \midrule
    \saeuron & 0.058 & 0.0003 & 0.061 & 0.0049 & 0.066 & 0.129 \\
    \difflens & 0.004 & 0.0001 & 0.004 & 0.0014 & 0.005 & 0.019 \\
    \pdod & \textbf{0.292} & \textbf{0.0026} & \textbf{0.422} & \textbf{0.0316} & \textbf{0.852} & \textbf{0.347} \\
    \bottomrule
  \end{tabular}
\end{table}

\subsection{Failure Modes and Diagnostic Boundaries}
\label{sec:failure_modes}

Understanding where \pdod and competing recipes fail clarifies the practical boundaries of piecewise latent normalization.
First, pushing steering gain too high degrades image quality even for \pdod: in Figure~\ref{fig:ssc_gain_curves}, extreme gains drive high-entropy and random latents into perceptual collapse, while \saeuron degrades and \difflens saturates before reaching the largest matched effect-$\ell_2$ targets (Table~\ref{tab:app_matched_effect_l2}).
Second, replacing analytic schedule normalization with empirical z-score or whitening calibration degrades IoU sharply (18.2\% and 15.2\% in Table~\ref{tab:ablation_norm_mask} and Figure~\ref{fig:app_norm_ablation_gain}), performing worse than \saeuron because sample-estimated statistics absorb random diffusion noise across sampled pairs.

Third, the local-linearity assumption breaks down when the interval $s$ is set too wide or when the hook sits close to the image output.
Widening $s$ from 500 to 1000 or 2000 drops IoU from 88.5\% to 65.7\% (Table~\ref{tab:piecewise_step_metrics}) and lowers local scale correlation (Table~\ref{tab:app_lld_local_scale_diagnostic}), while deep decoder layers such as \texttt{output\_blocks.7} approach global scaling where \gdod already matches \pdod (Figures~\ref{fig:app_layer_scale_grid} and~\ref{fig:app_iou_matrix_layers}).
Fourth, individual low-entropy latents often fire on localized subregions rather than full lesions (Figure~\ref{fig:app_multi_concept_localization}), so coarse rectangular ROI IoU separates methods only modestly (37.0\% vs.\ 36.1\% in Table~\ref{tab:app_lld_supp_validity}).
Finally, cross-domain transfer experiments beyond liver MRI (Appendix~\ref{sec:app_mvtec_generalization_section}) confirm that IoU and perceptual SSC gains hold on \mvtec (LDM and DiT) and ImageNet-64 (Stable Diffusion), although on ImageNet-64 at $\ell_2{=}0.1$, \pdod trails \saeuron and \difflens on raw pixel-difference cosine (Table~\ref{tab:imagenet_sd_generalization}).

\clearpage
\raggedbottom
\section{Per-Category Steering Visualizations on \lld}
\label{sec:appendix_full_visuals}

\begin{figure}[ht]
  \centering
  \includegraphics[width=0.95\linewidth,height=0.70\textheight,keepaspectratio]{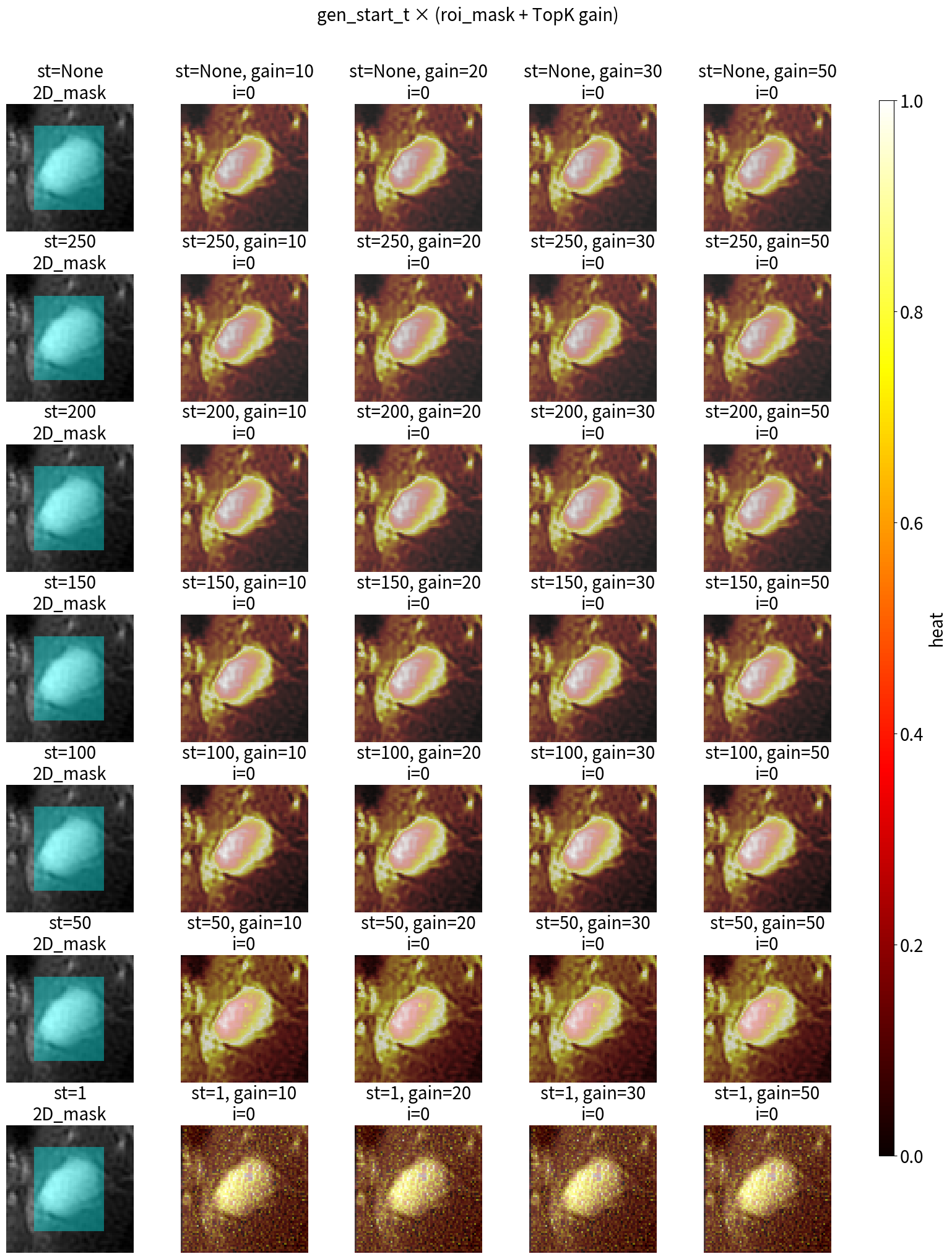}
  \caption{\textbf{Hepatic hemangioma (benign):} difference heatmaps $|x_{\mathrm{guided}} - x_{\mathrm{orig}}|$ with lesion ROI in column~1. Rows: $st \in \{50, 100, 150, 200, 250\}$; columns~2--5: gain $\in \{10, 20, 30, 50\}$.}
  \label{fig:label_0}
\end{figure}

\begin{figure}[p]
  \centering
  \includegraphics[width=0.99\linewidth,height=0.92\textheight,keepaspectratio]{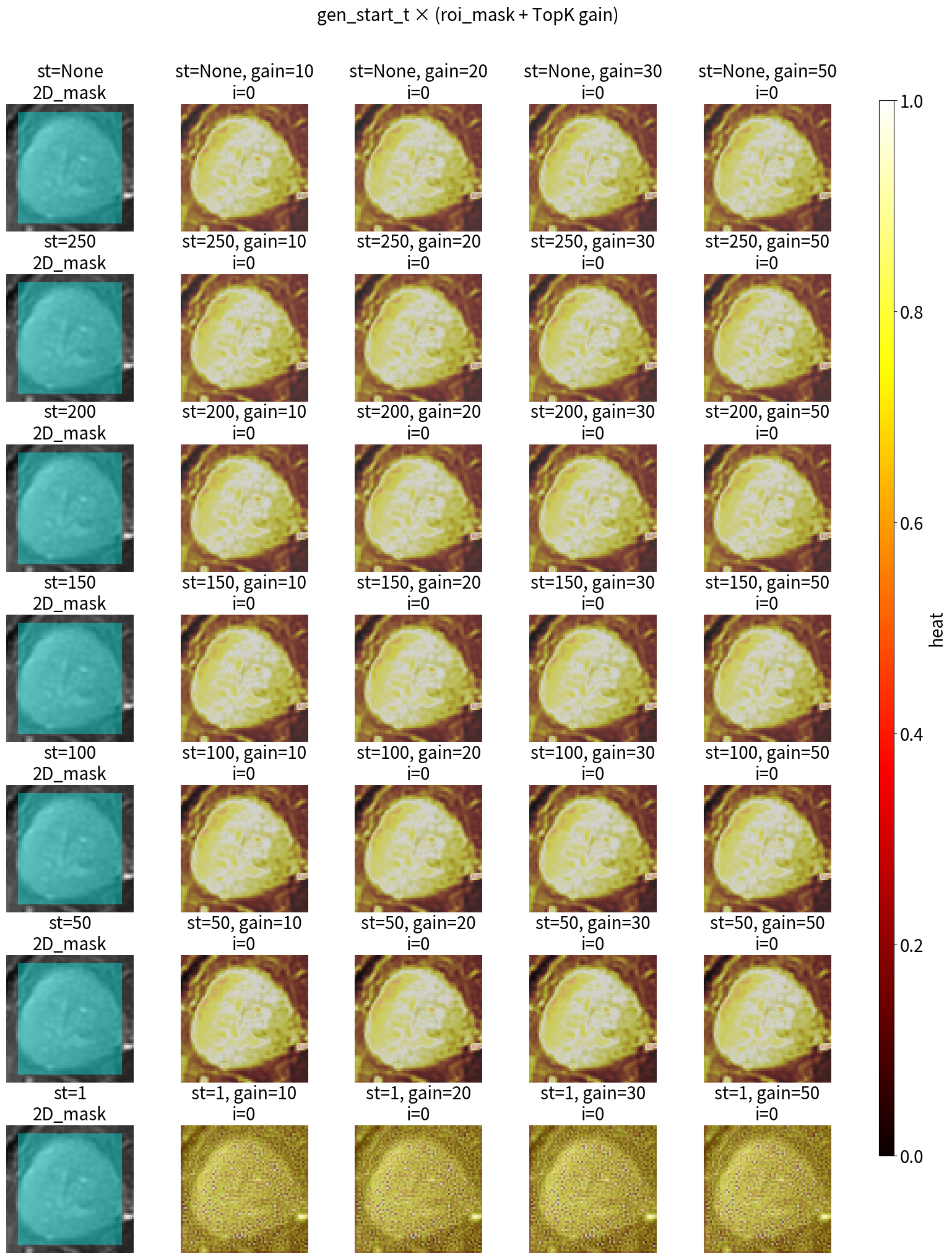}
  \caption{\textbf{Intrahepatic cholangiocarcinoma (malignant):} difference heatmaps with ROI in col.~1 (Fig.~\ref{fig:label_0}).}
  \label{fig:label_1}
\end{figure}

\begin{figure}[p]
  \centering
  \includegraphics[width=0.99\linewidth,height=0.92\textheight,keepaspectratio]{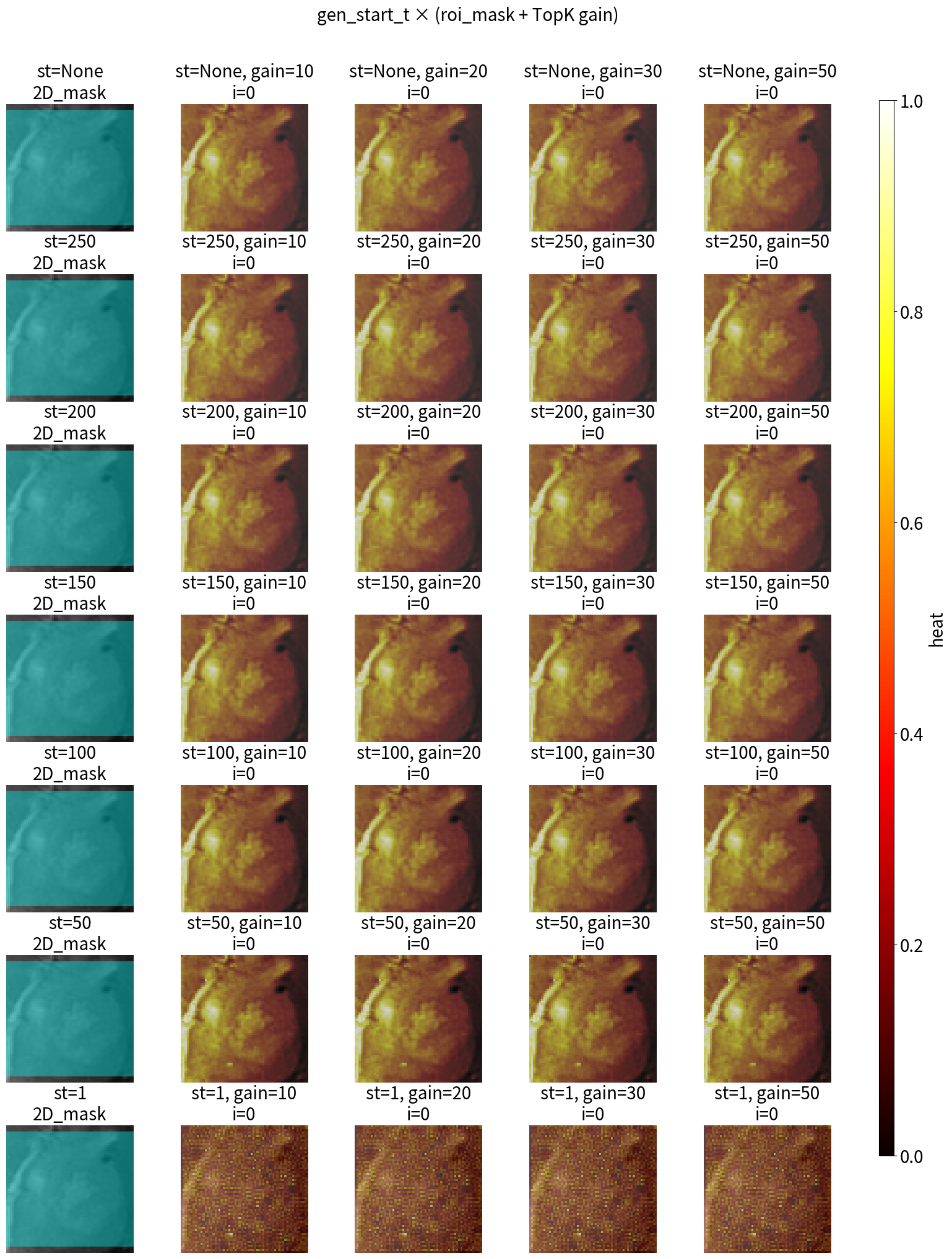}
  \caption{\textbf{Hepatic abscess (benign):} difference heatmaps with ROI in col.~1 (see Figure~\ref{fig:label_0}).}
  \label{fig:label_2}
\end{figure}

\begin{figure}[p]
  \centering
  \includegraphics[width=0.99\linewidth,height=0.92\textheight,keepaspectratio]{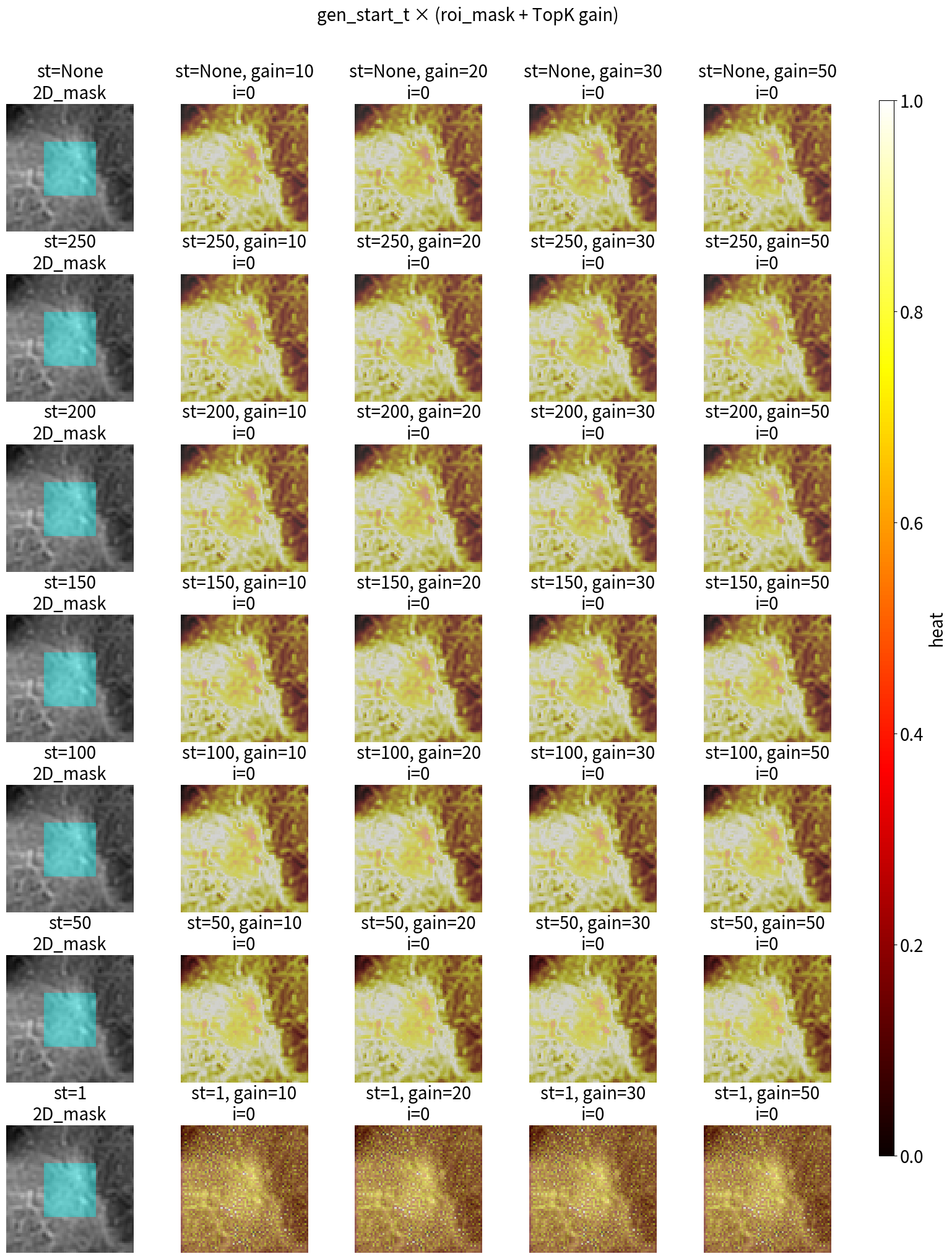}
  \caption{\textbf{Hepatic metastasis (malignant):} difference heatmaps with ROI in col.~1 (see Figure~\ref{fig:label_0}).}
  \label{fig:label_3}
\end{figure}

\begin{figure}[p]
  \centering
  \includegraphics[width=0.99\linewidth,height=0.92\textheight,keepaspectratio]{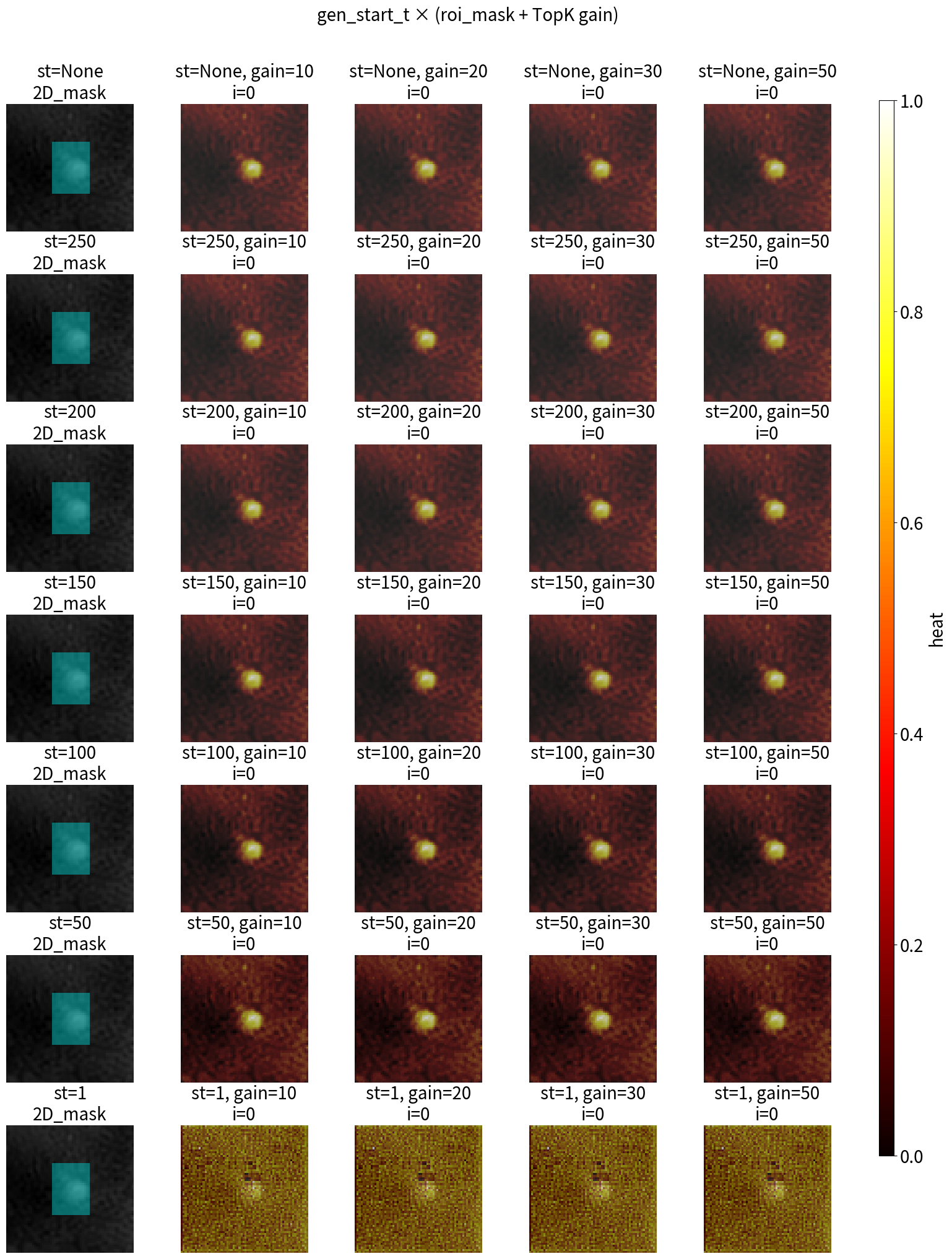}
  \caption{\textbf{Hepatic cyst (benign):} difference heatmaps with ROI in col.~1 (see Figure~\ref{fig:label_0}).}
  \label{fig:label_4}
\end{figure}

\begin{figure}[p]
  \centering
  \includegraphics[width=0.99\linewidth,height=0.92\textheight,keepaspectratio]{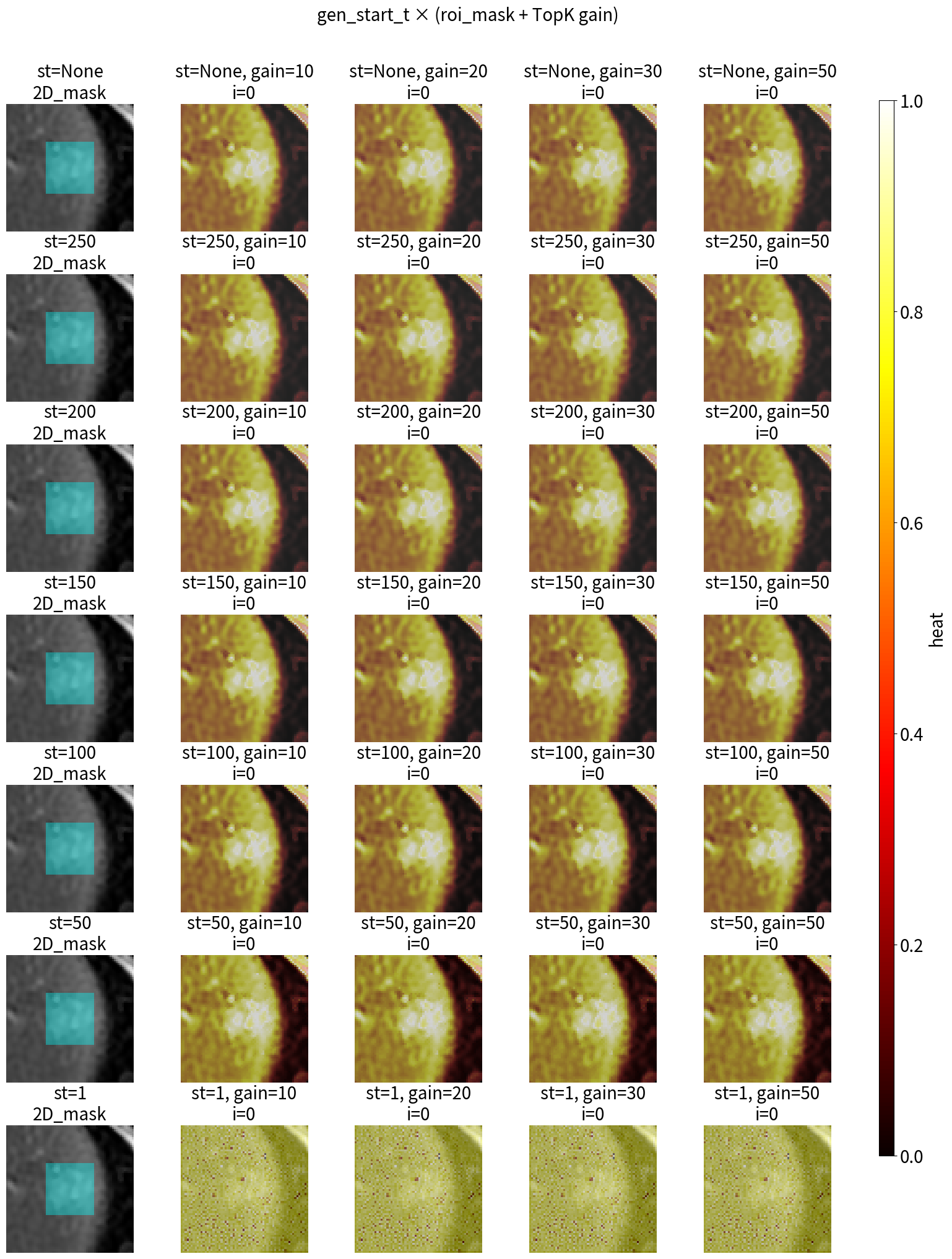}
  \caption{\textbf{Focal nodular hyperplasia (benign):} difference heatmaps with ROI in col.~1 (see Figure~\ref{fig:label_0}).}
  \label{fig:label_5}
\end{figure}

\begin{figure}[p]
  \centering
  \includegraphics[width=0.99\linewidth,height=0.90\textheight,keepaspectratio]{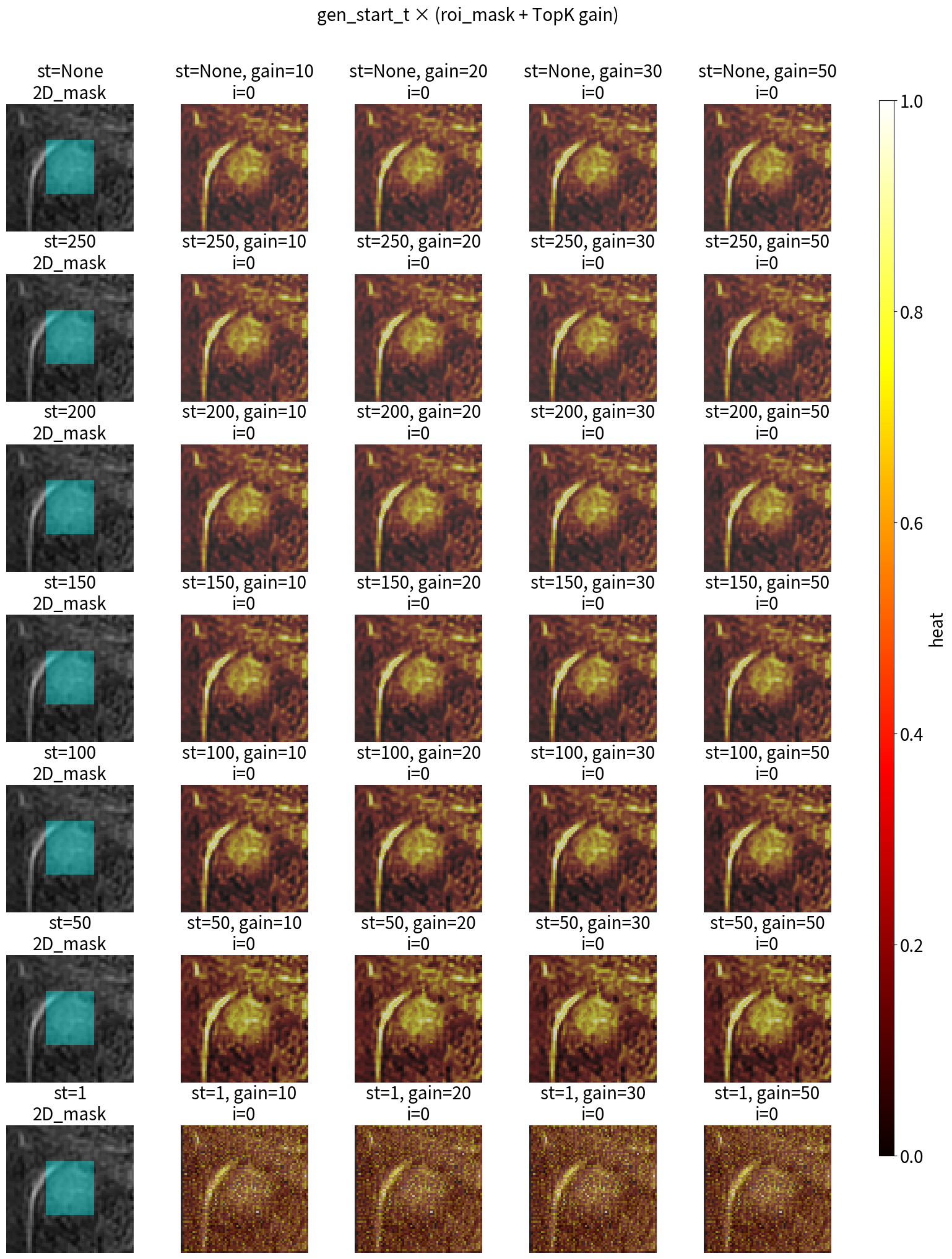}
  \caption{\textbf{Hepatocellular carcinoma (malignant):} difference heatmaps with lesion ROI in column~1; steering alters boundary contrast consistent with capsule appearance and integrity~\citep{chartampilas2022current}.}
  \label{fig:label_6}
\end{figure}

Figures~\ref{fig:label_0}--\ref{fig:label_6} show \pdod steering grids for all seven lesion categories in \lld~\citep{lou2025sdr}.
In each panel, column~1 displays the input slice $x_{\mathrm{orig}}$ with its lesion ROI annotation, while columns~2--5 display difference heatmaps $|x_{\mathrm{guided}} - x_{\mathrm{orig}}|$ across gains $\{10, 20, 30, 50\}$ and DDIM starting timesteps $st \in \{50, 100, 150, 200, 250\}$.
Across all seven categories, high-magnitude edits concentrate inside the annotated lesion region rather than drifting to background parenchyma.
In the hepatocellular carcinoma grid (Figure~\ref{fig:label_6}), steering modulates peripheral boundary contrast consistent with \emph{capsule appearance and integrity}~\citep{chartampilas2022current} while preserving curved boundary geometry across start times and gains.

\end{document}

%% file: math_commands.tex
\usepackage{amsmath,amsfonts,bm}

\def\eqref#1{equation~\ref{#1}}

\def\1{\bm{1}}

\DeclareMathAlphabet{\mathsfit}{\encodingdefault}{\sfdefault}{m}{sl}
\SetMathAlphabet{\mathsfit}{bold}{\encodingdefault}{\sfdefault}{bx}{n}













%% file: main.bbl
\begin{thebibliography}{99}
  \bibitem[Alblwi et~al.(2025)]{alblwi2025reliable}
  Abdalrahman Alblwi, Qile Wang, Norbert Zolek, Matthew Louis Mauriello, and Kenneth Barner.
  \newblock Reliable or Risky? Assessing Diffusion Models for Biomedical Data Generation.
  \newblock In \emph{NeurIPSW}, 2025.

  \bibitem[Alfasly et~al.(2025)]{alfasly2025semantic}
  Saghir Alfasly, Wataru Uegami, Md~Enamul Hoq, Ghazal Alabtah, and Hamid Tizhoosh.
  \newblock Semantic and Visual Crop-Guided Diffusion Models for Heterogeneous Tissue Synthesis in Histopathology.
  \newblock In \emph{NeurIPS}, 2025.

  \bibitem[Beizaee et~al.(2025)]{beizaee2025correcting}
  Farzad Beizaee, Gregory~A. Lodygensky, Christian Desrosiers, and Jose Dolz.
  \newblock Correcting Deviations from Normality: A Reformulated Diffusion Model for Multi-Class Unsupervised Anomaly Detection.
  \newblock In \emph{CVPR}, 2025.

  \bibitem[Bergmann et~al.(2019)]{bergmann2019mvtec}
  Paul Bergmann, Michael Fauser, David Sattlegger, and Carsten Steger.
  \newblock MVTec AD: A Comprehensive Real-World Dataset for Unsupervised Anomaly Detection.
  \newblock In \emph{CVPR}, 2019.

  \bibitem[Bloom et~al.(2024)]{bloom2024saelens}
  Joseph Bloom, Curt Tigges, Anthony Duong, and David Chanin.
  \newblock SAELens: Training Sparse Autoencoders.
  \newblock \url{https://github.com/decoderesearch/SAELens}, 2024.

  \bibitem[Bohacek et~al.(2026)]{bohacek2026uncovering}
  Matyas Bohacek, Thomas Fel, Maneesh Agrawala, and Ekdeep Singh Lubana.
  \newblock Uncovering Conceptual Blindspots in Generative Image Models Using Sparse Autoencoders.
  \newblock In \emph{ICLR}, 2026.

  \bibitem[Bricken et~al.(2023)]{bricken2023monosemanticity}
  Trenton Bricken, Adly Templeton, Joshua Batson, Brian Chen, Adam Jermyn, Tom Conerly, Nick Turner, Cem Anil, Carson Denison, Amanda Askell, Robert Lasenby, Yifan Wu, Shauna Kravec, Nicholas Schiefer, Tim Maxwell, Nicholas Joseph, Zac Hatfield-Dodds, Alex Tamkin, Karina Nguyen, Brayden McLean, Josiah~E. Burke, Tristan Hume, Shan Carter, Tom Henighan, and Christopher Olah.
  \newblock Towards Monosemanticity: Decomposing Language Models with Dictionary Learning.
  \newblock \emph{Transformer Circuits Thread}, 2023.

  \bibitem[Bussmann et~al.(2024)]{bussmann2024batchtopk}
  Bart Bussmann, Patrick Leask, and Neel Nanda.
  \newblock BatchTopK Sparse Autoencoders.
  \newblock In \emph{NeurIPSW}, 2024.

  \bibitem[Bussmann et~al.(2025)]{bussmann2025matryoshka}
  Bart Bussmann, Noa Nabeshima, Adam Karvonen, and Neel Nanda.
  \newblock Learning Multi-Level Features with Matryoshka Sparse Autoencoders.
  \newblock In \emph{ICML}, 2025.

  \bibitem[Cassano et~al.(2026)]{cassano2026saemnesia}
  Enrico Cassano, Riccardo Renzulli, Marco Nurisso, Mirko Zaffaroni, Alan Perotti, and Marco Grangetto.
  \newblock SAEmnesia: Erasing Concepts in Diffusion Models with Supervised Sparse Autoencoders.
  \newblock In \emph{ICML}, 2026.

  \bibitem[Chartampilas et~al.(2022)]{chartampilas2022current}
  Evangelos Chartampilas, Vasileios Rafailidis, Vassiliki Georgopoulou, Georgios Kalarakis, Apostolos Hatzidakis, and Panos Prassopoulos.
  \newblock Current Imaging Diagnosis of Hepatocellular Carcinoma.
  \newblock \emph{Cancers}, 2022.

  \bibitem[Chrabaszcz et~al.(2017)]{chrabaszcz2017downsampled}
  Patryk Chrabaszcz, Ilya Loshchilov, and Frank Hutter.
  \newblock A Downsampled Variant of ImageNet as an Alternative to the CIFAR Datasets.
  \newblock \emph{arXiv preprint arXiv:1707.08819}, 2017.

  \bibitem[Cunningham et~al.(2024)]{cunningham2024sparse}
  Hoagy Cunningham, Aidan Ewart, Logan Riggs, Robert Huben, and Lee Sharkey.
  \newblock Sparse Autoencoders Find Highly Interpretable Features in Language Models.
  \newblock In \emph{ICLR}, 2024.

  \bibitem[Cywi{\'n}ski and Deja(2025)]{cywinski2025saeuron}
  Bartosz Cywi{\'n}ski and Kamil Deja.
  \newblock SAeUron: Interpretable Concept Unlearning in Diffusion Models with Sparse Autoencoders.
  \newblock In \emph{ICML}, 2025.

  \bibitem[Dalva and Yanardag(2024)]{dalva2024noiseclr}
  Yusuf Dalva and Pinar Yanardag.
  \newblock NoiseCLR: A Contrastive Learning Approach for Unsupervised Discovery of Interpretable Directions in Diffusion Models.
  \newblock In \emph{CVPR}, 2024.

  \bibitem[Dhariwal and Nichol(2021)]{dhariwal2021diffusion}
  Prafulla Dhariwal and Alexander Nichol.
  \newblock Diffusion Models Beat GANs on Image Synthesis.
  \newblock In \emph{NeurIPS}, 2021.

  \bibitem[Elhage et~al.(2022)]{elhage2022toy}
  Nelson Elhage, Tristan Hume, Catherine Olsson, Nicholas Schiefer, Tom Henighan, Shauna Kravec, Zac Hatfield-Dodds, Robert Lasenby, Dawn Drain, Carol Chen, Roger Grosse, Sam McCandlish, Jared Kaplan, Dario Amodei, Martin Wattenberg, and Christopher Olah.
  \newblock Toy Models of Superposition.
  \newblock \emph{Transformer Circuits Thread}, 2022.

  \bibitem[Gao et~al.(2025)]{gao2025scaling}
  Leo Gao, Tom Dupr{\'e} la Tour, Henk Tillman, Gabriel Goh, Rajan Troll, Alec Radford, Ilya Sutskever, Jan Leike, and Jeffrey Wu.
  \newblock Scaling and Evaluating Sparse Autoencoders.
  \newblock In \emph{ICLR}, 2025.

  \bibitem[Graikos et~al.(2024)]{graikos2024learned}
  Alexandros Graikos, Srikar Yellapragada, Minh-Quan Le, Saarthak Kapse, Prateek Prasanna, Joel Saltz, and Dimitris Samaras.
  \newblock Learned Representation-Guided Diffusion Models for Large-Image Generation.
  \newblock In \emph{CVPR}, 2024.

  \bibitem[Haas et~al.(2024)]{haas2024discovering}
  Ren{\'e} Haas, Inbar Huberman-Spiegelglas, Rotem Mulayoff, Stella Gra{\ss}hof, Sami~S. Brandt, and Tomer Michaeli.
  \newblock Discovering Interpretable Directions in the Semantic Latent Space of Diffusion Models.
  \newblock In \emph{FG}, 2024.

  \bibitem[He et~al.(2026)]{he2026casl}
  Zhenghao He, Guangzhi Xiong, Boyang Wang, Sanchit Sinha, and Aidong Zhang.
  \newblock CASL: Concept-Aligned Sparse Latents for Interpreting Diffusion Models.
  \newblock In \emph{NeurIPS}, 2026.

  \bibitem[Hertz et~al.(2023)]{hertz2023prompt}
  Amir Hertz, Ron Mokady, Jay Tenenbaum, Kfir Aberman, Yael Pritch, and Daniel Cohen-Or.
  \newblock Prompt-to-Prompt Image Editing with Cross-Attention Control.
  \newblock In \emph{ICLR}, 2023.

  \bibitem[Ho et~al.(2020)]{ho2020denoising}
  Jonathan Ho, Ajay Jain, and Pieter Abbeel.
  \newblock Denoising Diffusion Probabilistic Models.
  \newblock In \emph{NeurIPS}, 2020.

  \bibitem[Huang et~al.(2026)]{huang2026tide}
  Victor Shea-Jay Huang, Le Zhuo, Yi Xin, Zhaokai Wang, Fu-Yun Wang, Yuchi Wang, Renrui Zhang, Peng Gao, and Hongsheng Li.
  \newblock TIDE: Temporal-Aware Sparse Autoencoders for Interpretable Diffusion Transformers in Image Generation.
  \newblock In \emph{AAAI}, 2026.

  \bibitem[Ijishakin et~al.(2024)]{ijishakin2024hspace}
  Ayodeji Ijishakin, Ming Ang, Levente Baljer, Daniel Tan, Hugo Fry, Ahmed Abdulaal, Aengus Lynch, and James~H. Cole.
  \newblock H-Space Sparse Autoencoders.
  \newblock In \emph{NeurIPSW}, 2024.

  \bibitem[Kantamneni et~al.(2025)]{kantamneni2025useful}
  Subhash Kantamneni, Joshua Engels, Senthooran Rajamanoharan, Max Tegmark, and Neel Nanda.
  \newblock Are Sparse Autoencoders Useful? A Case Study in Sparse Probing.
  \newblock In \emph{ICML}, 2025.

  \bibitem[Karvonen et~al.(2024)]{karvonen2024erasure}
  Adam Karvonen, Can Rager, Samuel Marks, and Neel Nanda.
  \newblock Evaluating Sparse Autoencoders on Targeted Concept Erasure Tasks.
  \newblock In \emph{NeurIPSW}, 2024.

  \bibitem[Karvonen et~al.(2025)]{karvonen2025saebench}
  Adam Karvonen, Can Rager, Johnny Lin, Curt Tigges, Joseph Isaac Bloom, David Chanin, Yeu-Tong Lau, Eoin Farrell, Callum Stuart McDougall, Kola Ayonrinde, Demian Till, Matthew Wearden, Arthur Conmy, Samuel Marks, and Neel Nanda.
  \newblock SAEBench: A Comprehensive Benchmark for Sparse Autoencoders in Language Model Interpretability.
  \newblock In \emph{ICML}, 2025.

  \bibitem[Kazerouni et~al.(2023)]{kazerouni2023diffusion}
  Amirhossein Kazerouni, Ehsan Khodapanah Aghdam, Moein Heidari, Reza Azad, Mohsen Fayyaz, Ilker Hacihaliloglu, and Dorit Merhof.
  \newblock Diffusion Models in Medical Imaging: A Comprehensive Survey.
  \newblock \emph{Medical Image Analysis}, 2023.

  \bibitem[Kim et~al.(2025)]{kim2025revelio}
  Dahye Kim, Xavier Thomas, and Deepti Ghadiyaram.
  \newblock Revelio: Interpreting and Leveraging Semantic Information in Diffusion Models.
  \newblock In \emph{ICCV}, 2025.

  \bibitem[Kingma and Ba(2015)]{kingma2015adam}
  Diederik~P. Kingma and Jimmy Ba.
  \newblock Adam: A Method for Stochastic Optimization.
  \newblock In \emph{ICLR}, 2015.

  \bibitem[Kwon et~al.(2023)]{kwon2023diffusion}
  Mingi Kwon, Jaeseok Jeong, and Youngjung Uh.
  \newblock Diffusion Models Already Have a Semantic Latent Space.
  \newblock In \emph{ICLR}, 2023.

  \bibitem[Le et~al.(2024)]{le2024biologically}
  Nhat Minh Le, Ciyue Shen, Neel Patel, Chintan Shah, Darpan Sanghavi, Blake Martin, Alfred Eng, Daniel Shenker, Harshith Padigela, Raymond Biju, Syed Ashar Javed, Jennifer Hipp, John Abel, Harsha Pokkalla, Sean Grullon, and Dinkar Juyal.
  \newblock Learning Biologically Relevant Features in a Pathology Foundation Model Using Sparse Autoencoders.
  \newblock In \emph{NeurIPS}, 2024.

  \bibitem[Leask et~al.(2025)]{leask2025canonical}
  Patrick Leask, Bart Bussmann, Michael~T. Pearce, Joseph Isaac Bloom, Curt Tigges, Noura Al Moubayed, Lee Sharkey, and Neel Nanda.
  \newblock Sparse Autoencoders Do Not Find Canonical Units of Analysis.
  \newblock In \emph{ICLR}, 2025.

  \bibitem[Liu et~al.(2022)]{liu2022convnext}
  Zhuang Liu, Hanzi Mao, Chao-Yuan Wu, Christoph Feichtenhofer, Trevor Darrell, and Saining Xie.
  \newblock A ConvNet for the 2020s.
  \newblock In \emph{CVPR}, 2022.

  \bibitem[Liu et~al.(2024)]{liu2024vmamba}
  Yue Liu, Yunjie Tian, Yuzhong Zhao, Hongtian Yu, Lingxi Xie, Yaowei Wang, Qixiang Ye, Jianbin Jiao, and Yunfan Liu.
  \newblock VMamba: Visual State Space Model.
  \newblock In \emph{NeurIPS}, 2024.

  \bibitem[Loshchilov and Hutter(2019)]{loshchilov2019adamw}
  Ilya Loshchilov and Frank Hutter.
  \newblock Decoupled Weight Decay Regularization.
  \newblock In \emph{ICLR}, 2019.

  \bibitem[Lou and Yu(2025)]{lou2025overlock}
  Meng Lou and Yizhou Yu.
  \newblock OverLoCK: An Overview-First-Look-Closely-Next ConvNet with Context-Mixing Dynamic Kernels.
  \newblock In \emph{CVPR}, 2025.

  \bibitem[Lou et~al.(2025)]{lou2025sdr}
  Meng Lou, Hanning Ying, Xiaoqing Liu, Hong-Yu Zhou, Yuqin Zhang, and Yizhou Yu.
  \newblock SDR-Former: A Siamese Dual-Resolution Transformer for Liver Lesion Classification Using 3D Multi-Phase Imaging.
  \newblock \emph{Neural Networks}, 2025.

  \bibitem[Makhzani and Frey(2014)]{makhzani2014ksparse}
  Alireza Makhzani and Brendan Frey.
  \newblock k-Sparse Autoencoders.
  \newblock In \emph{ICLR}, 2014.

  \bibitem[Meng et~al.(2022)]{meng2022sdedit}
  Chenlin Meng, Yutong He, Yang Song, Jiaming Song, Jiajun Wu, Jun-Yan Zhu, and Stefano Ermon.
  \newblock SDEdit: Guided Image Synthesis and Editing with Stochastic Differential Equations.
  \newblock In \emph{ICLR}, 2022.

  \bibitem[Nakka(2025)]{nakka2025mammo}
  Krishna Kanth Nakka.
  \newblock Mammo-SAE: Interpreting Breast Cancer Concept Learning with Sparse Autoencoders.
  \newblock In \emph{MICCAIW}, 2025.

  \bibitem[Nichol and Dhariwal(2021)]{nichol2021improved}
  Alex Nichol and Prafulla Dhariwal.
  \newblock Improved Denoising Diffusion Probabilistic Models.
  \newblock In \emph{ICML}, 2021.

  \bibitem[Olshausen and Field(1997)]{olshausen1997sparse}
  Bruno~A. Olshausen and David~J. Field.
  \newblock Sparse Coding with an Overcomplete Basis Set: A Strategy Employed by V1?
  \newblock \emph{Vision Research}, 1997.

  \bibitem[Oquab et~al.(2024)]{oquab2024dinov2}
  Maxime Oquab, Timoth{\'e}e Darcet, Th{\'e}o Moutakanni, Huy Vo, Marc Szafraniec, Vasil Khalidov, Pierre Fernandez, Daniel Haziza, Francisco Massa, Alaaeldin El-Nouby, Mahmoud Assran, Nicolas Ballas, Wojciech Galuba, Russell Howes, Po-Yao Huang, Shang-Wen Li, Ishan Misra, Michael Rabbat, Vasu Sharma, Gabriel Synnaeve, Hu Xu, Herv{\'e} Jegou, Julien Mairal, Patrick Labatut, Armand Joulin, and Piotr Bojanowski.
  \newblock DINOv2: Learning Robust Visual Features without Supervision.
  \newblock \emph{TMLR}, 2024.

  \bibitem[Pang et~al.(2025)]{pang2025interpretable}
  Shuting Pang, Yidi Chen, Xiaoshuang Shi, Rui Wang, Mingzhe Dai, Xiaofeng Zhu, Bin Song, and Kang Li.
  \newblock Interpretable 2.5D Network by Hierarchical Attention and Consistency Learning for 3D MRI Classification.
  \newblock \emph{Pattern Recognition}, 2025.

  \bibitem[Park et~al.(2023)]{park2023riemannian}
  Yong-Hyun Park, Mingi Kwon, Jaewoong Choi, Junghyo Jo, and Youngjung Uh.
  \newblock Understanding the Latent Space of Diffusion Models through the Lens of Riemannian Geometry.
  \newblock In \emph{NeurIPS}, 2023.

  \bibitem[Park et~al.(2026)]{park2026concepttrak}
  Yong-Hyun Park, Chieh-Hsin Lai, Satoshi Hayakawa, Yuhta Takida, Naoki Murata, WeiHsiang Liao, Woosung Choi, Kin Wai Cheuk, Junghyun~(Tony)~Koo, and Yuki Mitsufuji.
  \newblock Concept-TRAK: Understanding How Diffusion Models Learn Concepts through Concept-Level Attribution.
  \newblock In \emph{ICLR}, 2026.

  \bibitem[Peebles and Xie(2023)]{peebles2023dit}
  William Peebles and Saining Xie.
  \newblock Scalable Diffusion Models with Transformers.
  \newblock In \emph{ICCV}, 2023.

  \bibitem[Pinaya et~al.(2022)]{pinaya2022brain}
  Walter~H.~L. Pinaya, Petru-Daniel Tudosiu, Jessica Dafflon, Pedro~F. da Costa, Virginia Fernandez, Parashkev Nachev, Sebastien Ourselin, and M.~Jorge Cardoso.
  \newblock Brain Imaging Generation with Latent Diffusion Models.
  \newblock In \emph{MICCAIW}, 2022.

  \bibitem[Rajamanoharan et~al.(2024a)]{rajamanoharan2024improving}
  Senthooran Rajamanoharan, Arthur Conmy, Lewis Smith, Tom Lieberum, Vikrant Varma, J{\'a}nos Kram{\'a}r, Rohin Shah, and Neel Nanda.
  \newblock Improving Dictionary Learning with Gated Sparse Autoencoders.
  \newblock In \emph{NeurIPS}, 2024.

  \bibitem[Rajamanoharan et~al.(2024b)]{rajamanoharan2024jumping}
  Senthooran Rajamanoharan, Tom Lieberum, Nicolas Sonnerat, Arthur Conmy, Vikrant Varma, J{\'a}nos Kram{\'a}r, and Neel Nanda.
  \newblock Jumping Ahead: Improving Reconstruction Fidelity with JumpReLU Sparse Autoencoders.
  \newblock \emph{arXiv preprint arXiv:2407.14435}, 2024.

  \bibitem[Rombach et~al.(2022)]{rombach2022high}
  Robin Rombach, Andreas Blattmann, Dominik Lorenz, Patrick Esser, and Bj{\"o}rn Ommer.
  \newblock High-Resolution Image Synthesis with Latent Diffusion Models.
  \newblock In \emph{CVPR}, 2022.

  \bibitem[Ronneberger et~al.(2015)]{ronneberger2015unet}
  Olaf Ronneberger, Philipp Fischer, and Thomas Brox.
  \newblock U-Net: Convolutional Networks for Biomedical Image Segmentation.
  \newblock In \emph{MICCAI}, 2015.

  \bibitem[Shi et~al.(2025)]{shi2025dissecting}
  Yingdong Shi, Changming Li, Yifan Wang, Yongxiang Zhao, Anqi Pang, Sibei Yang, Jingyi Yu, and Kan Ren.
  \newblock Dissecting and Mitigating Diffusion Bias via Mechanistic Interpretability.
  \newblock In \emph{CVPR}, 2025.

  \bibitem[Sohl-Dickstein et~al.(2015)]{sohl2015deep}
  Jascha Sohl-Dickstein, Eric~A. Weiss, Niru Maheswaranathan, and Surya Ganguli.
  \newblock Deep Unsupervised Learning Using Nonequilibrium Thermodynamics.
  \newblock In \emph{ICML}, 2015.

  \bibitem[Song et~al.(2021a)]{song2021ddim}
  Jiaming Song, Chenlin Meng, and Stefano Ermon.
  \newblock Denoising Diffusion Implicit Models.
  \newblock In \emph{ICLR}, 2021.

  \bibitem[Song et~al.(2021b)]{song2021sde}
  Yang Song, Jascha Sohl-Dickstein, Diederik~P. Kingma, Abhishek Kumar, Stefano Ermon, and Ben Poole.
  \newblock Score-Based Generative Modeling through Stochastic Differential Equations.
  \newblock In \emph{ICLR}, 2021.

  \bibitem[Sun et~al.(2022)]{sun2022deep}
  Bao-Ye Sun, Pei-Yi Gu, Ruo-Yu Guan, Cheng Zhou, Jian-Wei Lu, Zhang-Fu Yang, Chao Pan, Pei-Yun Zhou, Ya-Ping Zhu, Jia-Rui Li, Zhu-Tao Wang, Shan-Shan Gao, Wei Gan, Yong Yi, Ye Luo, and Shuang-Jian Qiu.
  \newblock Deep-Learning-Based Analysis of Preoperative MRI Predicts Microvascular Invasion and Outcome in Hepatocellular Carcinoma.
  \newblock \emph{World Journal of Surgical Oncology}, 2022.

  \bibitem[Surkov et~al.(2025)]{surkov2025one}
  Viacheslav Surkov, Chris Wendler, Antonio Mari, Mikhail Terekhov, Justin Deschenaux, Robert West, Caglar Gulcehre, and David Bau.
  \newblock One-Step is Enough: Sparse Autoencoders for Text-to-Image Diffusion Models.
  \newblock In \emph{NeurIPS}, 2025.

  \bibitem[Templeton et~al.(2024)]{templeton2024scaling}
  Adly Templeton, Tom Conerly, Jonathan Marcus, Jack Lindsey, Trenton Bricken, Brian Chen, Adam Pearce, Craig Citro, Emmanuel Ameisen, Andy Jones, Hoagy Cunningham, Nicholas~L. Turner, Callum McDougall, Monte MacDiarmid, C.~Daniel Freeman, Theodore~R. Sumers, Edward Rees, Joshua Batson, Adam Jermyn, Shan Carter, Chris Olah, and Tom Henighan.
  \newblock Scaling Monosemanticity: Extracting Interpretable Features from Claude 3 Sonnet.
  \newblock \emph{Transformer Circuits Thread}, 2024.

  \bibitem[Tinaz et~al.(2025)]{tinaz2025emergence}
  Berk Tinaz, Zalan Fabian, and Mahdi Soltanolkotabi.
  \newblock Emergence and Evolution of Interpretable Concepts in Diffusion Models.
  \newblock In \emph{NeurIPS}, 2025.

  \bibitem[Wang et~al.(2004)]{wang2004ssim}
  Zhou Wang, Alan~C. Bovik, Hamid~R. Sheikh, and Eero~P. Simoncelli.
  \newblock Image Quality Assessment: From Error Visibility to Structural Similarity.
  \newblock \emph{IEEE TIP}, 2004.

  \bibitem[Wesp et~al.(2026)]{wesp2026sparse}
  Philipp Wesp, Robbie Holland, Vasiliki Sideri-Lampretsa, and Sergios Gatidis.
  \newblock Sparse Autoencoders for Interpretable Medical Image Representation Learning.
  \newblock In \emph{MICCAI}, 2026.

  \bibitem[Wolleb et~al.(2022)]{wolleb2022diffusion}
  Julia Wolleb, Florentin Bieder, Robin Sandk{\"u}hler, and Philippe~C. Cattin.
  \newblock Diffusion Models for Medical Anomaly Detection.
  \newblock In \emph{MICCAI}, 2022.

  \bibitem[Wyatt et~al.(2022)]{wyatt2022anoddpm}
  Julian Wyatt, Adam Leach, Sebastian~M. Schmon, and Chris~G. Willcocks.
  \newblock AnoDDPM: Anomaly Detection with Denoising Diffusion Probabilistic Models Using Simplex Noise.
  \newblock In \emph{CVPRW}, 2022.

  \bibitem[Xu et~al.(2025)]{xu2025topocellgen}
  Meilong Xu, Saumya Gupta, Xiaoling Hu, Chen Li, Shahira Abousamra, Dimitris Samaras, Prateek Prasanna, and Chao Chen.
  \newblock TopoCellGen: Generating Histopathology Cell Topology with a Diffusion Model.
  \newblock In \emph{CVPR}, 2025.

  \bibitem[Yeung et~al.(2026)]{yeung2026residualized}
  Calvin Yeung, Prathyush Poduval, Ali Zakeri, Zhuowen Zou, and Mohsen Imani.
  \newblock Residualized Temporal Sparse Autoencoders for Interpreting Diffusion Models.
  \newblock \emph{arXiv preprint arXiv:2605.27813}, 2026.

  \bibitem[Zhang et~al.(2018)]{zhang2018lpips}
  Richard Zhang, Phillip Isola, Alexei~A. Efros, Eli Shechtman, and Oliver Wang.
  \newblock The Unreasonable Effectiveness of Deep Features as a Perceptual Metric.
  \newblock In \emph{CVPR}, 2018.

  \bibitem[Zhu et~al.(2024)]{zhu2024vim}
  Lianghui Zhu, Bencheng Liao, Qian Zhang, Xinlong Wang, Wenyu Liu, and Xinggang Wang.
  \newblock Vision Mamba: Efficient Visual Representation Learning with Bidirectional State Space Model.
  \newblock In \emph{ICML}, 2024.
\end{thebibliography}
